\documentclass[11pt,letterpaper]{article}
\usepackage[margin=1in]{geometry}
\usepackage{amsmath,amssymb,amsthm,mathtools}
\usepackage{microtype}
\usepackage{tikz}
\usetikzlibrary{arrows.meta,calc,positioning}
\usepackage{float,enumitem}
\floatstyle{ruled}
\newfloat{algorithm}{tbp}{loa}
\floatname{algorithm}{Algorithm}
\floatstyle{plain}
\setlist[itemize,1]{label=$\bullet$}
\newlist{pseudocode}{enumerate}{1}
\setlist[pseudocode]{label=\footnotesize\arabic*.,ref=\arabic*,leftmargin=1.8em,nosep}
\newcommand{\substep}[1][1]{\item\hangindent=#1em\hspace*{#1em}\ignorespaces}
\newcommand{\spec}[2]{\par\noindent\textbf{#1.} #2\par}
\newcommand{\algline}[1]{\ref{ln:#1}}
\newcommand{\lnum}[1]{\label{ln:#1}}
\usepackage[hidelinks]{hyperref}
\hypersetup{pdftitle={Optimal Sequential Calibration},
 pdfsubject={The minimax calibration exponent and an anytime algorithm},
 bookmarksnumbered=true}

\title{Optimal Sequential Calibration}
\author{Georgy Noarov\\[0.3em]
  \normalsize Institute for Advanced Study}
\date{}

\newtheorem{theorem}{Theorem}[section]
\newtheorem{proposition}[theorem]{Proposition}
\newtheorem{lemma}[theorem]{Lemma}
\newtheorem{corollary}[theorem]{Corollary}
\theoremstyle{definition}
\newtheorem{definition}[theorem]{Definition}
\newtheorem{example}[theorem]{Example}

\newcommand{\step}[1]{\par\smallskip\noindent\textit{#1.}\enspace\ignorespaces}
\newcommand{\sect}[1]{Section~\ref{sec:#1}}
\newcommand{\app}[1]{Appendix~\ref{sec:#1}}
\newcommand{\thm}[1]{Theorem~\ref{thm:#1}}
\newcommand{\lem}[1]{Lemma~\ref{lem:#1}}
\newcommand{\alg}[1]{Algorithm~\ref{alg:#1}}
\newcommand{\fig}[1]{Figure~\ref{fig:#1}}
\newcommand{\prop}[1]{Proposition~\ref{prop:#1}}
\newcommand{\E}{\mathbb E}\newcommand{\Prb}{\mathbb P}
\newcommand{\err}{\mathcal E}\newcommand{\G}{\widehat G}
\newcommand{\ind}{\mathbf 1}
\newcommand{\gm}{{\gamma^*}}
\newcommand{\dd}{\,\mathrm d}
\newcommand{\ceil}[1]{\left\lceil #1\right\rceil}\newcommand{\fl}[1]{\left\lfloor #1\right\rfloor}

\definecolor{ink}{HTML}{172D42}
\definecolor{blue}{HTML}{1D547C}
\definecolor{sea}{HTML}{006F69}
\definecolor{gold}{HTML}{A64A11}
\definecolor{pale}{HTML}{EDF5F6}
\definecolor{fog}{HTML}{F0F4F8}
\definecolor{rulegray}{HTML}{B5C9D2}
\tikzset{arr/.style={-{Stealth[length=2.1mm]},thick,draw=sea},
 barr/.style={-{Stealth[length=2.1mm]},thick,draw=blue},
 box/.style={rounded corners=2pt,draw=rulegray,fill=fog,align=center,inner sep=5pt},
 every picture/.style={font=\sffamily\small},lab/.style={font=\sffamily\footnotesize,align=center,text=blue}}

\newcommand{\proposed}{\widetilde P}
\newcommand{\Wpre}{W_{\mathrm{pre}}}
\newcommand{\Vadv}{V_T^{\mathrm{ad}}}
\newcommand{\Vrev}{V_T^{\mathrm{rev}}}
\newcommand{\rup}{\overline r_T}
\newcommand{\rlow}{\underline r_T}

\newcommand{\queries}{\mathcal Q}
\newcommand{\extlen}{\Delta_{\mathrm{len}}}
\newcommand{\vol}{\mathcal V}

\begin{document}
\pagenumbering{gobble}
\hypersetup{pageanchor=false}
\maketitle
\thispagestyle{empty}
\thispdfpagelabel{Abstract}
\pdfbookmark[0]{Optimal Sequential Calibration}{title}

\begin{abstract}
We exactly characterize the minimax exponent $\gm$ for sequential binary calibration in terms of the sign preservation with reuse (SPR) game and a closely related weighted game, and give an efficient anytime forecaster that attains this exponent without knowing its value. Against every adaptive adversary, the forecaster's cumulative $\ell_1$ calibration error is at most $T^{\gm+o(1)}$ in expectation and with high probability. It randomizes over at most two forecasts per round, takes logarithmic time per round in the worst case and uses $O(T^{1/3})$ space through round $T$.

We next construct an oblivious adversary that forces expected error
of at least $T^{\gm-o(1)}$, even if the forecaster knows the
joint distribution of the outcome probabilities in advance and
sees each probability before forecasting. Thus adaptivity does
not change the minimax calibration exponent.

Finally, by deriving and analyzing two further characterizations
of $\gm$, we show that
\[
  0.58008 < \gm < 0.60791 .
\]
\end{abstract}

\begingroup
\renewcommand{\thefootnote}{}
\footnotetext{We are making the manuscript available now in light
of recent developments closely related to our work, which has been in
progress for some time. A revised version with improved exposition will
follow shortly.}
\endgroup

\clearpage

\thispagestyle{empty}
\thispdfpagelabel{Contents}
\pdfbookmark[0]{Contents}{contents}
{\small\tableofcontents}
\clearpage

\pagenumbering{arabic}
\hypersetup{pageanchor=true}
\pagestyle{plain}

\section{Introduction}\label{sec:intro}

A weather forecaster predicts a $30\%$ chance of rain on a hundred days. On how many of those days should it rain? Calibration asks that the answer be close to $30$, and that the same agreement hold for every probability the forecaster uses. Meteorologists have long compared forecasts with empirical frequencies in this way \cite{Sanders,MW}, and Dawid \cite{Dawid} asked when a Bayesian making a sequence of forecasts can expect to be calibrated. In \emph{sequential calibration} we drop probabilistic assumptions on the environment and ask how well a forecaster can perform on \emph{every} sequence of outcomes.

In the sequential forecasting game, the adversary may know the forecaster's distribution on each round, but must choose the outcome distribution before observing the forecaster's private draw. For deterministic forecasting, it is well-known that the adversary can force linear calibration error~\cite{Oakes}. In a seminal result, Foster and Vohra \cite{FV} introduced a randomized forecaster which overcomes this barrier and achieves sublinear cumulative calibration error. Specifically, the Foster-Vohra algorithm achieves $O(T^{2/3})$ cumulative calibration error after $T$ rounds, even against an \emph{adaptive} adversary that can react to past play. On the lower bound side, it is easy to observe that independent fair coin tosses force expected calibration error $\Omega(\sqrt T)$~\cite{FV,Hart}. For over two decades it was open whether either bound was tight or could be improved.

In a first breakthrough work on this problem, Qiao and Valiant \cite{QV} improved the $\Omega(\sqrt{T})$ lower bound. Since the forecaster may try to optimize its calibration error by issuing its predictions strategically so as to correct its past miscalibration on previously forecasted values, they asked whether an adversary can prevent such error-correcting forecasting. To capture the essence of this question, they introduced a \emph{sign preservation game} between a pointer and a labeler: the pointer chooses an unused cell in a row and a labeler writes a sign ($+$ or $-$) there; a plus survives if all later choices lie to its right, and a minus survives if all lie to its left. By analyzing and exploiting this game, they forced expected error $\Omega(T^{0.528})$ with an adaptive adversary.

In the second breakthrough, Dagan et al.\ \cite[Theorems~1.2--1.4]{Dagan} introduced a modification of the Qiao-Valiant game which they called \emph{sign preservation with reuse} (SPR). Before writing a sign, the labeler may erase pluses to the right of the chosen cell and minuses to its left, freeing those cells for reuse. They showed that on $n$ cells the labeler can keep the number of surviving signs at $O(n^{1-\varepsilon})$ over the first $n$ moves, for some fixed $\varepsilon>0$. This yielded the first upper bound strictly below $T^{2/3}$, and they also improved the lower bound on the exponent to $0.54389$ even against an \emph{oblivious} adversary that commits to the outcome process before play.

Subsequently, Dai and Fishelson~\cite{DF} gave the first explicit upper bound on the
exponent below $2/3$, and Zhang~\cite{Zhang} gave a polynomial-time forecaster
that also beats $2/3$. We ask three questions:
\begin{enumerate}
\item \emph{Exact characterization.} Does SPR determine the minimax
calibration exponent $\gm$ exactly?
\item \emph{Power of adaptivity.} Can an adaptive adversary force a
strictly larger exponent than an oblivious adversary?
\item \emph{Computational efficiency.} Can an efficient, anytime
forecaster attain the optimal exponent?
\end{enumerate}

We resolve all three questions. We prove that SPR determines the minimax exponent $\gm$ exactly: the minimax expected cumulative calibration error is $T^{\gm+o(1)}$, where
\[
                  \boxed{0.58008<\gm\le \frac{200}{329}<0.60791.}
\]
Adaptivity does not change the exponent. An oblivious adversary can force $\gm$ even if it discloses the joint distribution of the outcome probabilities in advance and reveals each probability immediately before the forecast.

We also construct an anytime forecaster that attains the optimal exponent without knowing its value. It randomizes over at most two forecasts per round in logarithmic worst-case time and $O(T^{1/3})$ space, with guarantees both in expectation and with high probability. Any better upper bound on $\gm$ automatically applies to the same algorithm.

The key idea uniting our upper and lower bounds is a weighted version of sign preservation. Rather than committing to a single sign at each chosen cell, the player assigns a positive weight $w$ to $+$ and its reciprocal $1/w$ to $-$. Against a randomized sequence of cell choices, optimizing the expected average of the two weighted survival contributions conditional on the prefix turns the two survival probabilities into their geometric mean. Geometric means multiply across scales even when the scales favor opposite signs. The forecaster can therefore combine weights from several resolutions. The oblivious adversary uses a further idea: it pairs steps that favor the same sign by similar amounts and reverses the finer order, so each combined sign benefits from one favorable factor.

\subsection{The forecasting problem and main results}\label{sec:results}

On each round $t=1,2,\ldots$, the forecaster announces a probability distribution $\pi_t$ on $[0,1]$. The adversary may use the public history and $\pi_t$ to choose a Bernoulli mean $\mu_t\in[0,1]$. Conditional on the history and these choices, the forecaster privately draws $P_t\sim\pi_t$ and the adversary independently draws $Y_t\sim\mathrm{Bernoulli}(\mu_t)$. Both $P_t$ and $Y_t$ then become public; the forecaster never observes $\mu_t$.

The \emph{signed error} at $p\in[0,1]$ and the \emph{cumulative $\ell_1$ calibration error} through round $t$ are
\[
 R_t(p)=\sum_{i\le t:P_i=p}(Y_i-p),\qquad
 \err_t=\sum_p|R_t(p)|=\sum_p N_t(p)\,|\widehat y_t(p)-p|.
\]
Here $N_t(p)$ counts uses of $p$ through round $t$ and $\widehat y_t(p)$ is the frequency of ones on those rounds. We group equal forecasts strictly. Sums over $p$ run over forecasts used, with $R_t(p)=0$ elsewhere and $\err_0=0$. The unbinned expected calibration error (ECE) is $\err_t/t$ for $t\ge1$.

\paragraph{Why exact equality of forecasts matters.}
Grouping equal forecasts strictly is essential to this phenomenon. Fix $0<\varepsilon<1/2$, and suppose half the forecasts equal $1/2-\varepsilon$ (always followed by $Y_t=1$) and half equal $1/2+\varepsilon$ (always followed by $Y_t=0$). The unbinned ECE is $1/2+\varepsilon$, yet pooling the two values into a single bin gives zero empirical error; thus binning choices in empirical ECE estimates \cite{Guo} can distort error even for arbitrarily close predictions. Moving every forecast to $1/2$ also achieves perfect calibration in hindsight at total $\ell_1$ shift $\varepsilon T$. The minimum total shift needed for exact calibration in hindsight—the \emph{distance to calibration}—admits an $O(\sqrt T)$ expected guarantee \cite{QZ}, even via an efficient deterministic algorithm \cite{ACRS}. For unbinned cumulative calibration error, even private randomization cannot achieve $O(\sqrt T)$.

\paragraph{Adaptive versus oblivious adversaries.}
To test whether adaptivity or hiding the outcome means changes the optimal rate, we compare two minimax benchmarks for a fixed horizon $T\ge1$. The \emph{adaptive minimax value} is
\[
 \Vadv=\inf_{\text{forecasters}}\sup_{\text{adaptive adversaries}}\E\err_T .
\]
For the easier benchmark, let an oblivious adversary draw a mean vector $(\mu_1,\ldots,\mu_T)\in[1/4,3/4]^T$ before play. Conditional on this vector, the outcomes $Y_1,\ldots,Y_T$ are independent Bernoulli variables with these means. Give the forecaster the exact joint law of $(\mu_1,\ldots,\mu_T)$ in advance, and reveal the means one at a time, each $\mu_t$ immediately before the forecast on round $t$. Define the \emph{value with revealed means}
\[
 \Vrev=\sup_{\text{laws of }(\mu_1,\ldots,\mu_T)}
           \inf_{\text{forecasters given the law and current mean}}\E\err_T .
\]
An adaptive adversary can reproduce the same outcome process by drawing each $Y_t$ from its conditional law given past outcomes, and the informed forecaster can ignore the revealed means. Hence $\Vrev\le\Vadv$.

Revealing the means does not trivially collapse the problem. If $\mu_t$ is the same on every round, reporting it every round incurs expected error at most $\sqrt T/2$. If the means are all distinct, however, reporting them verbatim incurs error at least $T/4$ on every realization, because every forecast is used once and lies in $[1/4,3/4]$. Even with the means in hand, the forecaster still faces a grouping problem: deciding which rounds to merge at shared forecast values.

Throughout the paper, we write $\E$ for expectation over play, $[a]_+=\max(a,0)$, and $f\lesssim g$ when $f\le Cg$ for an absolute constant $C>0$; $f\asymp g$ means $f\lesssim g$ and $g\lesssim f$. Logarithms are natural unless a base is indicated.

Our first main theorem shows that the two benchmarks share the exact same asymptotic exponent, and that a single efficient anytime forecaster attains it in the harder adaptive setting. \sect{ideas} will identify this common exponent $\gm$ exactly in terms of a finite combinatorial game.

\begin{theorem}[Optimal sequential calibration]\label{thm:main}
The limits
\[
 \gm:=\lim_{T\to\infty}\frac{\log \Vadv}{\log T}
     =\lim_{T\to\infty}\frac{\log \Vrev}{\log T}
\]
exist and coincide. There are absolute constants $c,C>0$, a deterministic rate $\rup=T^{\gm+o(1)}$, and an anytime forecaster \textup{(\alg{master})} with the following properties.
\begin{enumerate}
\item \textup{(Anytime upper bound)} Against every adaptive adversary, the forecaster satisfies
\[
 \E\max_{t\le T}\err_t\le \rup,\qquad
 \Prb\!\left(\forall T\ge1:\ \max_{t\le T}\err_t
       \le \rup+C\sqrt{T\log(1/\delta)}\right)\ge1-\delta
\]
for every $0<\delta<1$. It requires no knowledge of $T$, $\gm$, or $\delta$.
\item \textup{(Efficiency)} Each $\pi_t$ has support of size at most two. The algorithm takes $O(\log(2t))$ worst-case time on round $t$ and uses $O(T^{1/3})$ space through round $T$.
\item \textup{(Oblivious lower bound)} For every $T\ge1$,
$\displaystyle \Vrev\ge \rlow:=c\,T^{\gm}/(\log(2T))^{3(1-\gm)}$.
\end{enumerate}
More precisely, one can take
\[
 \rup=T^{\,\gm+\frac{(1-\gm)\log\log\log T+O(1)}{2\log\log T}}
 \qquad(T\to\infty).
\]
\end{theorem}

Note the three distinct probabilistic guarantees established here and in the next corollary. The high-probability upper bound in Item~1 holds on a single event simultaneously for all horizons $T\ge1$, including stopping times chosen after observing play. Item~3 bounds the expected error at the final round $T$. Could rare large errors account for that expectation? If we measure the largest error seen by time $T$, can an oblivious adversary force the same exponent with fixed positive probability?

For each $\delta\in(0,1)$, a restart argument in \sect{restart} converts the expected final-round lower bound of Item~3 into a fixed-confidence lower bound for the running maximum $\max_{t\le T}\err_t$, under an oblivious distribution that may depend on $\delta$ (this gives no fixed-confidence guarantee for the terminal error $\err_T$ under the original law). Indeed, if every conditional continuation of the hard distribution admitted a forecaster keeping the running maximum small with probability at least $1-\delta$, we could switch to the appropriate strategy at each restart whenever the segment error exceeded the threshold; the expected number of segments would be at most $1/(1-\delta)$, keeping the overall expected final error at most $\rlow/2$. The additive $1$ below accounts for the single-round overshoot on stopping a segment.

\begin{corollary}[Optimality at fixed confidence]\label{cor:confidence}
For each $T\ge1$ and $0<\delta<1$ there is a distribution of the mean vector as in the definition of $\Vrev$ under which every forecaster, even given the joint law and the current mean, satisfies
\[
 \Prb\!\left(1+\max_{t\le T}\err_t>\tfrac12(1-\delta)\rlow\right)>\delta .
\]
\end{corollary}

\paragraph{With unrestricted computation.}
The subpolynomial overhead $T^{O(\log\log\log T/\log\log T)}$ in \thm{main} belongs specifically to our efficient construction, which restricts the size of the subproblems it solves in order to run in $O(\log(2t))$ worst-case time on round $t$ (see \sect{overview}). With unrestricted computation, an anytime forecaster (Corollary~\ref{cor:unrestricted}) reduces this overhead to a polylogarithmic factor while keeping the same simultaneous deviation term of order $\sqrt{T\log(1/\delta)}$ for high probability. Consequently, $\Vrev$ and $\Vadv$ agree up to polylogarithmic factors at every horizon:
\[
 \frac{T^{\gm}}{(\log(2T))^{3(1-\gm)}}\lesssim\Vrev
 \le\Vadv\lesssim T^{\gm}\log^{2(1-\gm)}(2T).
\]

\subsection{The weighted record game and exact characterization}\label{sec:ideas}\label{sec:related}

To identify $\gm$, we trace how calibration reduces to an online record game: first reviewing the classical $T^{2/3}$ bound, then isolating which errors persist and why SPR can be expressed on sequences with repetitions, and finally passing from binary signs to reciprocal weights so that games compose cleanly across scales.

\paragraph{The classical tradeoff and Hart's minimax thought experiment.}
Start with a thought experiment in which the current mean $\mu_t$ is revealed immediately before round $t$, \emph{even if $\mu_t$ is chosen adaptively based on past play}. (Unlike the oblivious benchmark $\Vrev$ in \sect{results}, the joint law of the means need not be fixed before play.) Partition $[0,1]$ into $n$ equal intervals and round $\mu_t$ to the midpoint $P_t$ of its cell. Rounding incurs bias at most $1/(2n)$ per round. For each midpoint $p$, put $Z_p=\sum_{t:P_t=p}(Y_t-\mu_t)$. Because $P_t$ is determined before $Y_t$ is drawn, each increment $Y_t-\mu_t$ has conditional mean zero and variance at most $1/4$. Cross terms in $\E Z_p^2$ therefore vanish, and Cauchy--Schwarz gives
\[
 \sum_p\E Z_p^2\le \frac{T}{4},\qquad
 \E\err_T\le \frac{T}{2n}+\E\sum_p|Z_p|
                \le \frac{T}{2n}+\frac{\sqrt{nT}}{2} .
\]
Balancing the two terms gives $n\asymp T^{1/3}$ and expected error $O(T^{2/3})$.

Hart's minimax argument \cite{Hart} transfers this guarantee from revealed adaptive means back to hidden means. At each history, form the game matrix of continuation values with one row per grid point and one column per binary outcome. By minimax, choosing a randomized forecast before the adversary chooses a column has the same value as choosing a grid point after observing the adversary's distribution over columns (specified by $\mu_t$). Backward induction yields $O(T^{2/3})$ for hidden means—though computing the continuation matrix requires solving the remaining forecasting problem, and the argument leaves open whether adaptivity changes the optimal exponent below $2/3$.

\paragraph{Error persistence, SPR, and sequences with repetitions.}
The classical variance bound charges for fluctuations at every grid point regardless of future means. To sharpen it, ask which accumulated errors can persist. Suppose a forecast $p$ has signed error $R_t(p)>1$. Because $|Y_{t+1}-p|\le 1$, a single outcome cannot flip the sign of $R_t(p)$. If $\mu_{t+1}<p$, replaying $p$ provides an opportunity to reduce the expected absolute error by $p-\mu_{t+1}$—though a single observation need not erase the discrepancy.

Conversely, on round $s$, condition on the past, the announced distribution $\pi_s$ and the chosen mean $\mu_s$. If $\mu_s\ge p$, the conditional expectation of $R_s(p)-R_{s-1}(p)$ is $\pi_s(\{p\})(\mu_s-p)\ge0$. By Jensen's inequality, the positive part $[R_s(p)]_+$ therefore cannot decrease in conditional expectation. An adversary that maintains $\mu_s\ge p$ on each subsequent round protects the positive error in expectation.

An equal mean $\mu_s=p$ supplies no strictly correcting drift, even though a tie destroys a strict order inequality; thus strict survival (all future means strictly above $p$ for $+$, or strictly below $p$ for $-$) gives a sufficient combinatorial certificate of persistence. (This distinction explains why the forecaster in \sect{overview} will track \emph{weak} records to be safe against ties, whereas the lower bound in \sect{adversaryoverview} must explicitly handle returns to the same rank.)

Abstracting the means to their ranks in $[n]=\{1,\ldots,n\}$ yields Dagan et al.'s SPR game \cite{Dagan} and the notion of suffix records.

\begin{definition}[Sign preservation with reuse, SPR]\label{def:spr}
Start with $n$ empty cells in a row. On each of at most $h$ moves, a pointer may stop or point to an empty cell. A labeler may erase any subset of the minus signs to its left and plus signs to its right (freeing those cells), then writes either $+$ or $-$ in the chosen cell. The pointer wants as many signs left as possible and the labeler as few. Denote the minimax value by $S(n,h)$.
\end{definition}

\begin{definition}[Records]\label{def:records}
For a sequence $x=(x_1,\ldots,x_h)\in[n]^h$, call a strict suffix minimum a \emph{positive record} and a strict suffix maximum a \emph{negative record}. The record positions of sign $\sigma\in\{+1,-1\}$ are
\[
 I_\sigma(x)=\{i:\sigma(x_j-x_i)>0\text{ for every }j>i\}.
\]
For \emph{weak records} replace $>$ by $\ge$ and write $I_\sigma^{\mathrm{weak}}(x)$ for the resulting set. We abbreviate $+1,-1$ by $+,-$ and use strict records unless we specify otherwise.
\end{definition}

In $x=(2,3,2)$, step $1$ is neither kind of strict record because of the tie at step $3$, step $2$ is a negative record, and the last step is always a record of both signs.

In SPR, the pointer may choose only empty cells and may stop before $h$ moves, yet $S(n,h)$ equals the minimax number of strict records matching their assigned signs on arbitrary sequences in $[n]^h$ (\sect{spr}). In one direction, if the SPR labeler makes every permitted erasure and follows a sign rule for sequences of length $h$, a plus survives precisely when all later moves are strictly to its right and a minus precisely when all are strictly to its left, so the occupied cells match the strict records of their assigned signs. If the pointer stops early after a nonempty play, repeating its last rank up to length $h$ replaces the last record without changing the count (and an empty play leaves count zero).

In the converse direction, to handle an arbitrary rank sequence $x\in[n]^h$ using an optimal SPR labeler, make the simulated move whenever the requested cell is empty, and on a request for an occupied cell simply copy its existing sign and skip that simulated move. Inductively, every strict record of its assigned sign remains represented by an occupied cell, so the number of surviving assigned records is at most the number of occupied cells after at most $h$ simulated moves. This justifies allowing repeated ranks in the weighted games below.

\paragraph{The calibration scaling heuristic.}
Before defining the weighted game, note what scale $n$ ranks and $h$ steps suggest for calibration. Suppose $n$ equally spaced means span a fixed interval inside $(0,1)$, so neighboring means are separated by order $1/n$. A forecast one grid point away incurs bias of order $1/n$ per round. Over $n^2$ rounds this accumulated bias reaches order $n$, matching the $\Theta(\sqrt{n^2})=\Theta(n)$ random fluctuation of a constant mean bounded away from $0$ and $1$. Thus one game step naturally corresponds to $n^2$ rounds at error scale $n$.

\paragraph{Reciprocal weights and the two game objectives.}
Consider a rank sequence $X\in[n]^h$ drawn from a known distribution and revealed one step at a time, and let $a_i,b_i$ be the probabilities conditional on the prefix $X_{1:i}$ that step $i$ becomes a positive or negative record, respectively. An optimal binary sign choice pays $\min(a_i,b_i)$ in expectation. Thus a step can contribute substantially to the binary objective only when both record probabilities are large (compare \cite{Dagan}). Moreover, $\min(a,b)$ does not multiply cleanly when composing games across two resolutions if the two levels favor opposite signs.

To restore multiplicativity, replace the binary sign with a positive weight $w_i>0$, charging $w_i$ on a positive record and its reciprocal $1/w_i$ on a negative record. Optimizing $w_i$ against $(a_i,b_i)$ yields the geometric mean:
\[
 \inf_{w>0}\frac{a_i w + b_i/w}{2}=\sqrt{a_i b_i},
\]
attained at $w_i^\star=\sqrt{b_i/a_i}$ when $a_i,b_i>0$. Geometric means multiply across independent resolutions even when the two levels favor opposite signs.

The two directions of our characterization impose slightly different requirements on the game. The adversary seeks a single input distribution on $[n]^h$ that works against every weight rule. By contrast, a game started by the forecaster can stop at any prefix, and the forecaster must control both sign sums separately rather than only their average. We first allow a known upper bound $h$ on the number of moves; the stationary rule in \sect{overview} will then work for all $h$ simultaneously.

\begin{definition}[Weighted record game]\label{def:game}
At step $i$ the adversary gives a rank $x_i\in[n]$ and a deterministic rule chooses $w_i=w(x_{1:i})>0$ from the prefix $x_{1:i}=(x_1,\ldots,x_i)$. The sign $\sigma\in\{+1,-1\}$ acts as an exponent in $w_i^\sigma$, so the two weights are $w_i$ and $1/w_i$. The value after $h$ steps is
\[
 W(n,h)=\inf_w\max_{x\in[n]^h}\frac12\left(\sum_{i\in I_+(x)}w_i+
                         \sum_{i\in I_-(x)}w_i^{-1}\right).
\]
In the \emph{prefix game}, the adversary may stop after seeing any weight and take the larger of the two sums for the sequence so far. A single rule must handle every stopping time $k\le h$, giving value
\[
 \Wpre(n,h)=\inf_w\max_{1\le k\le h}\max_{x\in[n]^k}\max_{\sigma=\pm1}
 \sum_{i\in I_\sigma(x)} w(x_{1:i})^\sigma .
\]
\end{definition}

Returning to the scaling calculation above, $h$ steps on $n$ ranks suggest an aggregate horizon of $n^2h$ rounds and cumulative error of order $nW(n,h)$. Three core properties proved in \sect{game} explain why this single game governs both the forecaster and the adversary:
\begin{enumerate}
\item \emph{Controlling every prefix (\prop{prefix}).} Controlling both sums separately at every prefix costs at most a factor of two: $W(n,h)\le \Wpre(n,h)\le 2W(n,h)$.
\item \emph{Minimax duality (\lem{duality}).} Maximizing the expected sum of geometric means over random rank sequences yields the exact fixed-length value:
\[
 W(n,h)=\max_{\text{laws of }X\in[n]^h}\E\sum_{i=1}^h\sqrt{a_i b_i}.
\]
The prefix game admits an analogous dual maximizing over \emph{two separate input laws}—one for the positive sign and one for the negative sign—on sequences of length at most $h$.
\item \emph{Supermultiplicativity (\lem{product}).} Replacing each rank of a sequence on $[n]$ by an independent inner sequence on $[r]$ within its own subinterval preserves same-sign records, so geometric means multiply:
\[
 W(nr,hk)\ge W(n,h)W(r,k),\qquad
 \Wpre(nr,hk)\ge \Wpre(n,h)\Wpre(r,k).
\]
For $\Wpre$, the inner sequences are independent given the outer path, and the next outer move determines which sign could still survive at the current outer step: before a rise we draw the inner sequence from the positive inner law, before a fall from the negative inner law, on a tie from either fixed choice, and on the final outer step from the designated sign's inner law. Qiao and Valiant \cite[Lemma~5]{QV} already used recursion on finer ranks. We will multiply weights across resolutions in the algorithm, and multiply record probabilities—while reversing the order of the inner ranks—for the oblivious adversary.
\end{enumerate}

Our second main theorem shows that the largest exponent suggested by any finite game equals $\gm$ exactly.

\begin{theorem}[Game characterization]\label{thm:characterization}
For a positive function $V$ of two positive integers, write
\[
 \Gamma(V)=\sup_{n\ge2,\,h\ge1}\frac{\log(nV(n,h))}{\log(n^2h)} .
\]
Then
\[
 \boxed{\displaystyle \gm=\Gamma(W)=\Gamma(\Wpre)=\Gamma((S+1)/2).}
\]
Equivalently, for $V$ equal to $W$, $\Wpre$, or $S$, and $\gamma\ge1/2$, we have $\gm\le\gamma$ if and only if there exists a constant $C>0$ such that $V(n,h)\le C n^{2\gamma-1}h^\gamma$ for all $n,h\ge1$.
\end{theorem}

The normalization $(S+1)/2$ reflects how weights convert to binary signs (\prop{spr}): choosing $+$ when $w_i\ge1$ and $-$ otherwise ensures that each surviving sign before the last step contributes at least $1/2$ to the weighted objective and the last step contributes at least $1$, giving $(S+1)/2\le W$. Conversely, combining two levels of $W$ while reversing the order of the inner ranks (\sect{adversaryoverview}) bounds $S(n^2,h^2)$ from below by order $W(n,h)^2/\log(2h)$. Thus all three games determine the same exponent despite differing at finite sizes.

\paragraph{Consequences and advance over earlier reductions.}
By duality and supermultiplicativity, even a two-step example yields a nontrivial lower bound on $\gm$. On $n=3$ ranks and $h=2$ steps, start at rank $2$ and move to $1$ or $3$ with equal probability. The first step has $a_1=b_1=1/2$, contributing $(w_1+1/w_1)/4\ge1/2$ in expectation, and the last step always contributes at least $1$, so $W(3,2)\ge3/2$. Repeating the product construction $k$ times gives $3^k$ ranks, $2^k$ steps, and value at least $(3/2)^k$—error scale $(9/2)^k$ at time scale $18^k$. Fixed factors and logarithmic losses disappear on taking $k$th roots, giving
\[
                    \gm\ge\frac{\log(9/2)}{\log 18}>\frac12 .
\]
Conversely, proving an upper bound $\gm\le\gamma$ requires controlling $W(n,h)$ for \emph{every} $n,h$; unit weights give $W(n,h)\le\min(n,h)\le n^{1/3}h^{2/3}$, recovering the classical $2/3$ exponent.

Retaining the exact joint dependence on both board size $n$ and duration $h$ is what closes the gap left by earlier reductions. At duration $h\approx n^\alpha$, a game value of order $n^\beta$ suggests exponent $(1+\beta)/(2+\alpha)$. When the pointer forces $cn^\beta$ signs in $\fl{n^\alpha}$ moves for every $n$, Dagan et al.\ \cite[Theorem~4.2]{Dagan} obtained this lower-bound exponent against an adaptive adversary. Under \thm{characterization}, the upper bound retains the exact same comparison $(1+\beta)/(2+\alpha)$ at every scale $\alpha>0$, while the lower bound requires witnesses only at arbitrarily large $n$ and holds already against an oblivious adversary with revealed means.

How much do we gain from the reduction alone? Keeping the SPR bound
of Dai and Fishelson~\cite{DF} unchanged, \thm{characterization} lowers
the resulting upper bound on the exponent from $0.662942288$ to below
$0.658804$ (\sect{read}). Reaching $200/329$ requires a sharper bound
on the game itself (\sect{boundoverview}).

\paragraph{Approximating $\gm$ by finite search.}
As a further consequence, \thm{characterization} makes $\gm$ approximable from below by finite computation: solving all SPR games with $n^2h\le4^m$ approximates $\gm$ within $O((\log m)/m)$ (Corollary~\ref{cor:finite}). Proving this quantitative convergence rate uses the game-splitting argument developed in \app{scale} to extract near-optimal games at prescribed scales.

\paragraph{Proof roadmap.}
Write $g=\Gamma(W)$ for the game exponent. Our task is to prove $g=\gm$ (the game comparisons in \sect{game} already give $g=\Gamma(\Wpre)=\Gamma((S+1)/2)$). The forecaster in \sect{overview} will use a uniform upper bound on $\Wpre$ to attain exponent $g$. In the other direction, high-value games in \sect{adversaryoverview} will give an oblivious law of revealed means forcing exponent $g$. Once these two directions meet, the remaining question is how large $g=\gm$ is.

\subsection{Technical overview: the efficient anytime forecaster}\label{sec:overview}

The forecaster never observes $\mu_t$, so it cannot feed true outcome means into a rank game. Instead, whenever its active errors fail to cover all possible means in $[0,1]$, it issues a query $\xi_t\in(0,1)$ to an adaptive grid. The grid's task is to propose a nearby forecast $\proposed_t$ while keeping the cumulative cost of all proposals that still count small for \emph{every} query sequence.

\begin{figure}[!htb]
\centering
\begin{tikzpicture}[x=1cm,y=1cm]
\node[box,minimum width=3.0cm,minimum height=1.02cm] (f) at (0,0) {\textbf{Forecasting}\\Algorithm~\ref{alg:master}};
\node[box,minimum width=3.05cm,minimum height=1.02cm] (r) at (5.35,0) {\textbf{Adaptive grid}\\Algorithm~\ref{alg:round}};
\node[box,minimum width=2.8cm,minimum height=.98cm] (g) at (11.85,.88){\textbf{Grouping}\\Algorithm~\ref{alg:visit}};
\node[box,minimum width=2.8cm,minimum height=.98cm] (w) at (11.85,-.88){\textbf{Weights}\\Stationary table};
\draw[arr] ([yshift=6pt]f.east)--node[above,lab]{query $\xi_t$} ([yshift=6pt]r.west);
\draw[barr] ([yshift=-6pt]r.west)--node[below,lab]{proposal $\proposed_t$} ([yshift=-6pt]f.east);
\draw[arr] ([yshift=9pt]r.east)--++(.46,0)|-node[pos=.72,above,lab]{cell index} ([yshift=4pt]g.west);
\draw[barr] ([yshift=-4pt]g.west)-|node[pos=.28,below,lab]{capacity $M$} ([xshift=.9cm]r.east)--(r.east);
\draw[arr] (g.south)--node[right,lab]{group and rank} (w.north);
\draw[barr] (w.west)-|node[pos=.31,below,lab]{weight $w$} ([xshift=.46cm,yshift=-7pt]r.east)--([yshift=-7pt]r.east);
\end{tikzpicture}
\caption{Architecture of the four modules. One query can visit several cells; each visit returns a batch capacity $M$ and a weight $w$. Every grid update stands once a proposal is returned, whereas only the forecast actually sampled updates its error.}\label{fig:calls}
\end{figure}
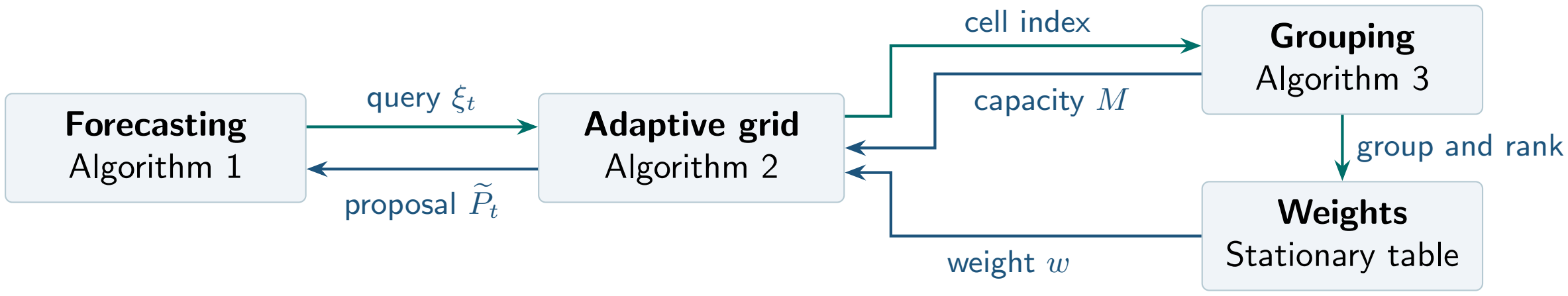

\fig{calls} shows the four-module architecture that accomplishes this. The forecaster generates $\xi_t$ from its active errors. As the adaptive grid descends through the nested cells containing $\xi_t$, it passes each cell index to a grouping layer, which tracks visit counts via a dyadic batch capacity $M$ and maps the visit to a weighted-game instance (``group'') and discrete rank. Given the group's current state and the incoming rank, a stationary table returns a weight $w$ and updates the state. These capacities and weights tell the grid when to stop descending and which nearby forecast $\proposed_t$ to propose. We walk through the four modules, then assemble their bounds to obtain $T^{g+o(1)}$ and explain how the algorithm runs in $O(\log(2t))$ time and $O(T^{1/3})$ space.

\paragraph{1. Forecasting: reducing calibration to surviving proposals.}
Every forecast $p$ is the midpoint of a dyadic cell of permanent width $\Delta_p$. Call $p$ \emph{active} if $|R(p)|>1$, so one outcome cannot flip its error sign. If $R(p)>1$, any mean at or below its left endpoint reduces its expected absolute error by at least $\Delta_p/2$; if $R(p)<-1$, any mean at or above its right endpoint works. Define
\[
 L=\max_{R(p)>1}(p-\Delta_p/2),\qquad
 U=\min_{R(p)<-1}(p+\Delta_p/2).
\]
When a sign has no active forecast, its helpful range is empty, and we set the default $L=0$ or $U=1$ solely to locate the query below. Otherwise, the helpful ranges cover $[0,L]$ and $[U,1]$.

If $L\ge U$, the two forecasts attaining $L$ and $U$ cover every possible mean and no query is needed. If $L<U$, we query the grid at the gap midpoint $\xi_t=(L+U)/2$ and receive a proposal $\proposed_t$ within $\frac32\Delta_{\proposed_t}$ of $\xi_t$. If the proposal is inactive, we play it alone; otherwise we use it as the candidate of its error sign, keeping the opposite active candidate if one exists. A sole candidate is played with probability one.

Why do two forecasts suffice? When $L\ge U$, no query is needed. For the analysis, take $p^\circ=U\in[U,L]$. For either outcome $y\in\{0,1\}$, the change in absolute error at the positive candidate is at most $y-p^\circ$ minus half its cell width. At the negative candidate the bound is $p^\circ-y$ minus half its cell width. The two outcome terms cancel if they have equal coefficients in the linear part of our bound on the expected change of a potential.

To construct that potential, we first account for the error
already present when $p$ becomes active, which is at most $2$,
and allow an additional $4\Delta_p$ each time we play $p$ as
a grid proposal during its current active period (including
the activating play). We call the positive part of what
remains of $|R(p)|$ the \emph{excess error} at $p$. The analysis tracks a potential whose slope is a capped, piecewise-linear approximation to an exponential in the scaled excess error (interpolating linearly between consecutive powers of two; see \sect{forecast}). We choose the sampling probabilities inversely proportional to these slopes. Before rounding, each candidate's probability times its slope is the same, so the two linear terms cancel. Rounding the probabilities introduces only a small residual. The leftover half-widths absorb the potential's curvature and let us control sampling fluctuations across scales. When a grid proposal is involved, the same calculation allows an extra cost proportional to its width.

Which proposals still count? As long as $R(p)>1$, every new query lies strictly to the right of $p$'s left endpoint. A query at or below that endpoint certifies that the earlier positive error has already fallen back to at most $1$. For sign $+$, we therefore count only proposals of $p$ for which \emph{all} later queries strictly exceed that endpoint, reversing the test for sign $-$ (with endpoint conventions in Definition~\ref{def:grid}). We count proposals even on rounds when the opposite candidate is sampled; because the grid's cost bound will hold for \emph{every} query sequence, the grid never has to undo a decision even though later queries depend on earlier private draws through the errors.

For a fixed prefix through round $T$, if a cell of width $\Delta$ has $C>0$ counted proposals of its midpoint for a given sign, \lem{F} allows a cost of order
\[
 \underbrace{\log_2(2T)/\Delta}_{\text{opening the midpoint (once per sign)}}
       +\underbrace{C\Delta}_{\text{for the counted proposals}} .
\]
Summing over both signs and all counted midpoints, and taking the maximum over prefixes through $T$, bounds $\max_{t\le T}\err_t$ up to constants and the $\sqrt{T\log(1/\delta)}$ deviation term. Notice how the two terms differ: opening a finer midpoint costs order $1/\Delta$ up to a logarithm (to absorb random fluctuations), whereas each counted proposal costs order $\Delta$ (for distance from the query) with no logarithm.

\emph{Comparison with earlier forecasting rules.} Fudenberg and Levine \cite{FL} calibrated via a one-round minimax strategy after initialization, and Foster \cite{Foster} and Foster and Hart \cite{FH} randomized between adjacent points of a fixed grid; here the two candidates can come from very different cell widths. Zhang \cite[Theorem~1 and Algorithm~5]{Zhang} solves a minimax calculation over candidate means with a Blackwell approachability correction, whereas our rule tracks only two extreme endpoints and makes at most one query per round. Dagan et al.~\cite{Dagan} and Dai and Fishelson~\cite{DF} bound the
error relative to the means separately from the fluctuations of the
outcomes around those means. We track the realized errors directly.
The width of each forecast's cell determines its allowance for fluctuations.

\paragraph{2. Adaptive grid: balancing scales with one-cell shifts.}
Replacing the opening coefficient $\log_2(2T)$ temporarily by $1$ (we will restore the logarithm after summing across phases), the two costs $\Delta^{-1}$ and $C\Delta$ balance at $C=n^2$ proposals for width $\Delta=1/n$, matching the time scale of \sect{ideas}. Liu et al.~\cite{LLR} construct partitions using observations from
the previous epoch. Huang et al.~\cite{HMRZ} split dyadic cells
according to the probability mass assigned to them. Our efficient
grid counts visits, including visits that continue to finer levels,
and keeps coarser midpoints available for reuse.

During each phase (introduced below), the grid fixes a power-of-two branching factor $B$ and builds a $B$-ary tree of nested cells on $[0,1)$, with resolution $n_\ell=B^\ell$ and width $\Delta_\ell=1/n_\ell$ at level $\ell$. A query $\xi_t$ descends the cells containing it from coarse to fine. In the efficient grid, every visit to a cell increments its count (including visits that continue deeper), and visits are partitioned into batches of power-of-two \emph{capacity} $M=1,2,4,\ldots$, each covering up to $M$ visits (and hence at most $M$ stops). Each visit at resolution $n=1/\Delta$ returns the cell's current capacity $M$ and a local weight $w$; let $u$ be the product of the weights along the path on this visit, and set $V=\max\{u,1/u\}$. For each sign, a visit to any cell along a query's path \emph{counts} if the resulting proposal counts for that sign.

In the analysis, a batch of capacity $M$ at width $\Delta$ has base charge $\min\{M\Delta,\sqrt M\}$, multiplied for sign $\sigma$ by the maximum of $u^\sigma$ over counted visits in the batch. The balancing rule stops at resolution $n$ whenever
\[
                    M\le n^2\max\{u^2,u^{-2}\}.
\]
On continuation, even the smaller multiplier $1/V$ leaves $\min\{M\Delta,\sqrt M\}/V > 1/\Delta$ at the parent scale, so the parent batch pays to open all $O(B)$ child midpoints at the next level up to a single factor of order $B^2$ (\lem{proposals}). At a stop under this rule, the larger multiplier $V$ gives $V\min\{M\Delta,\sqrt M\}\ge M\Delta$, paying for up to $M$ repeated proposals of its sign—whereas $1/V$ may be tiny.

To prevent repeated counted proposals of the weaker sign, the grid distinguishes the cell visited from the cell proposed: at a stop, it shifts \emph{one cell to the left} if $u\ge1$ and \emph{one cell to the right} if $u<1$, staying put if the shift would leave $[0,1)$. After a leftward shift, $\xi_t$ lies at or beyond the proposed cell's right endpoint, disqualifying \emph{every earlier} proposal of that midpoint for sign $-$. At the two boundaries, Definition~\ref{def:grid} counts only $+$ at the leftmost midpoint and only $-$ at the rightmost midpoint; thus when the prescribed shift is blocked, the weaker sign cannot contribute a counted exception. Consequently, for any fixed midpoint and sign $\sigma$, at most one counted proposal can occur on a stop with $u^\sigma<V$; this single exception is absorbed into the midpoint cost (when $u=1$, repeated proposals may count at multiplier $1$).

To save space, \alg{round} also stops whenever $M\le n^2(\log_2 n)^3$ so that a cell splits only after enough visits to pay for storing its children and games. Stopping due to this storage safeguard alone costs a logarithmic factor absorbed once over the entire tree (\lem{proposals}); we trace its space bound in the implementation discussion below.

\paragraph{3. Grouping visits: turning repeated visits with slack into clean games.}
Suppose a proposal counts for $+$. Because of the one-cell shift, no later query can lie more than one cell to the left of the visited cell at the stopping level, and this one-cell allowance persists at every coarser level. Splitting the $B$ children of a parent by \emph{parity} eliminates this one-cell allowance, turning every counted visit into a \emph{weak positive record} on $n=B/2$ ranks. Within a parent batch, consider grouping child visits into games by parity and capacity $M$. Call a maximal sequence of consecutive visits to one rank within a game a \emph{run}. In our grouping bound each run costs $M$, even if it consists of a single visit. We must therefore limit how often a game switches ranks, especially at large capacities. To do so, we will subdivide these games further and sometimes restart a child's visit count at zero. This raises two questions:
\begin{enumerate}
\item For each sign, we would like to retain only the largest contribution of a weak record at each rank. If a child reaches the same capacity in several batches, why can one such maximum suffice?
\item How can we bound the total cost of the runs across all games by a constant times the number of visits to the parent?
\end{enumerate}

Within each parity list, give each child a \emph{side label}—either $\mathrm{L}$ (left) or $\mathrm{R}$ (right), initially $\mathrm{R}$—and a visit count; side labels depend only on the order of visits, never on forecast errors. On a visit to rank $a$, set all ranks strictly below $a$ to $\mathrm{L}$ and all ranks strictly above $a$ to $\mathrm{R}$, leaving the label at $a$ unchanged. Whenever a child's side label changes, reset its count to zero and discard its descendants. Between resets, visits form batches of doubling capacity $M=1,2,4,\ldots$, each with fresh counts, side labels and games for its children. Within one parent batch, visits sharing the same parity, side label, and capacity form a \emph{group} playing one weighted game; let $h$ denote the number of runs in that group.

How does this answer the first question? Crucially, every counted visit is a weak record in the \emph{full parity list} before we filter by side label (filtering first could create extra weak records across resets). After a weak positive record at rank $a$ in the full parity list, every subsequent visit in that list has rank at least $a$, so the side label at $a$ can change at most once (from $\mathrm{R}$ to $\mathrm{L}$). Fixing the side label and capacity therefore rules out intervening resets, placing all counted visits at rank $a$ in this group into a \emph{single} batch covered by one game entry.

For the second question, the side labels serve two purposes. They separate visits that would otherwise alternate in the same game, and whenever a child's label changes, that child must rebuild its count before it can return to a large capacity. Consider alternating visits to ranks $2,1,2,1,\ldots$ in one parity list: at capacity $M$ the two ranks can produce $2M$ runs together, yet rank $2$ keeps label $\mathrm{R}$ and rank $1$ keeps label $\mathrm{L}$, leaving just one run in each game. In general, for a parent batch with $S$ child increments (at most its capacity $A$), the capacity-weighted sum of runs across all child groups satisfies $\sum_{\text{groups}} Mh\le 5S\le 5A$ (\lem{G}).

\paragraph{4. Stationary weights: one horizon-free table per branching factor.}
Each group on $n=B/2$ ranks maintains two length-$n$ arrays of \emph{per-rank record maxima} (zeros for unrecorded ranks): the largest weight of a surviving weak positive record and the largest reciprocal of a surviving weak negative record at each rank. Sum each array and round the larger of the two sums up to a power of two (minimum $1$) to obtain the state's \emph{class}. The \emph{lifetime} of a state is the largest number of further moves for which we can guarantee that its class does not increase, counting a drop below its initial class as immediate success (the lifetime may be infinite). On each incoming rank, try power-of-two weights in $[1/B,B]$ and choose one minimizing the next class; among ties, choose the successor with the longest lifetime, breaking any remaining tie by the smaller weight. Because this reply depends only on the two arrays of maxima and the incoming rank, all groups with the same branching factor $B$ share one precomputed table.

After $h$ runs, each array sums to at most $8\Wpre(B/2,h)$, simultaneously for all $h$, without knowing $h$ in advance (\lem{W}). To see why, fix $h$ for the analysis, put $W_*=\Wpre(B/2,h)$, and let $K$ be the smallest power of two at least $4W_*$. Weak records counting runs have the exact same prefix value $W_*$ as strict records (\lem{weak}). From any class below $K$, the existing entries sum to at most $K/2$ in each array, and a fresh rounded optimal $h$-step strategy from all-zero arrays adds at most $2W_*\le K/2$ to each sum, keeping both sums at most $K$.

Thus if the smallest available successor class on entry from below is $K$, the fresh strategy offers a successor with enough lifetime for the remaining runs, and the lifetime tie-break chooses a successor at least as good. While the rule stays in class $K$, starting a new run decreases
the lifetime by at most one. An immediate repetition cannot
decrease it at all, since replaying the preceding weight would
leave both arrays unchanged. A drop below $K$ makes the comparison with a fresh strategy available again. Hence neither array sum ever exceeds $K<8W_*$ during the first $h$ runs.

\paragraph{Combining levels to obtain $T^{g+o(1)}$.}
We can now assemble the four modules down the $B$-ary tree. Interpolating the base batch charge via $1/2\le g\le 1$ gives
\[
       \min\{M\Delta,\sqrt M\}
       \le (M\Delta)^{2g-1}(\sqrt M)^{2-2g}
       =\Delta^{2g-1}M^g .
\]
For a fixed sign $\sigma$, the proof therefore replaces each batch's original charge by the larger interpolated charge $\Delta^{2g-1}M^g$ multiplied by the maximum path multiplier $u^\sigma$ on its counted visits (taking zero for an empty maximum), and uses this same interpolated charge for both parents and children.

Fix a parent batch of capacity $A$ at width $\Delta$. On any counted visit to a child batch, the multipliers satisfy $u_{\mathrm{child}}^\sigma=u_{\mathrm{parent}}^\sigma w^\sigma$ (so the local factor for $-$ is $1/w$). We first pull out the maximum inherited multiplier $u_{\mathrm{parent}}^\sigma$ over the parent's counted visits, together with the child width factor $(\Delta/B)^{2g-1}$. Within one child group of common capacity $M$ and $h$ runs, the stationary bound $8\Wpre(B/2,h)$ and the definition of $g=\Gamma(\Wpre)$ give
\[
 M^g \Wpre(B/2,h)\lesssim B^{2g-1}(Mh)^g .
\]
Because the grouping guarantee gives $\sum_{\text{groups}} Mh\le 5A$, how do we sum this over all child groups? Small capacities up to $A/B^2$ sum geometrically using the trivial game bound $B/2$ (contributing $O(B(A/B^2)^g)=O(A^g)$). Larger capacities lie between $A/B^2$ and $A$, with at most four groups per dyadic capacity (from parity and side label), leaving only $O(\log B)$ groups; concavity of $x\mapsto x^g$ therefore yields a grouping factor of order $(1+\log B)^{1-g}$ times $B^{2g-1}A^g$. Multiplying by the child width factor now cancels the power of $B$ contributed by the game identically:
\[
                (\Delta/B)^{2g-1}B^{2g-1}=\Delta^{2g-1}.
\]
Thus the total interpolated charge of the children is bounded by the parent's interpolated charge times a grouping factor $L_B=C(1+\log B)^{1-g}$, where we choose the absolute constant $C$ so that $L_B\ge 2$. Starting at the root of a phase with $s$ queries and charge $s^g$, the condition $L_B\ge 2$ makes the sum over levels at most twice the bound at the deepest level $m$, yielding the within-phase bound $O(b^2 s^g L_B^m)$ \emph{with unit coefficient on the opening term} (\lem{R}), where $b=\max\{B,\log_2 n_m\}$. The next two paragraphs bound the depth, sum over phases, and restore the $\log_2(2T)$ opening factor.

\paragraph{Doubling phases and table scheduling.}
To keep $L_B^m$ subpolynomial, we want few levels—hence a large branching factor $B$—yet preparing the shared table for size $B$ takes $\exp(O(B\log\log(4B)))$ operations (\lem{W}), and enumerating the candidate states alone takes $\exp(\Omega(B\log\log(4B)))$ operations. The table for $B=2$ is ready initially. Alongside play, we prepare tables for $B=4,8,16,\ldots$ in order, advancing construction by one elementary operation on each query whose index is a fourth power. This keeps cumulative preparation work and table space at $O(T^{1/4})$ through round $T$. Whenever the query count reaches a power of two $N$, we start a fresh grid using the largest table completed so far (keeping $B$ fixed throughout that phase). Thus the selected $B$ is at most $O(\log(2N))$ and at least of order $\log N/\log\log N$ for large $N$. In phase $N$, continuing past level $\ell$ requires $n_\ell^2<M\le N$, so the deepest level satisfies $m\le 1+\log N/(2\log B)$. Substituting into $L_B^m$ bounds the cumulative grouping factor from above by $T^{\frac{(1-g)\log\log\log T+O(1)}{2\log\log T}}=T^{o(1)}$ (with the factor $1/2$ coming directly from the depth bound $m\le 1+\log N/(2\log B)$).

A new grid may propose an old forecast (for example, $3/8$ is a midpoint at level $2$ with $B=2$ and at level $1$ with $B=4$). A phase change resets the grid but leaves every forecast's state intact, so future rounds can still correct old errors. To bound the running maximum of the grid cost, truncate at any prefix and sum the within-phase maxima (including the current partial phase), because any proposal counted at the truncation was also counted within its own phase. To restore the opening cost, multiplying the sum of the within-phase bounds by $\log_2(2T)$ suffices. There are only $O(\log(2T))$ phases, so these factors and $b^2$ fit in the stated overhead. Since the forecast errors persist across phases, we apply the forecasting bound (\lem{F}) once to the entire history. This gives the $T^{g+o(1)}$ expectation bound and the simultaneous high-probability bound with the additional $O(\sqrt{T\log(1/\delta)})$ term.

\paragraph{Time and space.}
Three standard data-structure choices deliver $O(\log(2t))$ worst-case time per round and $O(T^{1/3})$ space (\sect{implementation}). First, each split cell has a node storing bit masks for side labels, valid counts, and initialized games in a constant number of words, so resets and batch changes use lazy initialization without traversing discarded descendants. Second, keeping all forecasting entries permanently in a balanced search tree keyed by midpoint (augmented with subtree extreme active endpoints) finds $L,U$ and updates the sampled entry in $O(\log(2t))$ time. Third, at resolution $n$ in phase $N$ there are at most $n$ cells, and the storage safeguard $M\le n^2(\log_2 n)^3$ ensures that splitting a cell requires more than $n^2(\log_2 n)^3$ visits; summing $\min\{n, N/(n^2(\log_2 n)^3)\}$ over dyadic resolutions bounds the number of allocated nodes in phase $N$ by $O(N^{1/3}/\log N)$. Each allocated node uses $O(\log N)$ words and can generate at most $B+2$ proposed midpoints (including shifts), accounting for all permanently stored forecast entries. Thus phase $N$ uses $O(N^{1/3})$ space, summing geometrically to $O(T^{1/3})$ overall.

\paragraph{With unrestricted computation.}
Dropping the computational constraints removes phases, $B$-ary trees, and the storage safeguard altogether (\sect{unrestricted}). At each resolution $n=2^\ell$, treat all $n$ cells as children of one permanent parent and apply the same grouping rule on that grid. The stopping test uses only the local weight $w$ returned there, with level-dependent threshold $M\le \ell n^2\max\{w,1/w\}^2$. Every visited game is updated, but only the stopping grid increments a count, making the total number of increments across all grids equal to the number of queries. Using this level-dependent stopping threshold while avoiding products across levels reduces the overhead to $\log^{2(1-g)}(2T)$ (Corollary~\ref{cor:unrestricted}). Neither forecaster takes $g$ as input.

\subsection{Technical overview: the oblivious adversary}\label{sec:adversaryoverview}

After seeing a positive error at $p$, an adaptive adversary can keep all later means above $p$, so that the positive part cannot decrease in conditional expectation. An oblivious adversary must draw the entire sequence of means before play, without knowing which error signs the forecaster will accumulate. Two main obstacles arise:
\begin{enumerate}
\item A maximizing distribution for $W(n,h)$ can have a large sum of geometric means $\sqrt{a_i b_i}$ while exhibiting severe imbalance between $a_i$ and $b_i$ (so $\min(a_i,b_i)$ may be tiny).
\item Even after balancing both survival probabilities, a return to a previously visited rank can undo earlier calibration error.
\end{enumerate}
Dagan et al.~\cite[Definition~6.1 and Lemma~7.1]{Dagan} use distinct ranks and a uniform lower bound on both record probabilities. We obtain such a bound at every observed prefix by pairing steps and then selecting a short sequence of pairs. Our sequence may revisit a rank. To handle these returns, we sum the same block contributions twice, first over records of each sign and then over all blocks.

\paragraph{1. Balancing both signs via reversed pairing.}
Start from a maximizing distribution for $W(n,h)$, which may repeat ranks. Form a two-level product as in \lem{product}—making one outer draw from this distribution and replacing each outer step by a fresh independent inner draw from the same distribution—but \emph{reverse the order of the inner ranks}, keeping the time order fixed. Now a positive record in the outer sequence paired with a negative record in the inner sequence yields a positive record in the combined sequence, and symmetrically for the negative sign. If the outer and inner steps share record probabilities $a,b$, the two combined signs therefore have probabilities at least
\[
                    a\cdot b \qquad\text{and}\qquad b\cdot a ,
\]
both equal to the square of the geometric mean. Squaring both the number of ranks and the number of steps leaves the implied exponent unchanged.

In general, for steps with positive geometric means $z=\sqrt{ab}$ and $z'=\sqrt{a'b'}$, it suffices that their optimal weights $w^\star=\sqrt{b/a}$ and $w'^\star=\sqrt{b'/a'}$ be comparable. Discard steps with $z<1/(2h)$ (which contribute at most $1/2$ in total); all remaining steps satisfy $1/(2h)\le w^\star\le 2h$, so grouping $w^\star$ by powers of two uses $O(\log(2h))$ buckets. At a \emph{matched pair} (equal bucket indices), the two optimal weights differ by at most a factor of two, so both combined record probabilities are at least $zz'/2$ (\lem{matching}). Summing over buckets via Cauchy--Schwarz costs only a factor of $\log(2h)$. This paired distribution already works against any binary sign rule, proving $S(n^2,h^2)\gtrsim W(n,h)^2/\log(2h)$ (\sect{spr}).

\paragraph{2. Selecting a bounded sequence with a uniform survival guarantee.}
For SPR we only needed a large sum over matched pairs. In calibration, error could concentrate on blocks where the relevant sign rarely survives. We therefore threshold the pairs to obtain a common conditional survival bound $p_0$ for both signs, then preserve it while limiting the sequence length.

To see the exact target, consider converting a random rank sequence of length $H\le K$ on $[N]$ into $T$ forecasting rounds. Assign ranks $1,\ldots,N$ equally spaced means in $[3/8,5/8]$ (spacing $1/(4N)$) and expand each step into a \emph{block} of $D=\fl{T/K}$ independent Bernoulli trials at its mean. Around each block mean, place a half-open near interval of radius $1/(8\sqrt D)$; it suffices to take $D\ge N^2$, that is, $KN^2\le T$, to keep the near intervals of distinct ranks disjoint. Suppose that, conditional on each prefix, each sign has probability at least $p_0$ of surviving. The block analysis below will prove $\E\err_T\gtrsim p_0\sqrt D\,\E H$. Because our construction achieves $\E H\asymp K$, the quantity to maximize is $p_0\sqrt K$.

Consider first the illustrative horizon $T=(n^2h)^2$. Let $m(t)$ be the expected number of steps with $z\ge t$ in one copy of the game, and choose $\theta>0$ maximizing $t^2 m(t)$. The expected number of matched pairs with $z,z'\ge\theta$ is at least a constant times $m(\theta)^2/\log(2h)$, and at each such pair, conditional on its prefix, each sign survives with probability at least $p_0=\theta^2/2$. In the main case we take $N=n^2$ and set the deterministic cap $K=\fl{m(\theta)^2/\log_2(2T)}$ (retaining a degenerate one-rank, one-step fallback $N=K=1$ if the floor vanishes). This choice makes $p_0\sqrt K$ proportional to $\theta^2 m(\theta)$ up to the logarithmic loss. Under the maximizing law, integrating the tail count and using $m(t)\le\min\{h,\theta^2 m(\theta)/t^2\}$ links the threshold directly back to $W(n,h)$:
\[
 W(n,h)=\int_0^1 m(t)\dd t\le 2\theta\sqrt{h\,m(\theta)},
\]
which yields $p_0\sqrt K\gtrsim W(n,h)^2/(h\sqrt{\log_2(2T)})$ (\lem{word}).

The matched-pair count is controlled only in expectation, whereas the block construction requires a deterministic cap $H\le K$. Divide each path's retained matched pairs into consecutive \emph{full} segments of length $K$, followed by at most one shorter segment. Why not draw a path first and then choose uniformly among its segments? Suppose two equally likely continuations through a retained history yield one segment and four segments. The segment containing that history is then chosen with probability $1$ or $1/4$, favoring the first continuation four to one. Instead, give each segment its path's mass and normalize once over all segments (\lem{retain}). Every continuation through a selected history receives the exact same global multiplier, so both signs retain conditional probability at least $p_0$ given the displayed prefix. Moreover, if $R$ pairs are retained on a path, it contributes $\ceil{R/K}$ segments, so common normalization gives $\E H=\E R/\E\ceil{R/K}\asymp K$ whenever $\E R\gtrsim K$.

Finally, to absorb any leftover rounds after the $H$ blocks, append one independent extreme rank ($0$ or $N+1$, equally likely, mapped to mean $1/4$ or $3/4$). This preserves each sign's records with probability $1/2$, leaving conditional probability at least $p_0/2$ in the extended sequence.

\paragraph{3. Block accounting for repeated ranks.}
Because a later visit to the same rank can undo an earlier error, a block that corrects an old discrepancy need not increase the total calibration error $\err_t$. Conditioning on the realized rank sequence, we therefore define two nonnegative charges for each block: for sign $+$, take the increase over the block in conditional expected positive error at forecasts strictly below the current near interval, and add the \emph{end-of-block} conditional expected positive error inside the interval; for sign $-$, take the increase in conditional expected negative error above the interval and add its end-of-block value inside. We now sum these charges in two different ways (\sect{blocks}):
\begin{enumerate}
\item \emph{Sum along records of a fixed sign.} Along positive records the near intervals move strictly to the right. Every subsequent mean lies above the old interval, so conditional expected positive error in or below it cannot decrease. At the next positive record, all these forecasts lie below the new interval. There we charge only the increase, so the starting value we subtract covers the preceding charge. Thus the positive charges telescope to at most the final expected positive error, and symmetrically for negative records. Although defined by conditioning on the full rank sequence, each block charge depends only on the revealed prefix because the forecaster observes only past and current means. Applying the common conditional record bound $p_0/2$ bounds $\E\err_T$ from below by $\frac{p_0}{2}$ times the expected sum of both charges over all blocks.
\item \emph{Sum over all blocks.} Within a block, forecasts outside the near interval incur bias at least its radius $1/(8\sqrt D)$. To bound fluctuations on the near rounds—which the forecaster chooses adaptively—keep their outcomes and replace the far rounds, solely for analysis, by fresh independent draws from the same Bernoulli distribution. Because each forecast precedes its outcome, the completed count of ones has an exact binomial distribution, and its centered moments bound the near-round fluctuations from below. Combining far bias and near fluctuations shows that the sum of the two charges in each block is at least $c\sqrt D$ plus half the block's expected change in total error. Summing over \emph{all} blocks—including corrective ones—telescopes those half-changes to half the nonnegative expected total error at the end of the last block, yielding $\E\err_T\gtrsim p_0\sqrt D\,\E H$.
\end{enumerate}

\paragraph{Closing the characterization at every horizon.}
Putting the threshold and block estimates together at the illustrative horizon $T=(n^2h)^2$ gives
\[
 \E\err_T\gtrsim \frac{(nW(n,h))^2}{\sqrt{\log(2T)}}.
\]
Thus reversed pairing squares both the time and error scales of \sect{ideas}, up to a square-root logarithmic loss, preserving the exponent.

Repeating the product construction on one good game supplies lower bounds only at a sparse sequence of horizons. To cover \emph{every} horizon $T$, put $J=\log_2(2T)$ and allow any input game of size $n^2h\le\sqrt{TJ}$. In the main case, the cap $K=\fl{m(\theta)^2/J}$ still satisfies $Kn^4\le h^2n^4/J\le T$, and the same block estimate yields
\[
 \Vrev\gtrsim \frac{\sqrt T\,W(n,h)^2}{h\sqrt J}
 \ge \frac{(nW(n,h))^2}{J}.
\]
If instead $m(\theta)^2<J$, the tail estimate gives $W(n,h)^2/(h\sqrt J)\le 4\theta^2 m(\theta)/\sqrt J\le 8p_0$, so taking the one-step, one-rank fallback $K=N=1$ (with survival probability $1\ge p_0$) gives the same bound. To supply a near-optimal game at any prescribed size $X$, \app{scale} reuses the forecaster's cell-partition and side-label machinery to split large games into smaller ones, guaranteeing $n^2h\le X$ with $nW(n,h)\gtrsim X^g/(\log_2(2X))^{1-g}$ (\prop{scale}). Taking $X=\sqrt{TJ}$ in the display above (\prop{transfer}) yields $\Vrev\gtrsim T^g/J^{3(1-g)}$. Combining the upper bound of \sect{overview} and the lower bound of this subsection establishes
\[
 T^{g-o(1)}\le \Vrev\le \Vadv\le T^{g+o(1)}.
\]
Both limits therefore exist and coincide with $g=\gm$, with the efficient forecaster attaining $\gm$. This resolves the three questions from the opening; it remains to determine how large $\gm$ is.

\subsection{Technical overview: explicit bounds on the exponent}\label{sec:boundoverview}

\thm{characterization} reduces the problem of bounding $\gm$ to that of bounding the weighted record game. We now give explicit bounds in both directions.

\begin{theorem}[Explicit bounds on the exponent]\label{thm:explicit}
For every $n,h\ge1$,
\[
 W(n,h)\le \Wpre(n,h)\le\min\big\{n,\,(nh^4)^{25/154}\big\},
  \qquad 0.58008<\gm\le\frac{200}{329}<0.608 .
\]
\end{theorem}

The two upper bounds on $\Wpre(n,h)$ meet at $h=n^{1.29}$, where $n\Wpre(n,h)\le n^2$ and $n^2h=n^{3.29}$. This crossover controls all durations: writing $h=n^\alpha$, the implied upper exponent $\log(n\min\{n,(nh^4)^{25/154}\})/\log(n^2h)$ rises with $\alpha$ up to $\alpha=1.29$ and falls thereafter, peaking at $2/3.29=200/329$. In SPR, this implies that for every fixed $0<\alpha<1.29$, the pointer can force only $o(n)$ surviving signs in $\fl{n^\alpha}$ moves.

\paragraph{Common starting point: variable-rate rank selection.}
Both explicit bounds originate from a single mechanism (\sect{selection}): deleting other steps from a rank sequence preserves every record we keep, and the segment-sampling rule of \lem{retain} lets us control conditional record probabilities given the shorter observed history. Consider a common finite tree whose nonroot nodes $u$ are histories carrying output ranks in $[n]$; different nodes may share the same visible rank prefix. Equip the tree with two path laws (one per sign $\sigma$, as in the dual of the prefix game with length bound $h$), and let $Q_\sigma(u)$ be the probability under the law for sign $\sigma$ of reaching $u$ and having a record of sign $\sigma$ there. Under a proposed upper exponent $\gamma$, the length-$h$ prefix game bound controls $\sum_u\sqrt{Q_+(u)Q_-(u)}\,h^{-\gamma}$ by $n^{2\gamma-1}$.

The selection lemma (\lem{budget}) generalizes this comparison by letting each history carry its own selection weight $s(u)\in[0,1]$: whenever $\E_\sigma\sum_{u\ \mathrm{on\ path}}s(u)\le 1$ under both path laws, the upper bound $\gm\le\gamma$ implies
\[
 \sum_u\sqrt{Q_+(u)Q_-(u)}\,s(u)^\gamma\le n^{2\gamma-1}.
\]
Equal weights $s\equiv 1/h$ recover the length-$h$ bound. Why does this hold? For any fixed positive weight level $t>0$, the expected number of nodes with $s(u)=t$ is at most $1/t$ under either law, so segment sampling (\lem{retain}) extracts a game of length at most $\ceil{1/t}$. Repeating the product construction on a fixed finite game produces only polynomially many distinct product weight levels in the number of copies, so extracting the dominant level loses no exponent. The two bounds diverge in how they choose $s$: the upper bound specializes $u$ to a rank prefix $v$ and favors prefixes that are easy to identify, whereas the lower bound specializes $u$ to a generator history $\mathcal H_i$ and favors histories from which both signs have a substantial chance of surviving.

\paragraph{Upper bound: from hiding a prefix to enlarging intervals.}
Draw a \emph{hidden prefix} $V$ from a finitely supported law $\lambda$ on nonempty rank sequences in $[n]$, and show an observer an \emph{observed extension} $Y$ of $V$ (possibly $V$ itself). How uncertain can the observer remain about where the hidden prefix ends? Let $H_0$ be the largest conditional entropy $H(V\mid Y)$ when $V$ is a prefix of $Y$, and let $H_+,H_-$ be the corresponding maxima when $V$ must end at a positive or negative record of $Y$, respectively, choosing the extension coupling separately in each case. With $\overline H=(H_++H_-)/2$, \thm{entropy} proves that the maximum of $\overline H$ over laws supported on lengths at most $h$ equals $\log\Wpre(n,h)$, and that
\[
 \gm=\sup_{n\ge2,\,\lambda}
          \frac{\log n+\overline H}{2\log n+H_0}.
\]
Applying selection at the true exponent bounds every entropy ratio by $\gm$; conversely, the finite identity for the prefix game shows that an upper bound on every entropy ratio bounds $\gm$. Because knowing the length of $V$ determines $V$ inside $Y$, any law supported on lengths at most $h$ satisfies $H_0\le\log h$. Proving an upper bound on $\gm$ therefore amounts to limiting how much \emph{both} record-restricted lists can conceal relative to the ordinary prefix list. Our target inequality is
\[
 2\beta\overline H\le H_0+\tfrac14\log n \qquad\text{with }\beta=\frac{77}{100}.
\]
Using $H_0\le\log h$ and $\max_{|V|\le h}\overline H=\log\Wpre(n,h)$, this immediately implies $\Wpre(n,h)^{2\beta}\le n^{1/4}h$, i.e., $\Wpre(n,h)\le(nh^4)^{25/154}$, giving $\gm\le 200/329$.

To connect the entropy ratio to the selection bound and reduce our target to leaves, we introduce a sequential \emph{prefix scan} (\lem{select}). Given an observed extension, list all prefixes of \emph{positive $\lambda$-mass} eligible for scan type $j\in\{0,+,-\}$ from shortest to longest (all prefixes for $j=0$, positive records for $j=+$, and negative records for $j=-$). At a listed prefix $u$ of mass $c=\lambda(u)$, let $d$ be the total mass of its proper extensions in which it remains listed; stop with probability $c/(c+d)$ and continue with probability $d/(c+d)$ (written $1/b$ when $d>0$; at $d=0$ the scan stops). Call a positive-mass prefix with $d=0$ a \emph{leaf of type $j$}, meaning no positive-mass proper extension keeps it on the list of type $j$ (a prefix may be a leaf for one sign yet still have ordinary extensions). Let $r_j(v)$ be the probability that the scan of type $j$ selects $v$ on any input listing it (well defined because the list through $v$ depends only on $v$), setting $r_j(v)=0$ off the support.

For each type $j\in\{0,+,-\}$, \lem{select} chooses an optimal law on displayed leaves $Y$ of type $j$ such that, given $Y$, the scan samples the hidden prefix $V$ from its exact posterior distribution. Define $Q_0(v)$ as the probability of reaching $v$ under this ordinary leaf law, and $Q_\sigma(v)$ as the probability of reaching $v$ and having a record of sign $\sigma$ there under the leaf law for $\sigma$. For $v$ of positive $\lambda$-mass, these are precisely the probabilities of appearing on the filtered lists (preserving the earlier meaning of $Q_\sigma$ even when a path traverses zero-mass prefixes). Because a prefix must appear on the list and then be selected, we have $Q_j(v)r_j(v)=\lambda(v)$ on the support and
\[
 H_j=\E_\lambda[-\log r_j(V)],\qquad j\in\{0,+,-\}.
\]
This makes identifiability concrete: prefixes that the observer can identify more readily have larger $r_0(V)$. Taking $s(v)=r_0(v)$—which sums to at most $1$ along every observed sequence because the ordinary scan selects at most one prefix—gives under $\gm\le\gamma$
\[
 n^{2\gamma-1}
 \ge \sum_v\sqrt{Q_+(v)Q_-(v)}\,r_0(v)^\gamma
 = \E_\lambda\frac{r_0(V)^\gamma}{\sqrt{r_+(V)r_-(V)}}
 \ge \exp(\overline H-\gamma H_0).
\]
Here the first inequality is selection under $\gm\le\gamma$, the equality uses $Q_\sigma r_\sigma=\lambda$ on the support, and the last inequality is Jensen. Taking logarithms and setting $\gamma=\gm$ gives $\log n+\overline H\le\gm(2\log n+H_0)$. This proves the claimed upper bound on every entropy ratio.

To reduce our target inequality to leaves, fix $n,h$ and consider the separate optimization maximizing $2\beta\overline H-H_0$ over laws $\lambda$ supported on lengths at most $h$. Setting $p_\lambda(v)=r_+(v)r_-(v)$ (the probability that independent $+$ and $-$ scans both select $v$ on input $v$ itself), the objective is $\E_\lambda[\log(r_0(V)/p_\lambda(V)^\beta)]$. By the equality case in the entropy proof (\sect{select}), an optimal law equalizes this ratio across its support:
\[
 r_0(v)\,p_\lambda(v)^{-\beta}=\exp(2\beta\overline H-H_0)
\]
for every $v$ of positive mass. Under the optimal ordinary leaf law, the identity $Q_0(v)r_0(v)=\lambda(v)$ shows that each \emph{prefix leaf} (a leaf of type $0$, having no proper extension of positive mass) is displayed with probability $\lambda(v)/r_0(v)$. Averaging over prefix leaves cancels $r_0(v)$ and gives
\[
 \exp(2\beta\overline H-H_0)
 =\sum_{v\ \mathrm{leaf}}\frac{\lambda(v)}{r_0(v)}\,r_0(v)p_\lambda(v)^{-\beta}
 =\sum_{v\ \mathrm{leaf}}\lambda(v)\,p_\lambda(v)^{-\beta}.
\]
The first equality uses the maximizing law $\lambda$. To prove the entropy bound, it therefore suffices to show that the last sum is at most $n^{1/4}$ for \emph{every} finitely supported law $\lambda$ (\lem{rank}). At a leaf, every scan stops upon arriving, so $p_\lambda(v)$ is simply the product of the continuation probabilities $1/b$ encountered along the two scans.

To prove this leaf inequality, we translate the scan probabilities into growing intervals. Assign each sequence $v$ of positive mass an interval $[0,M_v]$ (initially $M_v=1$) and a \emph{rank subinterval} for its last rank, and enlarge the intervals so as to satisfy two obligations simultaneously:
\[
 \sum_{v\ \mathrm{leaf}}\lambda(v)M_v\le 1,\qquad
 p_\lambda(v)^{-\beta}\le n^{1/4}M_v\quad\text{at every leaf}.
\]
Combining these two inequalities gives the leaf bound immediately.
\begin{itemize}
\item \emph{Controlling total weighted length (first obligation).} Process nonleaves $u$ in prefix order. For sign $+$, proper positive-record extensions of $u$ all end to its right (and to its left for $-$). Whenever the total mass $d$ of these extensions is positive, let $D$ be the distance from $u$'s rank subinterval to the relevant end of $[0,M_u]$ and let $1/b=d/(c+d)$ be the continuation probability (with $c=\lambda(u)$). Enlarge each corresponding extension's interval by $(b-1)D$. Weighted by their masses, the total length added is $d(b-1)D=cD$. Because the two distances lie on opposite sides of $u$'s rank subinterval, their sum is at most $M_u$, so summing over both sides costs at most the discarded weighted length $cM_u$. Thus total weighted length never increases, leaving $\sum_{v\ \mathrm{leaf}}\lambda(v)M_v\le 1$ at termination.
\item \emph{Four-point volume and transport (second obligation).} Draw four independent uniform points on $[0,M]$, then draw a point uniformly from the middle $3/7$ of their range, and measure a subinterval by $M^4$ times the probability that this final point lands in it (\sect{cells}). Each rank begins with measure $1/n$; the fourth root $n^{1/4}$ comes from comparing this initial measure $1/n$ with the total measure $M_v^4$. The difficult step is to transport the rank subintervals as intervals enlarge so that each continuation factor $b$ multiplies a rank subinterval's measure by at least $b^{4\beta}$ while preserving order across unequal interval lengths (sampling from the full range cannot meet the local growth requirement for $\beta$ in this update). Multiplying across both scans at any leaf $v$ yields $p_\lambda(v)^{-4\beta}/n\le M_v^4$, hence $p_\lambda(v)^{-\beta}\le n^{1/4}M_v$, completing the upper bound $\gm\le 200/329$.
\end{itemize}

As a separate consequence of \lem{select}, choosing a suitable full-support law $\lambda$ on all nonempty rank sequences of length at most $h$ (which need not be the optimizer above) makes the scan-derived rule $w(v)=\sqrt{r_+(v)/r_-(v)}$ arbitrarily close to minimax optimal on the prefix game, with a single guarantee for every input (\sect{select}).

\paragraph{Lower bound: from two continuations to a quantitative walk estimate.}
For the lower bound, consider a single finite rank generator of fixed length $h$ on $[n]$ whose full history $\mathcal H_i$ through step $i$ may contain more information than its visible rank prefix. Imagine continuing the generator twice, independently from $\mathcal H_i$. If $\widetilde a_i,\widetilde b_i$ are the positive and negative record probabilities conditional on $\mathcal H_i$, the probability of a positive record in the first continuation and a negative record in the second is $\widetilde a_i\widetilde b_i$.

Using this single generator for both signs in the selection bound with $q=1/(2-2\gamma)$ ($1/2\le\gamma\le 2/3$), put $Z=\E\sum_{i=1}^h(\widetilde a_i\widetilde b_i)^q$. Because the final step is always a record of both signs, we have $Z\ge 1$, so the selection weights $s_i=(\widetilde a_i\widetilde b_i)^q/Z$ lie in $[0,1]$ and have expected sum $1$. Since $\frac12+q\gamma=q$, the selection sum becomes $Z^{1-\gamma}=Z^{1/(2q)}$, establishing the forward implication of the moment characterization (Corollary~\ref{cor:moments}):
\[
 \gm\le\gamma\quad\Longleftrightarrow\quad
 \left(\E\sum_{i=1}^h(\widetilde a_i\widetilde b_i)^q\right)^{1/(2q)}
 \le n^{2\gamma-1}
 \quad\text{for every finite generator on $[n]$, $n\ge2$.}
\]
For the converse, take the observed rank prefixes as histories under a maximizing law of the fixed-length game; H\"older's inequality gives $W(n,h)\le h^\gamma Z^{1/(2q)}$, so the moment bound implies the required game bound for every $n,h$. In particular, any single finite generator violating this moment inequality at $\gamma$ forces $\gm>\gamma$ (and also constructs a hidden-prefix law violating the corresponding entropy inequality; see \sect{select}). Because a record requires the future to stay on one side of the current rank, and because $q>1$ for $\gamma>1/2$ amplifies histories where both futures are plausible, we seek a generator with high variability across histories from which either direction can launch a long excursion.

We construct such a generator by placing a binary \emph{edge sign} $\epsilon_k\in\{-1,1\}$ on the edge joining ranks $k$ and $k+1$, fixing boundary signs $\epsilon_0=-1$ on the left and $\epsilon_n=1$ on the right. At the current rank, the edge sign immediately to its left is $-1$ and the one to its right is $+1$. Flip the adjacent interior edge signs, choose an available direction uniformly at random, and jump to the next rank in that direction whose adjacent edge signs are again $-1$ on the left and $+1$ on the right (\sect{walkgenerator}; compare the self-repelling walks of T\'oth and Werner \cite{TW} and Dumaz \cite{Dumaz}). Under the stationary initialization, at every step the current rank is uniform and, conditional on the rank, all remaining interior edge signs are independent fair coin flips.

How long does an excursion to one side last? For the analysis, continue the process indefinitely beyond its first $h$ outputs. At output $i$, just $h-i$ more outputs strictly to the right suffice for a positive record, so a rightward departure followed by at least $h$ visits on that side is a sufficient event at every $i\le h$. Suppose the generator outputs $X_i=j$ and the next move is to the right. Count visits to $j+1,j+2,\ldots$ before returning to a rank at most $j$. There is exactly one visit to $j+1$, even if the first move skips it. Until the first zero count, the change from one count to the next is half the change in the intervening edge sign.

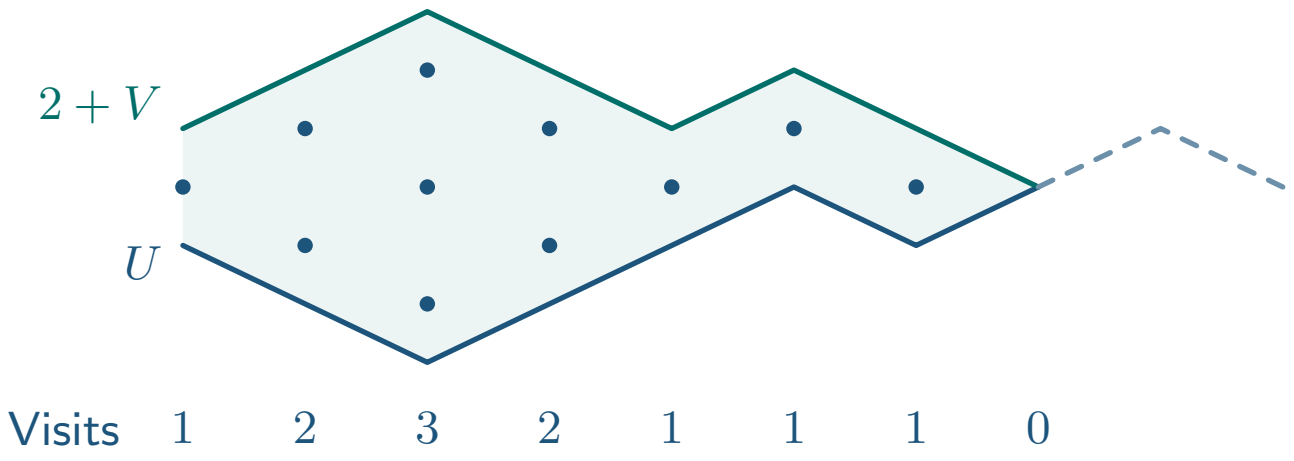
\begin{figure}[!htb]
\centering
\begin{tikzpicture}[x=23pt,y=11pt,line cap=round,line join=round]
\fill[sea!7] (0,0)--(1,-1)--(2,-2)--(3,-1)--(4,0)--(5,1)--(6,0)--(7,1)--(6,2)--(5,3)--(4,2)--(3,3)--(2,4)--(1,3)--(0,2)--cycle;
\draw[blue,line width=1pt] (0,0)--(2,-2)--(5,1)--(6,0)--(7,1);
\draw[sea,line width=1pt] (0,2)--(2,4)--(4,2)--(5,3)--(7,1);
\draw[blue!65,line width=1pt,dashed] (7,1)--(8,2)--(9,1);
\node[anchor=east,font=\footnotesize,text=sea] at (0,2.4) {$2+V$};
\node[anchor=east,font=\footnotesize,text=blue] at (0,-.3) {$U$};
\foreach \a/\b in {0/1,1/0,1/2,2/-1,2/1,2/3,3/0,3/2,4/1,5/2,6/1}
  \fill[blue] (\a,\b) circle[radius=1.45pt];
\foreach \x/\h in {0/1,1/2,2/3,3/2,4/1,5/1,6/1,7/0}{
 \node[lab,anchor=north] at (\x,-2.5) {$\h$};
}
\node[lab,anchor=north east] at (-.35,-2.5) {Visits};
\end{tikzpicture}
\caption{The two walks after a rightward move. Starting at $d=0$, column $d$ counts visits to $j+1+d$ before return. Each dot represents one visit. The walks meet in column 7, so the eleven visits shown are all the visits before return.}\label{fig:walks}
\end{figure}

At output $i$, before departure, the sign $\epsilon_j$ is $+1$. Reading the remaining interior edge signs to its right, $\epsilon_{j+1},\epsilon_{j+2},\ldots$, as increments gives a simple random walk $U$ from zero. Reading the edge signs left on return gives the increments of
a second walk starting at $2$. The two walks evolve independently
until they meet or reach the boundary. Each visit count is half the gap between the two walks until they meet and zero thereafter, and their sum is the excursion duration (\fig{walks}).

A half-gap of order $\sqrt m$ sustained over $m$ ranks gives an excursion of order $m^{3/2}$ visits. This suggests taking $n=6m+1$ and $h=\ceil{m^{3/2}}$, so a starting rank in the middle third has room for $2m$ counts on each side. On the separation event—where the fresh walk stays strictly above the first walk through $m$ steps and the two finish well separated on opposite sides of zero (each at distance at least $2\sqrt m$)—the half-gap at step $m$ is at least $2\sqrt m$. Given the walks through step $m$, Kolmogorov's maximal inequality gives probability at least $1/2$ that the half-gap changes by less than $\sqrt m$ throughout the next $m-1$ steps. Those $m$ counts, starting at step $m$, each exceed $\sqrt m$ and therefore give at least $h$ visits.

For a middle rank $X_i=j$, write $U_{0:m}$ for the first walk through step $m$, and let $p_m(U)$ be the conditional probability of this separation event given $U_{0:m}$ (\sect{target}). Mallein and Mi\l o\'s \cite{MM} study how fast the conditional probability of staying above the first walk decays for almost every realization of that walk, allowing a constraint on the final gap. Here we need the $q$th moment of $p_m(U)$ over the first walk, with separate endpoint conditions on the two walks.

The generator state at output $i$ fixes the first walk. Conditioning only on $X_i=j$ and $U_{0:m}$ leaves its later increments random. Averaging over the tails of the two walks gives the first inequality below, and conditional Jensen gives the second.
\[
 \E[\widetilde a_i\mid X_i=j,U_{0:m}]\ge \tfrac14 p_m(U),\qquad
 \E[\widetilde a_i^q\mid X_i=j]\ge 4^{-q}\|p_m\|_q^q .
\]
One factor of $1/2$ comes from choosing right and the other from Kolmogorov's maximal inequality. Reflection gives the corresponding bound for $\widetilde b_i$. Given $X_i=j$, the right and left excursions use disjoint sets of independent edge signs, so the two moment bounds multiply. Since the probability of a middle rank is at least $1/3$ at every output and $1\le q\le 3/2$, summing over the $h$ output times gives $Z\gtrsim h\|p_m\|_q^{2q}$. For a proposed upper exponent $\gamma$, the record-moment criterion therefore requires
\[
 h^{1/(2q)}\|p_m\|_q\lesssim n^{2\gamma-1},\qquad
 \|p_m\|_q\lesssim m^{-(5-7\gamma)/2}.
\]
At $\gamma=0.58008$, the required decay is at least as fast as $m^{-0.46972}$.

Why can $\|p_m\|_q$ decay more slowly than typical survival? The walks can stay apart either because the first walk is unusually low or because the second is unusually high. Because $q>1$, the moment favors the first mechanism: a single unusually low first walk makes it easy for \emph{many} independent continuations to stay above it, whereas a high second walk helps only one.

To turn this into a lower bound on $\|p_m\|_q$, we observe the rescaled walks at geometrically spaced times and pass to the Gaussian limit; reflection accounts for crossings between observations. In this limit the normalized sum evolves freely, and the positive gap can be represented by the norm of a three-dimensional Gaussian process with a telescoping factor. H\"older's inequality lets us lower-bound $\|p_m\|_q$ by weighting survival with a power of a likelihood ratio computed from the first walk alone. We evaluate the test under a separate change of law for both walks that lowers their average and widens their gap. The first walk then tends to stay low but need not be Gaussian or Markov. We choose the test so that its logarithm contains no products of consecutive observations. Its expected logarithm thus depends only on marginal means and variances. An explicit choice of law contradicts the required decay $m^{-0.46972}$ at $\gamma=0.58008$, establishing $\gm>0.58008$.

\paragraph{Outlook.}
Returning to forecasting, \thm{characterization} identifies the minimax calibration exponent $\gm$ exactly in terms of the weighted record game and SPR, while its exact numerical value within $(0.58008,200/329]$ remains open. Crucially, the efficient anytime forecaster of \thm{main} already attains $\gm$ without knowing its value, so any future improvement to the upper bound on the game strengthens the guarantee of the same algorithm without modifying it.

\paragraph{Concurrent work.}
Two concurrent works appeared on arXiv in December 2026.
Chen~\cite{Chen} obtains $0.5548\le\gm\le0.655738$ and develops obstructions for their game reductions and those of Dagan et al.~\cite{Dagan}.
Zou~\cite{Zou} also characterizes $\gm$ exactly via SPR and proves that
adaptive and oblivious adversaries yield the same exponent, and obtains $0.5711468219<\gm\le 3000/4703$, but does not provide a polynomial-time forecaster attaining the optimal exponent.

\paragraph{Organization.}
\sect{game} develops the weighted record game and the rank-selection results used throughout the paper. Sections~\ref{sec:algorithm} and~\ref{sec:lower}, together with \app{scale}, prove \thm{main}, Corollary~\ref{cor:confidence}, and \thm{characterization}. Sections~\ref{sec:explicit} and~\ref{sec:numerical} prove the upper and lower bounds in \thm{explicit} (with technical verifications in \app{shape}) and can each be read directly after \sect{game}. \app{storage} presents a smaller weight table and a single-phase variant for a known horizon.

\section{The weighted record game}\label{sec:game}

The forecaster needs a rule that controls both sums of weights whenever play stops. The oblivious adversary needs a distribution of ranks that works against every rule. We first relate these two requirements, then show why choosing signs or choosing weights leads to the same exponent $g=\Gamma(W)$. We use $g$ for the game exponent through \sect{lower}, where the two calibration bounds will identify it with $\gm$.

A weight is chosen at a prefix, but later ranks determine whether it counts. The following notation lets us keep track of both sequences.

All rank sequences are finite and nonempty unless stated otherwise. For a sign $\sigma$ we write
\[
 u\preceq_\sigma v\quad\Longleftrightarrow\quad u=v_{1:i}\text{ for some }i\in I_\sigma(v).
\]
Thus $u$ is a record prefix of $v$. Write $u\prec_\sigma v$ if also $u\ne v$. Once we know that $u$ counts in $v$, we can recover all the earlier records of that sign from $u$ alone. Indeed, for $+$ all ranks after $u$ exceed its last rank, which in turn exceeds the last rank of each earlier positive record of $u$. An earlier step that failed the test in $u$ still fails it in $v$. Reverse the inequalities for $-$.

\subsection{Duality and products}\label{sec:duality}

For a fixed law of the ranks we can optimize the weight at each prefix separately. We show how to choose laws giving near-optimal weights against every sequence. We allow a known factor $c(u)\ge0$ multiplying both contributions at prefix $u$, so that a record of sign $\sigma$ contributes $c(u)w(u)^\sigma$. The usual game has $c=1$. In \sect{select} we will use the probability of selecting the prefix to set $c$.

\begin{lemma}[Record probabilities]\label{lem:duality}
Let $V_+,V_-$ have arbitrary laws on sequences of one to $h$ ranks in $[n]$ and put $Q_\sigma(u)=\Prb(u\preceq_\sigma V_\sigma)$. The prefix game with factors $c$ has value
\begin{equation}\label{eq:factored}
 B(c)=\max_{V_+,V_-}\sum_u c(u)\sqrt{Q_+(u)Q_-(u)},\qquad B(1)=\Wpre(n,h).
\end{equation}
Requiring a common law of length exactly $h$ gives the corresponding fixed-length value. In particular, for a random $X\in[n]^h$ let $a_i,b_i$ be the positive and negative record probabilities given $X_{1:i}$. Then
\begin{equation}\label{eq:dual}
 W(n,h)=\max_{\text{distributions on }[n]^h}\E\sum_{i=1}^h\sqrt{a_i b_i}.
\end{equation}
\end{lemma}

\begin{proof}
Write $B$ for the indicated maximum in either game and $b_u=c(u)\sqrt{Q_+(u)Q_-(u)}$. For a common law, $b_u$ at length $i$ is $c(u)\Prb(X_{1:i}=u)\sqrt{a_i b_i}$ on prefixes of positive probability, giving \eqref{eq:dual} when $c=1$. For any rule,
\[
 \sum_u b_u\le\tfrac12\sum_{\sigma,u}Q_\sigma(u)c(u)w(u)^\sigma
 \le \text{worst-case payoff}.
\]

\step{Weights from the maximizing laws}
Keep the $N$ prefixes with $c(u)>0$ where both signs are possible. Elsewhere at most one sign can contribute, so we can make the total there arbitrarily small. Below we sum only over retained prefixes and set $\lambda,r_\sigma$ to zero elsewhere. If $N=0$ we are done. Maximizing $\sum_u b_u$ alone could leave some retained $Q_\sigma(u)$ equal to zero, making the ratios used to construct the weights undefined. To keep all these probabilities positive, we maximize
\[
 \sum_u\left(b_u+\frac{\varepsilon}{N}\log b_u\right)
\]
over the allowed laws, for $\varepsilon>0$, with $\log0=-\infty$. A maximizer exists by compactness and has every retained $b_u>0$, since uniform laws give finite value. To see which weights this gives, note that the derivative of each summand with respect to $\log b_u$ is $b_u+\varepsilon/N$. Normalize these derivatives to a probability law $\lambda$ and put
\begin{equation}\label{eq:uniformratio}
 \lambda(u)=\frac{b_u+\varepsilon/N}{\sum_v b_v+\varepsilon},
 \qquad r_\sigma(u)=\frac{\lambda(u)}{Q_\sigma(u)},
 \qquad \frac{b_u}{\lambda(u)}\le B+\varepsilon .
\end{equation}
Mix the maximizing laws a fraction $t$ toward any allowed pair $Q'$. The right derivative of the objective at zero, divided by $\sum_v b_v+\varepsilon$, satisfies
\[
 0\ge \tfrac12\sum_{\sigma,u}\lambda(u)
 \frac{Q'_\sigma(u)-Q_\sigma(u)}{Q_\sigma(u)}
 =\tfrac12\sum_{\sigma,u} Q'_\sigma(u)r_\sigma(u)-1 .
\]
In the prefix game varying one law at a time gives $\sum_u Q'_\sigma(u)r_\sigma(u)\le1$ for each sign. In particular $r_\sigma$ sums to at most one on every record list of that sign.

Take $w(u)=\sqrt{r_+(u)/r_-(u)}$. Then $c(u)w(u)^\sigma=b_u r_\sigma(u)/\lambda(u)$. Taking point masses as the new laws bounds the required average or each separate sum by $B+\varepsilon$ on the retained prefixes. Let $\varepsilon$ and the remaining contributions tend to zero.
\end{proof}

We can now multiply lower bounds by refining ranks. Replace each occurrence of a rank by a sequence of finer ranks in its interval. A record of the same sign at both levels remains a record in the combined sequence.

\begin{lemma}[Ordered product]\label{lem:product}
For all positive integers $n,h,r,k$,
\begin{equation}\label{eq:product}
 W(nr,hk)\ge W(n,h)W(r,k),\qquad
 \Wpre(nr,hk)\ge\Wpre(n,h)\Wpre(r,k).
\end{equation}
\end{lemma}

\begin{proof}
The construction works for any laws at the two resolutions, including laws on paths with extra labels. For \eqref{eq:product} take maximizing laws in \lem{duality}, using a common law for both signs at each resolution in the fixed-length game. For sign $\sigma$ draw the outer sequence from its law for $\sigma$. Replace each outer rank $x$ by an inner sequence of finer ranks, mapping inner rank $y$ to $r(x-1)+y$.

In the prefix game, the two laws may differ. The dual takes a geometric mean at each \emph{common} history. If the completed inner sequences revealed which sign we had chosen, one of the two probabilities there could vanish. We therefore give those sequences the same conditional law for either sign once the outer prefix is fixed.

How can we do this while preserving the records we need? A nonfinal outer record can only be positive before a rise and negative before a fall. Given the outer sequence, draw the inner sequences independently, using the inner law for $+$ before a rise, for $-$ before a fall, either fixed choice before a tie and the law for $\sigma$ at the final outer step.

Write $X$ for the outer sequence and $Y_i$ for the inner sequence at step $i$. A combined history $\omega$ in $Y_i$ gives the outer prefix $u=X_{1:i}$, the completed inner sequences and the current inner prefix $v$. We mark a boundary only upon entering the next inner sequence. In particular, $\omega$ does not say whether the current inner sequence ends here.

Let $E$ be the event that the first $i-1$ inner sequences are exactly those in $\omega$. For every outer sequence extending $u$, the same choices of inner laws generate these sequences, since $u$ specifies the rank following each of them. Write $c$ for the probability of $E$ under these choices. On $u\preceq_\sigma X$, $Y_i$ uses the inner law for $\sigma$, whether $i$ is final or followed by a move in direction $\sigma$. If also $v\preceq_\sigma Y_i$, the current rank is a record in the combined sequence. Thus
\begin{equation}\label{eq:prefixproduct}
 Q_\sigma(\omega)\ge
 \Prb_\sigma(E,\ u\preceq_\sigma X,\ v\preceq_\sigma Y_i)
 =c\,Q_\sigma^{\rm out}(u)Q_\sigma^{\rm in}(v).
\end{equation}
Take geometric means and sum. For each $u,v$ the probabilities $c$ sum to one over the completed inner sequences, giving the product of the two values. Merging histories with the same rank prefix only increases the sum by Cauchy--Schwarz. This proves both inequalities by \lem{duality}. We may also retain the histories as labels when iterating the construction. Only ranks enter the record comparisons.

\end{proof}

\paragraph{Reversing the inner ranks.}
Take fixed lengths, a common law for both signs at each level, and no labels. The combined prefix reveals the outer and current inner prefixes and all completed inner sequences. Since the sequences were drawn independently, the two continuations remain independent given this information, each with the law determined by its own prefix.

Let $(a,b)$ and $(a',b')$ be the conditional record probabilities at the outer and inner steps. Records of the same sign at both levels suffice for a combined record, giving lower bounds $aa'$ and $bb'$. Reflecting the inner ranks by $y\mapsto r+1-y$ swaps the inner signs without changing what the prefix reveals. The resulting bounds $ab'$ and $ba'$ let us balance the signs in \sect{match}.

\subsection{Controlling every prefix}\label{sec:prefix}

The grid might never return to a game it has started, and it needs a bound for each sign separately. To obtain both guarantees, we ask how to finish a prefix while preserving its records of one sign.

\begin{proposition}\label{prop:prefix}
An optimal prefix rule exists, and for all $n,h\ge1$,
\begin{equation}\label{eq:prefix}
 W(n,h)\le \Wpre(n,h)\le2W(n,h).
\end{equation}
\end{proposition}

\begin{proof}
The maximum at all prefixes dominates the average at the last step. For the converse, take a rule for $W$ with worst-case value $A$. We will extend each prefix so as to preserve its interior records of one sign before step $h$. For a fixed sign at most two other records in that prefix will need to be paid for, and the last step of the extension will cover them. Set the weights at ranks $1,n$ and at step $h$ to one, leaving the rule unchanged elsewhere.

Extend a prefix $x$ of length $k\le h$ to length $h$ with rank $n$. Each positive record with $1<x_i<n$ and $i<h$ remains a positive record. On the extension, the original final step contributes $w_h+1/w_h\ge2$ to twice the objective. Thus the sum of unchanged positive weights is at most $2A-2$. There is at most one positive record at rank 1. Rank $n$ can be a positive record only at the last step of the prefix, so together rank $n$ and step $h$ account for at most one more change. The modified sum is at most $2A$. Extend by rank 1 for the negative sum. Taking infima proves the comparison.

The prefix game also admits an optimal rule. Unit weights give value at most $n$. Any rule achieving at most $n$ has $1/n\le w(u)\le n$ at every prefix $u$, since the last step counts for both signs. Thus we minimize a continuous function on a finite product of compact intervals.
\end{proof}

\begin{example}\label{ex:tworanks}
The two values already differ with two ranks and two moves. $W(2,2)=1$. Use weight one at the second step and make the only possible first-step contribution arbitrarily small. The prefix version has $\Wpre(2,2)=\sqrt2$. On $(1,2)$, both weights must be at least $1/K$ under a prefix bound $K$, and the positive sum gives $2/K\le K$. Equality is achievable by using the same weight at both steps, $1/\sqrt2$ if the first rank is 1 and $\sqrt2$ otherwise.
\end{example}

\subsection{Pairing steps with comparable optimal weights}\label{sec:match}

For conditional record probabilities $a,b$, a weight rule pays at least $\sqrt{ab}$ in expectation, while a player choosing a sign can pay as little as $\min(a,b)$. How can we make the two probabilities comparable? Take steps with probabilities $(a,b)$ and $(a',b')$. Reversing the finer ranks in \lem{product} gives the lower bounds $ab'$ and $ba'$ for the two signs. For positive probabilities these agree when $b/a=b'/a'$. An approximate match will suffice.

At a step with conditional record probabilities $a,b$ write $z=\sqrt{ab}$. When $z>0$ group the optimal weights by powers of two. The index $j\in\mathbb Z$ is given by
\[
 2^j\le w^\star=\sqrt{b/a}<2^{j+1},\qquad (a,b)=(z/w^\star,zw^\star).
\]
Apply the reversed construction of \lem{product} with the same distribution on $[n]^h$ at both levels. A pair is \emph{matched} if $z,z'>0$ and the indices agree. Primes refer to the inner sequence before reversal. The combined prefix determines whether the pair matches.

We use the same estimate twice. For SPR we sum the contributions of matched pairs. For the oblivious adversary we count matched pairs with $z,z^\prime\ge\theta$ for a suitable threshold $\theta$.

\begin{lemma}[Pairing]\label{lem:matching}
At a matched pair both record probabilities conditional on the full combined prefix are at least $zz'/2$. Give each step a nonnegative coefficient $c$ determined by its prefix, with $c=0$ for $z<1/(2h)$. Then
\[
 \E\sum_{\text{matched pairs}}cc'
 \gtrsim \frac{\big(\E\sum_{i=1}^{h}c_i\big)^2}{\log(2h)} .
\]
\end{lemma}
\begin{proof}
The two optimal weights $w^\star_1,w^\star_2$ at a matched pair differ by at most a factor of two. Therefore
\[
 \min(ab',ba')=zz'\min\{w^\star_1/w^\star_2,w^\star_2/w^\star_1\}\ge zz'/2.
\]
Let $A_j$ be the expected sum of coefficients of index $j$ in one sequence. Each outer step of index $j$ has an independent inner sequence with expected sum $A_j$ at this index. Hence the left side is $\sum_j A_j^2$. Since $z\le w^\star\le1/z$, all nonzero coefficients have $1/(2h)\le w^\star\le2h$. Cauchy--Schwarz on these $O(\log(2h))$ indices proves the bound.
\end{proof}

\subsection{Sign preservation with reuse}\label{sec:spr}

To apply the pairing argument to SPR (Definition~\ref{def:spr}), we need to allow arbitrary rank sequences. The pointer can only choose empty cells, but a repeated request at an occupied cell can be handled by copying its sign. All moves are observed, so backward induction permits deterministic play.

\begin{proposition}[Comparison with SPR]\label{prop:spr}
The value $S(n,h)$ satisfies
\begin{equation}\label{eq:arrows}
 (S(n,h)+1)/2\le W(n,h),\qquad
 S(n^2,h^2)\gtrsim W(n,h)^2/\log(2h).
\end{equation}
\end{proposition}

\begin{proof}
\step{Assigning signs on arbitrary sequences}
For a rule $\chi$ assigning a sign to each prefix and a sequence $x$ of length $k$, write
\[
 C_\chi(x)=\sum_{\sigma=\pm1}\#\{i\in I_\sigma(x):\chi(x_{1:i})=\sigma\}.
\]
We claim $S(n,h)=\min_\chi\max_{x\in[n]^h} C_\chi(x)$.

In SPR erase all eligible signs and use $\chi$ on the pointer's sequence. A new rank removes exactly the earlier assigned records that cease to be records, since the cell chosen was empty. Hence the number of occupied cells is $C_\chi$ after each move. Repeating the last rank up to length $h$ replaces the last record without changing the count. If the pointer never moves the count is zero. This proves $\le$.

Conversely, simulate an optimal SPR labeler. At an empty cell make the move and use the labeler's sign. At an occupied cell copy its sign and skip the simulated move. Inductively, each record of its assigned sign has an occupied cell with that sign. A legal erasure can only discard a sign that the new rank rules out. A skipped move leaves the copied sign present and can only remove records among earlier steps. Records of their assigned sign have distinct ranks, so their number is at most the number of occupied cells. The pointer can stop after these at most $h$ simulated moves, proving $\ge$.

\step{Choosing signs from weights} Use $+$ when $w\ge1$ and $-$ otherwise. Each counted step before the last contributes at least $1/2$ to the weighted objective, and the last contributes at least one. This proves the first inequality in \eqref{eq:arrows}.

\step{A distribution for the sign game}
Use a maximizing distribution in \eqref{eq:dual} and take $c=z\ind_{\{z\ge1/(2h)\}}$. The discarded terms sum to at most $1/2$, so $\E\sum_i c_i\ge W(n,h)/2$. For any rule $\chi$, the sign at a matched pair is determined by the prefix. By \lem{matching} its conditional probability of counting is at least $cc'/2$. The worst-case count is at least the expected count, so
\[
 S(n^2,h^2)\ge\tfrac12\,\E\sum_{\text{matched pairs}}cc'
 \gtrsim W(n,h)^2/\log(2h).\qedhere
\]
\end{proof}

\begin{example}[Different finite values]
For $(n,h)=(3,2)$ the pointer starts in the middle and chooses the next cell to the right for $+$ or to the left for $-$. Thus $S=2$. At the first step the two record events are disjoint, so the geometric mean of their probabilities is at most $1/2$. Starting in the middle and then choosing either endpoint with equal probability attains it. Hence $W=3/2$.

Even $(S+1)/2$ can be strictly less than $W$. For $(4,3)$, the pointer can start at 2, choose 3 after $+$ or 1 after $-$, then stop with two signs. For the reverse bound in the unrestricted sequence formulation, choose the first sign so that the ranks that preserve it form the smaller of the two sides. If the first step counts, both later ranks lie on this side of size at most one. They are equal, so the second cannot count. Thus $S=2$. Yet the distribution
\[
 \Prb(X=(2,1,1))=1/4,\quad \Prb(X=(2,3,4))=1/2,\quad
 \Prb(X=(2,3,2))=1/4
\]
contributes $\sqrt{(1/2)(1/4)}=1/\sqrt8$ at the first step and $(3/4)\sqrt{(2/3)(1/3)}=1/\sqrt8$ at the second, plus one at the last. Thus $W(4,3)\ge1+1/\sqrt2>3/2$.
\end{example}

\subsection{Reading the exponent from game bounds}\label{sec:read}

A single game gives a lower bound, such as $g\ge\log(9/2)/\log18>1/2$ from $W(3,2)=3/2$. To prove an upper bound we must control all $n,h$. Repeated products let us use any of the three games for this purpose, despite the discrepancies at finite sizes.

\begin{corollary}[From game values to the exponent]\label{cor:transfer}
With $\Gamma$ as in \thm{characterization},
\begin{equation}\label{eq:spr}
 g=\Gamma(W)=\Gamma(\Wpre)=\Gamma((S+1)/2).
\end{equation}
For $V$ equal to $W$, $\Wpre$ or $S$, and $\gamma\ge1/2$,
\[
 g\le \gamma\quad\Longleftrightarrow\quad
 \exists C>0\ \ \forall n,h\ge1,\quad V(n,h)\le C n^{2\gamma-1}h^\gamma .
\]
In particular, if $V(n,h)\lesssim n^{\alpha_n}h^{\alpha_h}$ for fixed exponents with $0\le\alpha_n\le1$ and $2\alpha_h\ge1+\alpha_n$, then
\begin{equation}\label{eq:interpolate}
 g\le\frac{2\alpha_h}{1-\alpha_n+2\alpha_h}.
\end{equation}
\end{corollary}
\begin{proof}
Put $U=(S+1)/2$. By \eqref{eq:prefix} and \eqref{eq:arrows},
$U\le W\le\Wpre$ and $U\le V\le 2W$ for all three choices of $V$. Thus $g\le\gamma$ implies the uniform bound by definition of $\Gamma(W)$ and $W(1,h)=1$.

In the other direction, it suffices to have the uniform bound even for $U$. Indeed, for every $k\ge1$, \lem{product}, \eqref{eq:prefix} and \eqref{eq:arrows} give
\[
 \Wpre(n,h)^{2k}\le\Wpre(n^k,h^k)^2
 \le4W(n^k,h^k)^2
 \lesssim U(n^{2k},h^{2k})\log(2h^k).
\]
Taking $2k$th roots and letting $k\to\infty$ gives $\Wpre(n,h)\le n^{2\gamma-1}h^\gamma$, so $g\le\Gamma(\Wpre)\le\gamma$. In particular we may take $\gamma=\Gamma(U)$, since $U(n,1)=U(1,h)=1$. This proves \eqref{eq:spr} and the uniform criterion.

Finally $V\le n$. The two bounds $n$ and $n^{\alpha_n}h^{\alpha_h}$ agree at $h=n^{(1-\alpha_n)/\alpha_h}$. To obtain the exponent at this intersection uniformly, interpolate with $\lambda=2/(1-\alpha_n+2\alpha_h)\in(0,1]$.
\[
 V(n,h)\lesssim n^{1-\lambda(1-\alpha_n)}h^{\lambda\alpha_h}
 =n^{2\lambda\alpha_h-1}h^{\lambda\alpha_h}.\qedhere
\]
\end{proof}

\paragraph{Comparison with earlier reductions.}
Suppose $S(n,\ceil{n^\alpha})\le Cn^{f(\alpha)}$ uniformly in $n\ge2$ and $\alpha>0$, with $0<f(\alpha)\le\min\{\alpha,1\}$. Using $g=\gm$ as proved below, the earlier and current upper bounds on the exponent are, respectively,
\[
 \underbrace{\frac{3-2\delta_{\rm D}}{5-4\delta_{\rm D}}}_{\text{Dagan et al.\ \cite[Theorem~4.1]{Dagan}}},\quad
 \delta_{\rm D}=\sup_{\alpha>0}\frac{f(\alpha)}{1+\alpha},
 \qquad\qquad
 \underbrace{\sup_{\alpha>0}\frac{1+f(\alpha)}{2+\alpha}}_{\text{Corollary~\ref{cor:transfer}}}.
\]
Indeed, if the second expression is at most $\gamma$, take $\alpha=\log_n h$ for $n,h>1$. Then $1+f(\alpha)\le(2+\alpha)\gamma$, giving the uniform criterion. For $n=1$ or $h=1$ use $S=1$. The second expression retains the dependence on the number of moves at the point where we compare $nS(n,h)$ with $(n^2h)^\gamma$.

One can separate the effect of the reduction from that of bounding the game itself. Dai and Fishelson \cite[Theorem~4.1 and Proposition~6.1]{DF} prove $S(n,h)\lesssim n^{0.0082540892}h^{0.9574603467}$. Their reduction gives exponent $0.662942288$. With the same game bound, \eqref{eq:interpolate} gives
\[
 g\le\frac{2\cdot0.9574603467}{1-0.0082540892+2\cdot0.9574603467}
   <0.658804 .
\]
The improvement to $200/329$ in \thm{explicit} uses the new game estimate in \sect{explicit}.

\begin{proof}[Proof of \thm{characterization} given the calibration bounds]
Sections~\ref{sec:algorithm} and~\ref{sec:lower} establish \thm{main} with $g=\Gamma(W)$. Corollary~\ref{cor:transfer} gives the remaining equalities and the uniform criterion.
\end{proof}

\subsection{Selecting ranks}\label{sec:selection}
The oblivious adversary needs a short sequence in which both signs have a good chance of surviving. The entropy argument will need a short sequence in which many prefixes can be records. In both cases we start with a long sequence and keep some of its ranks. A retained record is still a record. The question is what we can infer after seeing only a prefix of the shorter sequence.

Represent a random generator by a finite tree. A path starts at the root and may stop after any step. A nonroot node $u$ specifies the history through the current output, including its rank in $[n]$ and any internal state. Write $Q_\sigma(u)$ for the probability of reaching $u$ and having a record of sign $\sigma$ there. The choice to keep an output may use this whole history.

\begin{lemma}[Selecting ranks]\label{lem:retain}
Mark any subset of the nonroot nodes. Let $R$ count the marked nodes on the random path and let $L=\E R>0$. For every integer $K\ge1$ there is a random segment $Y$ of the marked ranks with
\[
 1\le |Y|\le K,\qquad \E|Y|=L/C,\qquad C=\E\ceil{R/K}\le1+L/K .
\]
Divide the marked ranks into consecutive full segments of length $K$, followed by at most one shorter segment. For each marked node $u$ let $v(u)$ be the rank prefix through $u$ in its segment. The history at $u$ determines $v(u)$. Then
\begin{equation}\label{eq:coverage}
 \Prb(v\preceq_\sigma Y)\ \ge\ \frac1C\sum_{u:v(u)=v} Q_\sigma(u).
\end{equation}
In particular, a uniform lower bound on either conditional record probability at the marked nodes holds at every prefix of $Y$ of positive probability.
\end{lemma}
\begin{proof}
Let a path $\omega$ have probability $p_\omega$ and produce $s_\omega$ segments. Draw a path and a segment jointly, giving each segment the mass of its path and normalizing once,
\[
       \Prb(\omega,j)=p_\omega/C,\qquad
       1\le j\le s_\omega,\qquad C=\sum_\omega p_\omega s_\omega .
\]
A path with no marks contributes nothing. On each path the segment lengths sum to $R$, so $\E|Y|=L/C$. Choosing a uniform segment on each realized path would introduce the factor $1/s_\omega$, which can depend on the future.

At a marked node $u$ the path so far already determines the segment index and the displayed prefix $v(u)$. All continuations through this node get the same multiplier $1/C$ when this segment is selected. Each record at $u$ survives in the segment, proving \eqref{eq:coverage}. For the ordinary prefix probability we have equality with $Q_\sigma(u)$ replaced by the probability of reaching $u$. Dividing proves the last assertion.
\end{proof}

\paragraph{From unequal selection probabilities to one short game.}
Suppose we can spend one unit of probability on a path. If we give each step the same probability $t$, we can afford $1/t$ steps. The next result lets us assign different probabilities to different histories. Only the expected total under each of two laws needs to be at most one. Both explicit bounds on the exponent use this freedom. In \sect{explicit} the weight of a prefix will be the probability that a scan selects it. For the moment bound below, used in \sect{numerical}, we give more weight to histories from which both signs have a good chance of surviving.

\begin{lemma}[Selection probabilities]\label{lem:budget}
On a common tree use one path law for each sign, computing $Q_\sigma$ under its own law. Suppose $s(u)\in[0,1]$ and $\E_\sigma\sum_{u\text{ on path}}s(u)\le1$ for both signs, omitting the root. For fixed $\theta\ge0$ set
\[
 L=\sum_{u:s(u)>0}\sqrt{Q_+(u)Q_-(u)}\,s(u)^\theta .
\]
If $L>0$, for each $k\ge1$ we can construct two input laws on $n^k$ ranks with lengths at most some $K$, whose record probabilities $Q^Y_\sigma(v)$ satisfy
\begin{equation}\label{eq:selection}
 \frac{\Wpre(n^k,K)}{K^\theta}
 \ \ge\ \frac{\sum_v\sqrt{Q^Y_+(v)Q^Y_-(v)}}{K^\theta}
 \ \ge\ \frac{L^k}{2^{1+\theta}(k+1)^d},
\end{equation}
where $d$ counts the distinct positive values of $s$. In particular, if $\Wpre(n,h)\le Cn^a h^\theta$ uniformly, then $L\le n^a$.
\end{lemma}
\begin{proof}
First consider the contribution $L_t>0$ from nodes with $s(u)=t$. Mark just these nodes. Under either law their expected count is at most $1/t$. Apply \lem{retain} separately to the two laws with $K=\ceil{1/t}$, so both normalizing constants are at most two. The prefix $v(u)$ is the same for both laws. By \eqref{eq:coverage} and Cauchy--Schwarz,
\[
 \sum_v\sqrt{Q^Y_+(v)Q^Y_-(v)}
 \ge \tfrac12\sum_{u:s(u)=t}\sqrt{Q_+(u)Q_-(u)}
 = L_t/(2t^\theta).
\]
Dividing by $K^\theta$ costs at most a further factor $2^\theta$ relative to $L_t$.

Now take the $k$-fold prefix product of \lem{product}, multiplying the selection probabilities at each refinement. Given the outer path, each inner sequence is drawn from one of the two inner laws, so its expected total weight is at most the selection probability of its outer node. Thus the hypothesis persists. By \eqref{eq:prefixproduct} the new sum is at least $L^k$, since the common probabilities of the completed inner sequences sum to one. There are at most $(k+1)^d$ positive products, one per vector of multiplicities. Apply the preceding construction to the value with largest contribution and use \lem{duality}. This proves \eqref{eq:selection}. Taking $k$th roots proves the last assertion.
\end{proof}

\paragraph{Two independent continuations.}
For a generator of $h$ ranks write $\mathcal H_i$ for the full history through output $i$. Let $\widetilde a_i,\widetilde b_i$ be its conditional record probabilities given $\mathcal H_i$. Their product is the probability of a positive record in one continuation and a negative record in an independent one. The generator's state may reveal more than the rank prefix in \lem{duality}.

\begin{corollary}[Record moments]\label{cor:moments}
For $1/2\le\gamma\le2/3$ and $q=1/(2-2\gamma)$, we have $g\le\gamma$ if and only if for every $n\ge2$ and every such finite generator on $[n]$,
\begin{equation}\label{eq:moments}
 \left(\E\sum_{i=1}^h(\widetilde a_i\widetilde b_i)^q\right)^{1/(2q)}
 \le n^{2\gamma-1}.
\end{equation}
\end{corollary}
\begin{proof}
Put $z_i=\sqrt{\widetilde a_i\widetilde b_i}$ and $Z=\E\sum_i z_i^{2q}\ge1$, since $z_h=1$. Use the same generator for both signs in \lem{budget}. Assign $s_i=z_i^{2q}/Z$ at each history. Since $1+2q\gamma=2q$,
\[
 L=\E\sum_i z_i s_i^\gamma=Z^{1-\gamma}=Z^{1/(2q)} .
\]
Thus $g\le\gamma$ gives \eqref{eq:moments} by \lem{budget} and Corollary~\ref{cor:transfer}. Conversely, for a maximizing law in \eqref{eq:dual} use just the rank prefixes as histories. H\"older gives $W(n,h)=\E\sum_i z_i\le h^\gamma Z^{1/(2q)}$.
\end{proof}

With $Z,z_i$ as in the proof, $Z^{1/q}$ is also the maximum of $\E\sum_i z_i^2\eta_i^{2\gamma-1}$ over nonnegative history-dependent $\eta_i$ with $\E\sum_i\eta_i=1$. This follows by H\"older, with equality at $\eta_i=z_i^{2q}/Z$ and the convention $0^0=1$.

\section{An efficient forecaster attaining the optimal exponent}\label{sec:algorithm}

\subsection{The algorithm}\label{sec:master}

The forecaster can reuse a forecast to reduce an old error, or ask the grid for a proposal. We first describe how it chooses its candidates. We then follow a query down the grid to the games that answer it. There are two clocks. The forecaster advances on every round $t$. The grid advances only when it receives a query.

\paragraph{Which forecasts can we reuse?}
Every forecast is the midpoint $p$ of a cell of width $\Delta_p$. The grids have powers of two as their sizes, so the denominator of $p$ in lowest terms is $2/\Delta_p$. The width is a permanent attribute of the forecast.

Keep the signed error $R(p)$ and a count $D(p)$. A forecast is \emph{active} if $|R(p)|>1$. Call it positive or negative according to the sign of $R(p)$. The count $D(p)$ records how many times we have sampled $p$ as the grid proposal since it became active, including the sample that made it active. When it becomes inactive, forget the count.

For a positive forecast, every mean at or below its left endpoint reduces the expected absolute error there by at least half a cell width. A negative forecast gives the same guarantee above its right endpoint. One outcome cannot reverse an active sign. Thus two forecasts cover all the means for which we have such a guarantee. Take
\[
 L=\max_{R(p)>1}(p-\Delta_p/2),\qquad
 U=\min_{R(p)<-1}(p+\Delta_p/2),
\]
and let $p_+,p_-$ be the corresponding forecasts. Break ties by smaller midpoint. For a missing candidate use $L=0$ or $U=1$, respectively, and leave that place empty. If $L\ge U$, both places are occupied.

\begin{figure}[!htb]
\centering
\begin{tikzpicture}[x=1cm]
\draw[rulegray,thick] (0,0)--(14,0);
\fill[sea!13] (3.5,-.13) rectangle (10.5,.13);
\draw[blue,line width=2pt] (3.5,.43)--(7,.43);
\draw[gold,line width=2pt] (8.75,.43)--(10.5,.43);
\foreach \a/\b in {3.5/L,10.5/U,7/\xi_t}{\draw[densely dashed,sea] (\a,-.16)--(\a,.64);\node[below] at (\a,-.16){$\b$};}
\fill[blue] (5.25,.43) circle(2pt) node[above,lab]{$p_+$};
\fill[gold] (9.625,.43) circle(2pt) node[above,lab]{$p_-$};
\fill[sea] (7,0) circle(2.5pt);
\node[below] at (0,0){$0$};\node[below] at (14,0){$1$};
\end{tikzpicture}
\caption{When $L<U$, the query $\xi_t$ lies above every active left endpoint for sign $+$ and below every active right endpoint for sign $-$. Here $p_+=3/8$, $p_-=11/16$ and $\xi_t=1/2$.}\label{fig:query}
\end{figure}
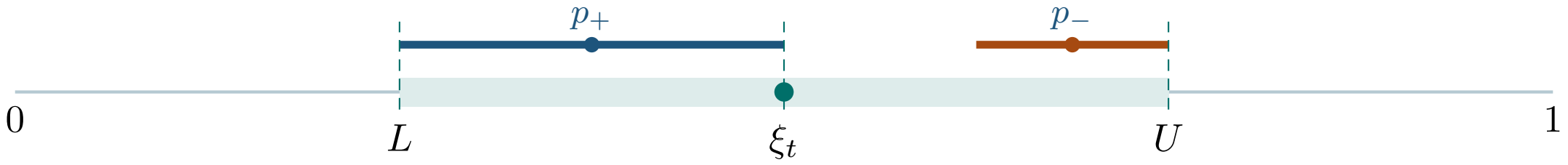

\begin{algorithm}[H]
\caption{One round of sequential calibration}\label{alg:master}
\spec{Input}{Round $t$ and the current state. Initially $R(p)=D(p)=0$ for all $p$.}
\spec{Output}{A distribution $\pi_t$, a private draw $P_t$ and, after observing $Y_t$, the updated state.}
\begin{pseudocode}
\item Find $L,U$ and the available candidates $p_+,p_-$ as above. Start with no proposal.
\item \textbf{if} $L<U$ \textbf{then}
  \substep Ask \alg{round} for $\proposed_t$ at $\xi_t=(L+U)/2$.
  \substep If $\proposed_t$ is inactive, keep it alone. Otherwise replace the candidate of its sign by $\proposed_t$.
\item Give a sole candidate probability one. For two candidates $q_+,q_-$, indexed by error sign, use the rounded inverse-score rule below. Write $\pi_t$ for this distribution.
\item Announce $\pi_t$, privately sample $p=P_t\sim\pi_t$, then observe $Y_t$.
\item Set $R(p)\gets R(p)+Y_t-p$.
\item If $|R(p)|\le1$, set $D(p)\gets0$. Otherwise set $D(p)\gets D(p)+\ind_{\{p=\proposed_t\}}$.
\end{pseudocode}
\end{algorithm}

Only the sampled forecast's entries can change. If it stays active and was not the proposal, its count is unchanged. The indicator is zero on rounds without a proposal. Sampling the other candidate never undoes a grid update.

\paragraph{How much can we risk at each candidate?}
A proposal may miss its query by up to $3\Delta_p/2$. To cancel the effect of the outcome, both candidates must be compared with the same point. For an active proposal this may require comparing with the endpoint set by the opposite sign, up to $7\Delta_p/2$ away (\sect{forecast}). Allowing $4\Delta_p$ each time we actually play it as a proposal leaves half a width to spare. Allow two more units for the round on which it first crossed the activity threshold. The excess is
\begin{equation}\label{eq:excess}
              A(p)=[\,|R(p)|-2-4\Delta_pD(p)\,]_+ .
\end{equation}
The larger this excess, the less often we want to sample $p$. The relevant scale is $\Delta_p A(p)$, since a wider cell offers a larger decrease on a favorable outcome.

Let $E(z)$ interpolate $2^z$ linearly between consecutive integers. Using the entries just before round $t$, set
\begin{equation}\label{eq:score}
 Q_t=4^{\fl{\log_2 t}},\qquad
 m_t(p)=\min\{Q_t,E(\Delta_p A(p)/64)\}.
\end{equation}
For candidates $q_+,q_-$, round the probability $m_t(q_-)/(m_t(q_+)+m_t(q_-))$ of $q_+$ to the nearest multiple of $1/Q_t$, breaking ties down. Give $q_-$ the rest. Before rounding, each probability times its own score is the same. This equality will cancel the unknown outcome. The cap keeps the normalized score $m_t(p)/Q_t$ at most one. Since $Q_t\asymp t^2$, rounding on this mesh introduces a summable error in the cancellation.

\paragraph{One grid for each phase.}
Number the queries $q=1,2,\ldots$ in order of arrival. For $N=1,2,4,\ldots$, phase $N$ consists of queries $N,\ldots,2N-1$. At its start choose a branching factor $B$ and use it throughout the phase. Starting with the root $[0,1)$, divide each cell into $B$ equal children, including their left endpoints and excluding their right endpoints. The resolution and width at level $\ell$ are
\[
                    n_\ell=B^\ell,\qquad \Delta_\ell=1/n_\ell .
\]

\emph{Which $B$ can we use?} All games of a given size share a table of replies. The table for $B=2$ is ready initially. Each parity then has just one rank and the reply is always one. Prepare the tables for $4,8,16,\ldots$ in order by the enumeration in \sect{weights}, one elementary operation at the end of each query whose index is a fourth power. Use the largest completed size at the start of the phase. A table completed during the phase can first be used in the next one.

\emph{What starts over?} Each phase gets a new root with fresh counts, side labels and games. Table preparation continues across phases. The forecaster keeps $R,D$ and its round number $t$. In particular, the same midpoint always refers to the same forecasting entry, even if the new grid reaches it at a different level.

\paragraph{Following a query.}
At each level, \alg{round} calls the grouping procedure (\alg{visit} below) on the child containing the original query. The visit returns a \emph{capacity} $M$, a rounded visit count, and a weight $w$ from a game among siblings. The caller decides whether to increment the count. Write $u$ for the product of the weights returned on this query. Continue when $M$ exceeds both $n^2\max\{u^2,u^{-2}\}$ and $n^2(\log_2 n)^3$. The first threshold balances the costs of repeated proposals and new midpoints (\sect{round}). The second ensures enough visits to pay for storing the children and their games (\sect{implementation}). Only at a stop do we shift to a neighboring cell.

\begin{algorithm}[H]
\caption{Answering a query $\xi$}\label{alg:round}
\spec{Input}{A query $\xi\in(0,1)$.}
\spec{State}{Query counter $q$, initially zero, table preparation and the current grid.}
\spec{Output}{A proposed midpoint.}
\begin{pseudocode}
\item Set $q\gets q+1$. If $q$ is a power of two, start a fresh grid with the largest ready size $B$.
\item Start at its root with $n=1$ and $u=1$.
\item \textbf{loop}
  \substep Set $n\gets Bn$. Visit the child $r$ containing $\xi$ by \alg{visit}. Receive $(M,w)$ and set $u\gets uw$.
  \substep Increment the count at $r$. If it reaches $M$, start the capacity-$M$ batch with this visit and discard all descendants of $r$.\lnum{fresh}
  \substep \textbf{if} $M\le n^2\max\{u^2,u^{-2},(\log_2 n)^3\}$ \textbf{then}
     \substep[2] Shift one cell left if $u\ge1$ and one right otherwise. Stay put if the shift would leave $[0,1)$.
     \substep[2] If $q$ is a fourth power, advance table preparation by one operation.\lnum{prepare}
     \substep[2] \textbf{return} the midpoint of the resulting cell.
  \substep Continue from the visited child.
\end{pseudocode}
\end{algorithm}

\begin{figure}[!htb]
\centering
\begin{tikzpicture}[x=1cm]
\fill[sea!14] (5.6,1.45) rectangle (8.4,2.02);
\draw[blue] (0,1.45) rectangle (14,2.02);
\foreach \i in {1,2,3,4}{\draw[blue] (2.8*\i,1.45)--(2.8*\i,2.02);}
\foreach \i in {0,1,2,3,4}{\fill[blue] (1.4+2.8*\i,1.735) circle(1.6pt);}
\draw[arr] (6.9,1.75)--(4.3,1.75);
\node[lab,above] at (4.2,2.02){stop with $u\ge1\;\Rightarrow\;$propose $\proposed_t$};
\fill[gold] (7.45,1.735) circle(2.5pt) node[above=8pt]{$\xi_t$};
\draw[rulegray,dashed] (5.6,1.45)--(2.8,.55) (8.4,1.45)--(11.2,.55);
\node[lab] at (7,1.02){if continuing, refine around $\xi_t$};
\fill[sea!14] (7,0) rectangle (9.1,.55);
\draw[blue] (2.8,0) rectangle (11.2,.55);
\foreach \i in {1,2,3}{\draw[blue] (2.8+2.1*\i,0)--(2.8+2.1*\i,.55);}
\foreach \i in {0,1,2,3}{\fill[blue] (3.85+2.1*\i,.275) circle(1.6pt);}
\fill[gold] (8.35,.275) circle(2.5pt);
\node[lab,anchor=west] at (11.37,.28){level $\ell+1$};
\end{tikzpicture}
\caption{Five consecutive cells are shown. If the grid stops, the shift is to the left for $u\ge1$ and to the right otherwise, with no shift beyond the grid. A shift can cross a parent boundary. If the grid continues, it visits the child containing the original query $\xi_t$.}\label{fig:round}
\end{figure}
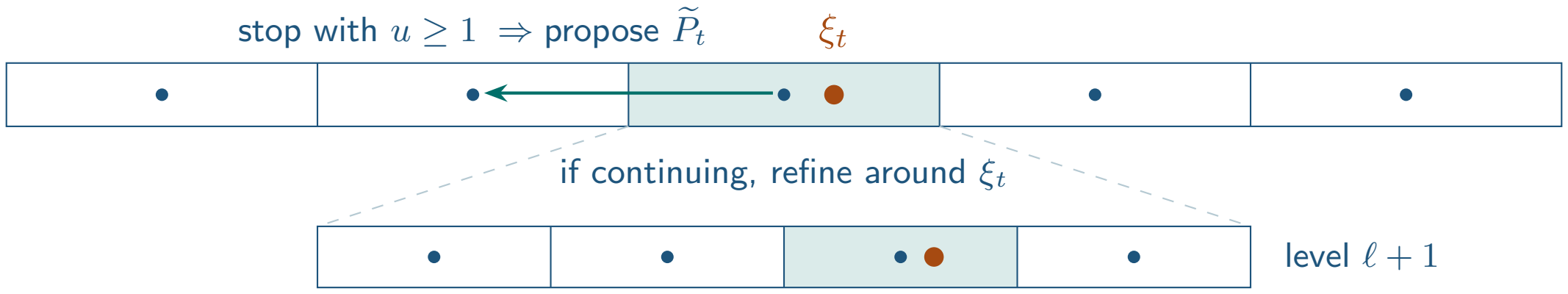

\paragraph{Which visits share a game?}
Number the $B$ children of a parent from left to right and form two lists, one for each parity. Within a list, child $r$ has rank $a=\ceil{r/2}$. Give each child a \emph{side label}, either $\mathrm{L}$ (left) or $\mathrm{R}$ (right), and a count. Initially all labels are $\mathrm{R}$ and all counts are zero. The label depends only on the order of visits. The signed error of the forecast at the midpoint plays no role.

\begin{quote}
\emph{Within the same parity list, label all ranks strictly below the visited rank $\mathrm{L}$ and all ranks strictly above it $\mathrm{R}$. Keep the visited rank's label. Reset every cell whose label changes.}
\end{quote}

Let $k$ be the count at the visited child. Its next increment would take the count to $k+1$, so we assign the visit \emph{capacity} $M=2^{\fl{\log_2(k+1)}}$. In \alg{round} we increment on every visit. Thus visits $1$, $2$--$3$, $4$--$7$, and so on form \emph{batches} of capacity $1,2,4,\ldots$. A reset ends the current batch, perhaps before it fills.

\emph{Each batch has its own children.} A new batch at a cell starts with fresh child lists and games. The cell keeps its own count and side label. Treat the root as one batch lasting the entire phase. Within a parent batch, visits with the same parity, side label and capacity form a \emph{group}. Every group plays its own game for the duration of the parent batch.

\begin{algorithm}[H]
\caption{Visiting child $r$ of a parent batch with $B$ children}\label{alg:visit}
\spec{Input}{A parent batch and its child index $r\in\{1,\ldots,B\}$.}
\spec{State}{Initially all side labels are $\mathrm{R}$, all counts are zero and each game index $s_\tau$ identifies the initial all-zero state.}
\spec{Output}{Capacity $M$ and weight $w$. The caller decides whether to increment the count.}
\begin{pseudocode}
\item Work in the list of parity $r\bmod 2$. Set $a\gets\ceil{r/2}$.
\item Set the side labels below $a$ to $\mathrm{L}$ and above $a$ to $\mathrm{R}$. Keep the label at $a$.
\item For each child whose side label changed, clear its count and discard its descendants.
\item Let $k$ be the count at $a$ and put $M\gets 2^{\fl{\log_2(k+1)}}$.
\item Let $\tau$ be the group indexed by parity, side label at $a$, and $M$ in this parent batch.
\item Read $(w,s')$ from table $B$ at $(s_\tau,a)$. Set $s_\tau\gets s'$ and \textbf{return} $(M,w)$.
\end{pseudocode}
\end{algorithm}

The game just played belongs to the parent. It retains this update even if the visited child starts a fresh batch or a sibling resets. In \sect{unrestricted} we use the same procedure but increment only at a stop. Neither a reset nor a change of batch affects the forecasting entries $R,D$.

\begin{example}[The first refinement]\label{ex:refine}
Feed the grid $\xi=1/2$ on queries $8$ through $15$. This is a fresh phase. Only one preparation step has occurred, so $B=2$. The first seven queries in the phase visit the right half and propose $1/4$. On the eighth the new count is $8$. This visit starts the batch of capacity $M=8$ and exceeds the stopping threshold $4$ at $n=2$, $u=1$. We descend into $[1/2,3/4)$ and shift across the parent boundary to propose $3/8$.
\end{example}

\paragraph{Which weight should we play?}\label{sec:rule}
A group has $n=B/2$ ranks. Its state consists of two length-$n$ arrays $U_+,U_-$ of per-rank record maxima, indexed by rank and initially all zero. At rank $a$, $U_+(a)$ stores the largest weight of a surviving weak positive record and $U_-(a)$ stores the largest reciprocal of a surviving weak negative record. Thus, on input $a$, clear $U_+(i)$ for $i>a$ and $U_-(i)$ for $i<a$. For each trial weight $w$, start from the same cleared arrays and form the successor by
\[
 U_+(a)\gets\max\{U_+(a),w\},\qquad
 U_-(a)\gets\max\{U_-(a),1/w\}.
\]
Try powers of two in $[1/B,B]$. To compare the resulting states, sum each array and round the larger of the two sums \emph{up} to a power of two, with a minimum of one. Call this the \emph{class} of the state. The \emph{lifetime} of a state of class $K$ is the largest number of further moves for which we can guarantee no rise above $K$, counting a drop below $K$ as immediate success. The lifetime may be infinite.

\begin{quote}
\emph{Choose the smallest possible next class. Among ties choose the state with the longest lifetime.}
\end{quote}
Break any remaining tie by smaller $w$. Keep only the chosen successor. In actual play we apply the same rule after every move, even after a drop. We compute these choices once per $B$ in \sect{weights}.

\begin{example}[Why lifetime matters]\label{ex:lifetime}
On two ranks, suppose the inputs are $1,2$. The first reply is $1$. At the second step both $w=1/2$ and $w=1$ give the smallest class, namely two. With $w=1/2$, however, the single entry $U_-(2)=2$ already exhausts the sum allowed in class two. A return to $1$ keeps that entry and adds a strictly positive reciprocal to $U_-$, forcing the class up. With $w=1$ we can play ones forever and stay within two. The two lifetimes are zero and infinity.
\end{example}

\paragraph{Plan of the proof.}
First fix the past and either value of the next outcome. With two candidates, the unrounded draw cancels the outcome term in expectation. This reduces calibration to a cost for the proposals. Now fix an arbitrary sequence of queries. A proposal still counted at the end must come from a cell within one position of being a record. Separating even and odd indices makes it a weak record. Grouping lets us pay for a whole batch with one entry in a game, and the weight rule controls the sum of these entries. We combine the bounds down the tree within a phase, then add over phases.

\subsection{Which proposals can still contribute?}\label{sec:forecast}

Imagine that the grid proposed $p$ yesterday and that we sampled it. Today we query the grid at or below the left endpoint of its cell. Then the positive error at $p$ must already be at most one. Otherwise that endpoint would be at most $L$ and our query would lie strictly to its right. Thus a later query can certify that an old error has been corrected, even if we know nothing about the outcomes.

\begin{definition}[Which queries count]\label{def:grid}
Let $\queries_T$ be the query rounds through $T$. For sign $\sigma$, count round $t\in\queries_T$ for the proposed $p=\proposed_t$ if
\[
 \sigma(\xi_j-p)>-\Delta_p/2\qquad\text{for every }j\in\queries_T\text{ with }j>t.
\]
At the leftmost midpoint of a level count only $+$, and at the rightmost only $-$. The test for the included sign always holds there since $0<\xi_j<1$.

Let $C_{T,\sigma}(p)$ count these proposals of $p$, even when $P_t\ne p$. For a fixed prefix omit $T$. Given a number $\kappa(n)\ge1$ for each grid size $n$, write
\[
 G_\sigma(\kappa)=\sum_{p:C_\sigma(p)>0}
 \left(\frac{\kappa(1/\Delta_p)}{\Delta_p}+\Delta_pC_\sigma(p)\right),
 \qquad G(\kappa)=G_+(\kappa)+G_-(\kappa).
\]
Write $\G_T(\kappa)$ for the largest $G(\kappa)$ over prefixes through round $T$, recomputing the counts at each prefix. The empty prefix has value zero. A scalar argument denotes the constant function. The test uses \emph{all} later queries through the chosen prefix, even across phase boundaries.
\end{definition}

The two costs play different roles. Each counted proposal gets an allowance for the distance from the query. Each distinct midpoint gets one allowance for fluctuations per counted sign, however many times we propose it.

Write $N_{>d}(T)$ for the number of two-candidate rounds through $T$ on which the sampled forecast has resolution $1/\Delta_{P_t}>d$. We will use the half-width left over after cancellation to control sampling fluctuations up to resolution $d$. Above $d$ we pay for each such draw on a two-candidate round. A single candidate adds no sampling fluctuation. A larger $d$ makes the first part more expensive and the second cheaper. We can choose $d$ after play.

\begin{samepage}
\begin{lemma}[Forecasting at every resolution]\label{lem:F}
Suppose the grid uses only the past and the current query to propose a midpoint at a resolution in $\{2,4,8,\ldots\}$, with $|\proposed_t-\xi_t|\le3\Delta_{\proposed_t}/2$. Write $C_T=\G_T(\log_2(2T))$ and $L_\delta=\log(1/\delta)$. Then \alg{master} satisfies $\E\max_{t\le T}\err_t\lesssim \E C_T$. For every $0<\delta<1$, with probability at least $1-\delta$, simultaneously for all $T\ge1$,
\begin{equation}\label{eq:scalebound}
 \boxed{\displaystyle
 \max_{t\le T}\err_t\lesssim C_T+
 \inf_{d>0}\left\{dL_\delta+\frac{N_{>d}(T)}{d}\right\}.}
\end{equation}
\end{lemma}
\end{samepage}

\begin{samepage}
Taking $d=\sqrt{T/L_\delta}$ gives the additional term of order $\sqrt{T L_\delta}$ in \thm{main}. Taking $d=n_{\max}(T)$, the finest resolution proposed through $T$, makes the count vanish. We use this second choice to bound the expectation.
\end{samepage}

\begin{proof}
\step{Accounting for the proposals}
Use subscripts for quantities after a round. Suppose $p$ is active after round $t$. It last became active on a sampled proposal, since that is the only way to play an inactive forecast. It has kept the same sign ever since. Thus every query after that sample was above its left endpoint for sign $+$, or below its right endpoint for sign $-$. All $D_t(p)$ samples counted by the forecaster still count for the grid. At an outermost midpoint use its designated sign instead. For the resulting sign $\sigma$, \eqref{eq:excess} gives
\[
  1\le D_t(p)\le C_{t,\sigma}(p),\qquad
  |R_t(p)|\le 2+4\Delta_p C_{t,\sigma}(p)+ A_t(p).
\]
The first round queries the grid. Each proposal counts for at least one sign when made, so $\G_t(\kappa)\ge\kappa n_{\max}(t)$ for scalar $\kappa\ge1$. Every forecast is proposed on its first use. Since the grid sizes are powers of two, summing over all sizes through $n_{\max}(t)$ gives fewer than $2n_{\max}(t)$ midpoints. Thus inactive forecasts contribute at most $2n_{\max}(t)$.

\step{A potential whose slope is the score}
We must still control the excesses $A_t(p)$. Divide the score in \eqref{eq:score} by $Q_t$ and integrate it. At width $\Delta$ write
\[
 \rho_{t,\Delta}(v)=\min\{1,E(\Delta v/64)/Q_t\},\qquad
 \Phi_{t,\Delta}(A)=\int_0^A \rho_{t,\Delta}(v)\,dv,\qquad
 Z_t=\sum_p\Phi_{t,\Delta_p}(A_t(p)).
\]
Set $Z_0=0$. At fixed $A$ this potential cannot increase with $t$. Its slope is one above $64\log_2 Q_t/\Delta$. Hence
$A\le\Phi_{t,\Delta}(A)+64\log_2 Q_t/\Delta$. The grid pays for the second term at every active forecast, since each has a counted proposal and $\log_2 Q_t\le2\log_2 t$. We have proved
\begin{equation}\label{eq:error}
 \boxed{\err_t\lesssim\G_t(\log_2(2t))+Z_t,\qquad 0\le Z_t\le\err_t\le t.}
\end{equation}

\step{Why four widths suffice}
Let $\sigma_t(p)$ be the sign of $R_{t-1}(p)$ if active and zero otherwise. For the sampled forecast, abbreviate $A=A_{t-1}(p)$ and $\Delta=\Delta_p$. The counter update gives
\begin{equation}\label{eq:excessstep}
 A_t(p)\le [A+\sigma_t(p)(Y_t-p)-4\Delta\ind_{\{p=\proposed_t\}}]_+ .
\end{equation}
Indeed, if $p$ was inactive, its new absolute error is at most two. If it becomes inactive, its excess is again zero. Otherwise the sign is unchanged and the bound follows from $[a+b]_+\le[[a]_++b]_+$. An absent proposal gives indicator zero.

We can choose a single comparison point $p^\circ$ so that every active candidate $p$ satisfies
\begin{equation}\label{eq:margin}
 \sigma_t(p)(Y_t-p)-4\Delta_p\ind_{\{p=\proposed_t\}}
 \le \sigma_t(p)(Y_t-p^\circ)-\Delta_p/2 .
\end{equation}
Without a query take $p^\circ=U\in[U,L]$. With a positive proposal $p$, again take $p^\circ=U$. This gives the half-width margin for the old negative candidate if present. For the proposal itself, $L\ge p-\Delta_p/2$, and $U=2\xi_t-L$, so
\[
 U-p=2(\xi_t-p)+(p-L)\le 3\Delta_p+\Delta_p/2 .
\]
The four widths we allowed leave half a width to spare. Reflect the argument for a negative proposal, taking $p^\circ=L$. For an inactive proposal take $p^\circ=p$.

\step{Cancellation for either outcome}
Let $\mathcal F_{t-1}$ be the history before the round, including any independent random bits for the grid, which we may draw in advance. For the sampled $p$ put
\[
 X_t=\rho_{t,\Delta}(A)\,\sigma_t(p)(Y_t-p^\circ).
\]
With one candidate $X_t\le0$. Indeed, either the sign is zero or the opposite candidate is missing, giving $p^\circ=1$ for sign $+$ and $p^\circ=0$ for sign $-$. With two candidates the probabilities before rounding satisfy
\[
      \pi^0(q_+)m_t(q_+)=\pi^0(q_-)m_t(q_-).
\]
For each outcome, the coefficients of $Y_t-p^\circ$ therefore cancel in the unrounded average of $X_t$. Conditional on $\mathcal F_{t-1},Y_t$, the private draw still has law $\pi_t$. Rounding moves at most $1/(2Q_t)$ probability between values in $[-1,1]$, so $\E[X_t\mid\mathcal F_{t-1}]\le1/Q_t$.

\step{Spending the half-width}
We claim
\begin{equation}\label{eq:potential}
 Z_t-Z_{t-1}\le X_t-\tfrac14\Delta X_t^2+3/Q_t .
\end{equation}
Only the sampled term can increase. If it was inactive then $Z_t\le Z_{t-1}$ and $X_t=0$. Otherwise write $\Phi=\Phi_{t,\Delta}$, $\rho=\rho_{t,\Delta}$ and $v=\sigma_t(P_t)(Y_t-p^\circ)-\Delta/2$. By \eqref{eq:excessstep} and \eqref{eq:margin}, $|v|<2$ and $A_t(P_t)\le[A+v]_+$. If $A+v<0$ the term vanishes, and $A<2$ gives $|X_t|\le\rho(A)\le2/Q_t$, proving \eqref{eq:potential}.

Otherwise every slope of $\rho$ between $A$ and $A+v$ is at most $\Delta\rho(A)/32$. Indeed, before the cap the slope on piece $j$ is $\Delta\,2^j/(64Q_t)$ and $\Delta A/64$ changes by less than one, so $2^j/Q_t\le2\rho(A)$. Integrating the linear bound in either direction gives
\[
 Z_t-Z_{t-1}\le\Phi(A+v)-\Phi(A)
 \le\rho(A)(v+\Delta v^2/64)
 \le X_t-\tfrac14\Delta\rho(A).
\]
This implies \eqref{eq:potential} since $X_t^2\le\rho(A)$. On rounds with only one candidate we may now replace $X_t$ by zero, since it was nonpositive. We still have $\E[X_t\mid\mathcal F_{t-1}]\le1/Q_t$.

\step{One event for all resolutions}
The negative term in \eqref{eq:potential} pays for fluctuations on coarse grids. To see this, fix $d=1,2,4,\ldots$ and put $\lambda=1/(4d)$. Since $\log(1+x)\ge x-x^2$ for $|x|\le1/2$, on a round with $\Delta=\Delta_{P_t}$ we have
\[
 Z_t-Z_{t-1}\le
 \frac{\log(1+\lambda X_t)}{\lambda}+\frac3{Q_t}
 +\frac{X_t^2}{4d}\ind_{\{1/\Delta>d\}} .
\]
Indeed, if $1/\Delta\le d$, then $\Delta/4\ge\lambda$ covers the entire quadratic cost. On a finer grid the remainder is at most $1/(4d)$ and vanishes on single-candidate rounds. Since $1+\lambda\E[X_t\mid\mathcal F_{t-1}]\le\exp(\lambda/Q_t)$, we have a nonnegative supermartingale starting at one,
\[
 \prod_{i=1}^t \bigl[(1+\lambda X_i)\exp(-\lambda/Q_i)\bigr] .
\]
By Ville's inequality, the probability that the product ever exceeds $2d/\delta$ is at most $\delta/(2d)$. These probabilities sum to $\delta$ over the powers of two. Taking logarithms and using $\sum_i1/Q_i=2$ and $X_i=0$ on single-candidate rounds gives, on one event of probability at least $1-\delta$, for every $T,d$,
\[
 \max_{t\le T}Z_t\le 8+4d\log(2d/\delta)+\frac{N_{>d}(T)}{4d}.
\]

\step{Allowing every cutoff}
Fix $T$ on this event and put $n=n_{\max}(T)$. We saw that $C_T\ge n\log_2(2T)$. If $n>T$ this already bounds the error. Otherwise, for $1\le d\le n$ round $d$ up to the next power of two $d'\in[d,2d)$, with $d'\le n$. This only decreases the count, and $C_T$ covers $d'\log(2d')$. For $d>n$ simply use $n$. Finally, for $0<d<1$, summing \eqref{eq:potential} gives
\[
       \max_{t\le T}Z_t\le6+N_{>0}(T)\le6+N_{>d}(T)/d .
\]
Together with \eqref{eq:error} this proves \eqref{eq:scalebound}.

\step{Expectation}
For fixed $T$ take $\delta=1/(2T)$ and $d=n_{\max}(T)$. The simultaneous bound allows this random choice of $d$. The term $d\log(2T)$ is covered by $C_T$. Since $\err_t\le T$ for $t\le T$, the exceptional event contributes at most $1/2$ to the expectation, also covered by the first query.
\end{proof}

More generally, for any $k\ge0$, taking $d=k+\sqrt{N_{>k}(T)/L_\delta}$ in \eqref{eq:scalebound} bounds the infimum by $kL_\delta+2\sqrt{N_{>k}(T)L_\delta}$ since $N_{>d}(T)\le N_{>k}(T)$ (take a limit if $d=0$).

\subsection{From proposals to a tree of batches}\label{sec:round}

For now fix a prefix of a single phase, with $s\ge1$ queries. Compute $G$ using only this prefix. We will return to the full sequence in \sect{implementation}. Every proposal lies within $3\Delta_{\proposed_t}/2$ of its query, as required by \lem{F}. Since $M\le s$, \alg{round} stops by the first level with $n_\ell>\sqrt s$.

For a fixed sign, each counted proposal costs us its width. The first time we account for a particular midpoint we must also pay an amount proportional to its inverse width. A stop pays for the proposal. The decision to continue one level earlier pays for the midpoint.

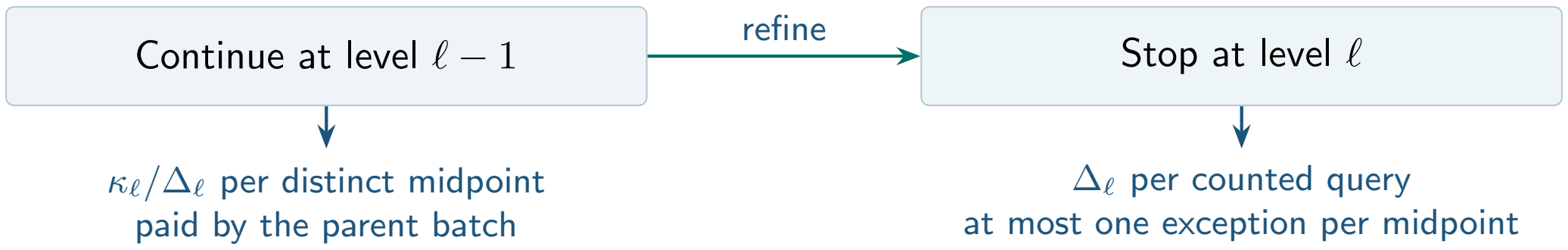
\begin{figure}[!htb]
\centering
\begin{tikzpicture}[x=1cm,y=1cm]
\node[box,minimum width=5.6cm,minimum height=.86cm] (p) at (3,1.4){Continue at level $\ell-1$};
\node[box,minimum width=5.6cm,minimum height=.86cm,fill=pale] (q) at (11,1.4){Stop at level $\ell$};
\draw[arr] (p)--node[above,lab]{refine}(q);
\draw[barr] (p.south)--++(0,-.37) node[below,lab]{$\kappa_\ell/\Delta_\ell$ per distinct midpoint\\paid by the parent batch};
\draw[barr] (q.south)--++(0,-.37) node[below,lab]{$\Delta_\ell$ per counted query\\at most one exception per midpoint};
\end{tikzpicture}
\caption{The two terms of $G_\sigma(\kappa)$ for proposals at level $\ell>1$. The parent can also pay for one exceptional proposal of each midpoint.}\label{fig:cost}
\end{figure}

\paragraph{What can a batch pay for?}
At level $\ell$, write $n=n_\ell$ and $\kappa_\ell=\kappa(n_\ell)$. A batch of capacity $M$ can produce up to $M$ stops. Their combined cost is at most $M/n$. A single new midpoint costs $\kappa_\ell n$. The geometric mean of these costs is $\sqrt{\kappa_\ell M}$. We use this geometric mean as the batch charge, capped at $M/n$. Thus
\begin{equation}\label{eq:batchcost}
                 c_\ell(M)=\min\{M/n,\sqrt{\kappa_\ell M}\}.
\end{equation}
The weight $u$ used to decide whether to stop supplies two multipliers, $u$ for $+$ and $1/u$ for $-$. Write $V=\max\{u,1/u\}$. We want the larger multiplier to cover all the stops, or the smaller one to pay for a new midpoint at the current resolution. This suggests a simple rule,
\begin{equation}\label{eq:balancegrid}
                   \text{stop if}\qquad M\le\kappa_\ell n^2 V^2 .
\end{equation}
Indeed, at a stop $M/n\le V\sqrt{\kappa_\ell M}$, so $Vc_\ell(M)\ge M/n$. On continuation both terms in \eqref{eq:batchcost} exceed $V\kappa_\ell n$, so $c_\ell(M)/V>\kappa_\ell n$. The next lemma lets us stop earlier as long as we can still pay for the stops up to a factor $b^2$. The cost of new midpoints already brings in a factor of order $b^2$. A parent has at most $b$ children, and each child's midpoint costs at most $2b$ times as much as the parent's.

We state the counting argument for any nested grids, so we can also use it for the forecaster in \sect{unrestricted}. Fix a sign $\sigma$ and let $I$ index the queries counted for it in the sequence under consideration. A visit to any cell along the path of query $i$ \emph{counts} for $\sigma$ if the resulting proposal counts for $\sigma$, that is, if $i\in I$. We determine this only in the analysis, after fixing the prefix. Write $u_{\ell,i}>0$ for the weight used at level $\ell$ on query $i$, with $V=\max\{u_{\ell,i},1/u_{\ell,i}\}$ on that visit. At each level partition the visits into batches $J$, viewed as sets of query indices. Keep all past batches in the sums, including those ended by resets. An empty maximum is zero.

\begin{lemma}[Counting proposals]\label{lem:proposals}
Suppose each query in $(0,1)$ visits the cells containing it on successive nested grids, starting at level one and stopping by level $m$. Let $n_0=1$ and $2\le n_\ell/n_{\ell-1}\le b$, with dyadic resolutions. Assume $\kappa_1=1$ and $\kappa_{\ell+1}\le2\kappa_\ell$. Each batch lies in one cell and has at most $M$ stops for its capacity $M$, with any number of continuations. Use the shift in \alg{round}. Suppose each visit satisfies the applicable inequality
\[
 \underbrace{M/n_\ell\le b^2 Vc_\ell(M)}_{\text{at a stop}},
 \qquad
 \underbrace{\kappa_\ell n_\ell<c_\ell(M)/V}_{\text{on continuation}} .
\]
Then
\begin{equation}\label{eq:proposals}
 G_\sigma(\kappa)\lesssim b^2\left(1+\sum_{\ell=1}^m
 \sum_{J\text{ at }\ell} c_\ell(M_J)\max_{i\in I\cap J}u_{\ell,i}^{\sigma}\right).
\end{equation}
Moreover, if $i\in I$ visits cell $r$ at level $\ell$, every later visit to that level is at a cell $y$ with $\sigma(y-r)\ge-1$.
\end{lemma}
\begin{proof}
\step{The one-cell allowance survives coarsening}
For any query point $\xi$ put $r_k(\xi)=1+\fl{n_k \xi}$, even if its visit stopped earlier. Suppose $i\in I$ stops at level $k$ after visiting cell $r=r_k(\xi_i)$, before the shift. For every later query $j$ in this sequence we have
\[
 \begin{array}{lll}
 \sigma=+: & \xi_j>\proposed_i-\Delta_k/2\ge(r-2)\Delta_k, & r_k(\xi_j)\ge r-1,\\
 \sigma=-: & \xi_j<\proposed_i+\Delta_k/2\le(r+1)\Delta_k, & r_k(\xi_j)\le r+1 .
 \end{array}
\]
For $\ell\le k$ the map $r_k\mapsto\ceil{r_k/(n_k/n_\ell)}$ is nondecreasing and sends adjacent indices to indices at most one apart. This proves the last assertion.

\step{The cost per proposal}
Write $D_\ell$ for the inner sum in \eqref{eq:proposals}. If a batch contains a counted stop with $u^\sigma=V$, its contribution to $b^2D_\ell$ is at least $M/n_\ell$. This covers every counted stop in that batch.

For a given midpoint $p$ there is at most one counted stop with $u^\sigma<V$. Indeed, for $+$ such a stop has $u<1$. Since $p$ cannot be the rightmost midpoint, the shift is to the right. Hence $\xi_i<p-\Delta_p/2$, excluding all earlier proposals of $p$ from $G_+(\kappa)$. For $-$ the shift is left and $\xi_i\ge p+\Delta_p/2$, with the analogous boundary convention. Include this possible exception in the cost of the midpoint, at most doubling it.

\step{The cost per midpoint}
For each counted midpoint at level $\ell>1$, choose one counted query proposing it. Its batch at level $\ell-1$ contributes at least $\kappa_{\ell-1}n_{\ell-1}$ to $D_{\ell-1}$, since on continuation even the smaller multiplier $1/V$ suffices. After shifts, one parent batch can give rise to at most $b+2$ distinct midpoints at the next level. Each costs at most $2\kappa_\ell n_\ell\le4b\kappa_{\ell-1}n_{\ell-1}$, including its possible exception. At level one the total cost of the midpoints is at most $2b^2$. Adding the two costs in \fig{cost} gives
\[
 G_\sigma(\kappa)\le 2b^2+b^2\sum_{\ell=1}^m D_\ell
 +4b(b+2)\sum_{\ell=1}^{m-1}D_\ell ,
\]
as claimed.
\end{proof}

\paragraph{The local estimate.}
Return to a phase of \alg{round}. Take $\kappa=1$, let $m$ be the deepest level reached and put $b=\max\{B,\log_2 n_m\}$. Write $n=n_\ell$ on a visit to level $\ell$.
The extra term $(\log_2 n)^3$ in the stopping rule saves space by allowing us to stop earlier than in \eqref{eq:balancegrid}. Thus the continuation inequality still holds. At a stop we have
\[
 \frac{\sqrt M}{n}\le\max\{V,(\log_2 n)^{3/2}\}\le b^2 V ,
 \qquad\text{so}\qquad M/n\le b^2 Vc_\ell(M).
\]
This verifies the hypotheses of \lem{proposals}. It remains to sum the charges in \eqref{eq:proposals}.

Fix a parent batch of capacity $A$ with $B$ children. Index the visits to its children in order, and write $w_i$ for the weight returned on visit $i$. For sign $\sigma$, select any subset $I$ of these visits such that for each selected visit to child $r$,
\[
          \sigma(y-r)\ge-1\qquad\text{for every later visit to a child }y.
\]
This condition includes later visits outside $I$. For child batches $H$ we will prove in \sect{group} that
\begin{equation}\label{eq:groups}
 \boxed{\displaystyle
 \sum_H M_H^g\max_{i\in I\cap H}w_i^\sigma
 \le L_B B^{2g-1} A^g, \qquad L_B=C(1+\log B)^{1-g}.}
\end{equation}
Here $C\ge2$ is absolute. For the root take $A=s$, the number of queries in the prefix under consideration. We first show why these are exactly the powers of $B$ and $A$ we need.

\begin{lemma}[Combining levels]\label{lem:R}
Under \eqref{eq:groups}, every nonempty prefix of $s$ queries within a phase satisfies
\[
                         G(1)\lesssim b^2 s^g L_B^m .
\]
\end{lemma}

\begin{proof}
Fix a sign and let $I$ again consist of all queries counted for it. Since $1/2\le g\le1$, interpolating between the two costs gives
\[
 c_\ell(M)=\min\{M\Delta_\ell,\sqrt M\}
 \le (M\Delta_\ell)^{2g-1}(\sqrt M)^{2-2g}
 =\Delta_\ell^{2g-1}M^g .
\]
It therefore suffices to sum the larger charges
\[
 d(J)=\Delta_\ell^{2g-1}M_J^g\max_{i\in I\cap J}u_{\ell,i}^{\sigma}.
\]
Give the root charge $s^g$ and use $u_{0,i}=1$. Take any batch $J$ at width $\Delta$. Every child batch $H$ belongs to exactly one such $J$. On a selected visit $i$ to $H$ the product satisfies $u_{\ell+1,i}^\sigma=u_{\ell,i}^\sigma w_i^\sigma$. Bound the first factor by its maximum on the selected visits to $J$. For the second apply \eqref{eq:groups}, using the one-cell allowance in \lem{proposals}. Therefore
\begin{equation}\label{eq:rows}
 \sum_{H\text{ child of }J}d(H)
 \le \underbrace{(\Delta/B)^{2g-1} B^{2g-1}}_{\Delta^{2g-1}}
 L_B M_J^g \max_{i\in I\cap J}u_{\ell,i}^\sigma
 = L_B d(J)
\end{equation}
for nonroot $J$, with the same bound at the root using $M_J=s$ and maximum at most one. The widths cancel the size of the game at every split. Summing over parents, the total charge at level $\ell$ is at most $s^g L_B^\ell$. Since $L_B\ge2$, the sum of these bounds is at most twice the last. Apply \lem{proposals} for both signs.
\end{proof}

\subsection{Grouping visits by parity, side label and capacity}\label{sec:group}

Why group visits by parity, side label and capacity? Parity removes the one-cell allowance in \lem{proposals}. Within one parent batch and one parity list, fix a record sign, a rank,
a capacity and a side label. All visits with that rank, capacity and
label that count for this sign belong to a single batch, even if the
cell has reset many times. Fixing the capacity makes all batches in the group carry the same factor $M^g$ in \eqref{eq:groups}.

The \emph{side label} is known at the time of the visit. The \emph{record sign} $\sigma$ refers to an inequality involving future visits. The key observation is that after a weak record the side label can change at most once. To see how the labels move, picture a single cut in each parity list. All ranks labeled $\mathrm{L}$ are to its left and all ranks labeled $\mathrm{R}$ to its right. A visit puts the cut immediately after the visited rank if it carries $\mathrm{L}$, immediately before it if it carries $\mathrm{R}$.

Consider visits $1,1,2,1,1,2,\ldots$ in one parity list. Every visit to $1$ is a weak positive record. On its second visit, rank $1$ carries $\mathrm{R}$ and reaches capacity two. Three visits later it reaches capacity two again, this time with label $\mathrm{L}$. It will keep this label forever. Even if we repeat this pattern indefinitely, only these two batches at rank $1$ ever have capacity two. See \fig{cut}.

\begin{figure}[H]
\centering
\begin{tikzpicture}[x=1.55cm,y=.71cm]
\node[lab,anchor=east] at (-.61,1){visit};
\node[lab,anchor=east] at (-.61,0){rank $1$};
\node[lab,anchor=east] at (-.61,-1){rank $2$};
\node[lab] at (0,1){start};
\foreach \j/\a in {1/1,2/1,3/2,4/1,5/1,6/2}{\node[lab] at (\j,1){$\a$};}
\foreach \j/\s/\c/\d in {0/R/0/0,1/R/1/0,2/R/2/0,3/L/0/1,4/L/1/1,5/L/2/1,6/L/2/2}{
 \draw[rulegray,fill=fog] (\j-.47,-.41) rectangle (\j+.47,.41);
 \draw[rulegray,fill=fog] (\j-.47,-1.41) rectangle (\j+.47,-.59);
 \node at (\j,0) {$(\mathrm{\s},\c)$};
 \node at (\j,-1) {$(\mathrm{R},\d)$};}
\foreach \j/\y in {1/0,2/0,3/-1,4/0,5/0,6/-1}{
 \draw[blue,thick] (\j-.47,\y-.41) rectangle (\j+.47,\y+.41);}
\draw[sea,thick,fill=sea!10] (2.53,-.41) rectangle (3.47,.41);
\node[sea] at (3,0){$(\mathrm{L},0)$};
\end{tikzpicture}
\caption{Visits $1,1,2,1,1,2$ in one parity list. Each entry gives the side label and count after the visit. Blue outlines mark the visited cells. The first visit to $2$ resets rank $1$. The next two visits to $1$ keep its label $\mathrm{L}$, so the second visit to $2$ leaves its count intact.}\label{fig:cut}
\end{figure}

\begin{lemma}[Side-label changes]\label{lem:cut}
In one list of ranks, start with all side labels $\mathrm{R}$ and counts zero. Apply the side-label and reset rules of \alg{visit}. At the visited rank either increment the count or leave it unchanged.
\begin{enumerate}
\item Determine the weak records in the \emph{full list}. For a fixed record sign $\sigma$, rank $a$ and side label, all weak records of sign $\sigma$ at $a$ with that side label occur without an intervening reset of $a$.
\item For an integer $m\ge1$, retain any subset of visits whose updated count is at least $m$. Split the retained visits by the side label at the visited rank, preserving their order. Count runs separately in each resulting list, a run being a maximal consecutive block of equal ranks. The total number of runs is at most twice the number of increments from $m-1$ to $m$.
\end{enumerate}
\end{lemma}
\begin{proof}
After a weak positive record at $a$, every subsequent visit is at $a$ or above it. A visit to $a$ keeps its side label. A visit above it sets its label to $\mathrm{L}$. Thus the only possible change is from $\mathrm{R}$ to $\mathrm{L}$, once, as in \fig{cut}. Reverse the argument for weak negative records.

For the second assertion, watch the two sets of cells with count at least $m$, one for each side label. At a retained visit to a cell labeled $\mathrm{L}$, we see the largest rank in the first set, since all ranks above it now carry $\mathrm{R}$. At a retained visit to a cell labeled $\mathrm{R}$, we see the smallest rank in the second set. In either list the first run requires an insertion. Between the last retained visit of one run and the first of the next, the extreme changes, requiring another insertion or a deletion. These intervals are disjoint within a list.

A cell enters one of the sets only when its count crosses from $m-1$ to $m$. It leaves only when a change of side label resets its count. Both sets start empty, so there are at most as many deletions as insertions, giving at most two runs per crossing in total.
\end{proof}

Why check records before splitting by side label? With visits $2,3,1,2$ in one parity list the visited labels are $\mathrm{R},\mathrm{R},\mathrm{L},\mathrm{R}$. Both occurrences of $2$ are weak positive records in the $\mathrm{R}$ list $2,3,2$, yet rank $2$ has reset twice between them. In the full list the visit to $1$ disqualifies the first $2$.

Why reset the counts? Repeat $2,3,1$ in the same parity list, incrementing on every visit. Without resets, ranks $2$ and $3$ would alternate in the $\mathrm{R}$ game at capacity $M$, producing $2M$ runs of cost $M$ in only $O(M)$ visits. With resets, the visit to $3$ changes rank $2$'s label to $\mathrm{L}$, and the visit to $1$ changes it back. Thus rank $2$ never progresses beyond capacity one.

Why keep separate games for the two side labels? In one parity list alternate visits to ranks $2,1,2,1,\ldots$, incrementing on every visit. Rank $1$ carries $\mathrm{L}$ on every visit to it, and rank $2$ carries $\mathrm{R}$. At capacity $M$ they make $M$ visits each. Together these form $2M$ runs, but separately they form just two. This difference matters because each run will cost us its capacity.

\paragraph{What a game must guarantee.}
For a nonempty group on $n=B/2$ ranks write $\mathbf a$ for its rank sequence so far and $h$ for its number of runs. We need, for either sign,
\begin{equation}\label{eq:weights}
 \sum_{a=1}^n\max_{\substack{i\in I_\sigma^{\rm weak}(\mathbf a)\\a_i=a}} w_i^\sigma
 \le 8\Wpre(n,h)\le 8\min\{n,B^{2g-1}h^g\}.
\end{equation}
The first inequality is proved in \sect{weights}. The second follows from unit weights and $g=\Gamma(\Wpre)$, with $\Wpre(1,h)=1$.

\begin{lemma}[Grouping]\label{lem:G}
Consider one parent batch with $B$ children. Use \alg{visit}, incrementing the visited count at most once per visit and on every visit of capacity one. Let $S$ be the total number of increments. For each nonempty group $\tau$, write $M_\tau$ for its capacity and $h_\tau$ for its number of runs. Then
\begin{equation}\label{eq:runs}
                     \boxed{\displaystyle\sum_\tau M_\tau h_\tau\le5S.}
\end{equation}
Assume \eqref{eq:weights}. Fix $\sigma$ and select visits $I$ satisfying the one-cell allowance of \lem{proposals}. Then \eqref{eq:groups} holds for the efficient grid. For either grid, summing over the child batches $H$ of a group $\tau$ gives
\begin{equation}\label{eq:capacity}
 \sum_{H\text{ in }\tau}\max_{i\in I\cap H} w_i^\sigma
 \le 8\min\{B/2,\ B^{2g-1}h_\tau^g\}.
\end{equation}
\end{lemma}

\begin{proof}
\step{Paying for runs}
At capacity one every visit increments, so these runs cost at most $S$. Fix a larger capacity $M$. Visits at this capacity start with count at least $M-1$. In each parity list apply part 2 of \lem{cut} at threshold $M-1$, retaining exactly the visits of capacity $M$. Each crossing from $M-2$ to $M-1$ pays for at most two runs, at a cost of $2M$.

Where do we find $2M$ units? The crossing completes a batch of capacity $M/2$. Charge four units to each of its $M/2$ increments. The completed batches are disjoint even as we vary $M$, since each increment has only one capacity and belongs to only one batch. This costs at most $4S$ more, proving \eqref{eq:runs}. The argument allows arbitrarily many visits between increments.

\step{One entry per contributing batch}
Among children of one parity, $\sigma(y-r)\ge-1$ implies $\sigma(y-r)\ge0$. Thus each selected visit is a weak record in its full parity list. By part 1 of \lem{cut}, selected visits at a fixed rank with the same side label have no intervening reset. Fixing the capacity as well puts them in a single batch. Now restrict to their group. Each selected visit is still a weak record, so one maximum at this rank covers the whole contribution of the batch. By \eqref{eq:weights} this proves \eqref{eq:capacity}.

\step{Combining the groups in the efficient grid}
Here every visit increments, so a parent batch of capacity $A$ has $S\le A$ and $M_\tau\le A$. This also holds at the root with $A=s$. Multiply \eqref{eq:capacity} by $M_\tau^g$ and write $x_\tau=M_\tau h_\tau$. Up to an absolute constant, the contribution of a group to \eqref{eq:groups} is at most
\[
             \min\{B M_\tau^g,\ B^{2g-1}x_\tau^g\}.
\]
There are at most four groups at each capacity, one per parity and side label. For capacities up to $A/B^2$ the first bound sums geometrically to $O(B(A/B^2)^g)=O(A^g)$. The remaining capacities give at most $8\log_2 B$ groups. By concavity and \eqref{eq:runs}, the second bound sums over these groups to at most
\[
 B^{2g-1}(8\log_2 B)^{1-g}\left(\sum_\tau x_\tau\right)^g
       \le B^{2g-1}(8\log_2 B)^{1-g}(5A)^g .
\]
This is \eqref{eq:groups}. The cutoff at $A/B^2$ is used only in the proof.
\end{proof}

\subsection{One weight rule for every number of runs}\label{sec:weights}

What happens when a rank comes back? In $3,5,3$ both occurrences of $3$ are weak positive records. The first could have the larger weight, even though the last is the only strict positive record at $3$. We first show why keeping the larger weight costs nothing in the prefix game. We then show how one table can serve all horizons.

\paragraph{From strict records to weak records.}
The following observation also applies to the games in \app{scale}. As in \sect{master}, use one length-$n$ array for each record sign, with one entry per rank. In a strict array, record the contribution of the unique strict record at that rank, or zero. In a weak array, record the maximum at that rank as in \eqref{eq:weights}.

\begin{lemma}[Two subsequences]\label{lem:weak}
Any prefix rule for strict records gives an online rule for weak arrays using only weights of the original rule. After $h$ runs, each weak array is bounded entrywise by the corresponding strict array on some subsequence of at most $h$ ranks (possibly different for the two signs). In particular the two games have the same prefix value when the weak game counts runs.
\end{lemma}

Why two subsequences? On a return to rank $a$, one sign may need the old entry at $a$ and the other the new one. We can afford one possible shortfall at $a$ in each subsequence, on opposite signs. The next distinct rank tells us which shortfall no longer matters. If it is above $a$, the negative entry at $a$ disappears, and if it is below $a$, the positive entry disappears.

\begin{proof}
Keep two subsequences, initially empty, on which we run the strict rule. After rank $a$, maintain the following invariant for each sign $\sigma$. The strict arrays on its subsequence dominate both weak arrays entrywise except possibly the entry for $-\sigma$ at $a$. Repeat the last weight on an immediate repetition. This changes neither weak array.

When the next rank $b$ exceeds $a$, choose the positive subsequence, since the negative entry at $a$ is about to disappear. For $b<a$ choose the negative one. At the first step choose either empty subsequence. Append $b$ to the chosen subsequence and play the strict rule's reply there.

Keep both versions of this subsequence, before and after appending $b$. Both dominate every surviving entry away from $b$. At $b$ the old version covers the previous entries and the new version supplies the new weights. For each sign retain the old version if the old entry wins the weak maximum at $b$, and the new version otherwise. The two choices can coincide. This restores the invariant. Each run adds at most one rank. Conversely a weak bound for $h$ runs covers strict records on every sequence of length at most $h$.
\end{proof}

\begin{lemma}[Stationary weights]\label{lem:W}
The rule of \sect{master} satisfies \eqref{eq:weights}. Its table takes
$\exp(O(B\log\log(4B)))$ operations to prepare. Each visit then requires a single lookup.
\end{lemma}

\begin{proof}
\step{Computing the table}
List the successors for every state and input rank, with each state's class as defined in \sect{master}. Start with no marks. In each pass apply the following test simultaneously to all unmarked states.
\begin{quote}
Mark the state if some rank forces every reply to lead either to a higher class or to a state in the same class marked in an earlier pass.
\end{quote}
Stop when a pass adds no marks. Give a state first marked in pass $j$ lifetime $j-1$, and give the remaining states infinite lifetime. Indeed, a state is unmarked after $j$ passes exactly when we can handle $j$ further moves without an upward exit, counting a downward exit as success. This holds at $j=0$. For the induction step, each rank must allow a move down or a move within the class to a state still unmarked after the preceding pass. Moving down suffices even if the destination was itself marked.

For each state and rank store the weight chosen in \sect{master} and the index of the resulting state. Each of the $B$ entries of the two arrays is zero or one of $1+2\log_2 B$ powers of two. Thus even enumerating all pairs of arrays, searching for successors by exhaustive scans, and making one pass per state costs $\exp(O(B\log\log(4B)))$ operations.

\step{Why a drop counts as success}
Fix a prefix with $h$ runs. Put $W_*=\Wpre(n,h)$ and let $K$ be the first power of two at least $4W_*$. These numbers are used only in the proof.

From any state of class below $K$, we can handle another $h$ steps within $K$. To see this, take an optimal strict prefix rule for $h$ steps (\prop{prefix}). Since the newest step counts for both signs, all its weights and reciprocals are at most $W_*\le n$. Round its weights to powers of two within a factor of two, still in $[1/B,B]$. By \lem{weak} the resulting weak-record rule from all-zero arrays keeps the sum of entries in each array at most $2W_*$. Play these replies while carrying along the old entries. Old records can only disappear or be subsumed in a maximum. The sum of entries in each array is therefore at most
\[
                  \underbrace{K/2}_{\text{old entries}}+
                  \underbrace{2W_*}_{\text{new entries}}\le K .
\]

\step{Why only changes of rank matter}
After $r$ runs the state either has class below $K$, or has class $K$ and lifetime at least $h-r$. Initially its class is one. From below $K$, the preceding comparison always offers a successor of class at most $K$. If the smallest available class is $K$, the comparison can still handle $h-1$ further steps. The rule chooses a successor with at least this lifetime.

In class $K$, starting a new run uses at most one unit of lifetime. Indeed, while $r<h$ we have positive lifetime, so a drop is possible or we can stay in class $K$ with lifetime at least $h-r-1$. An immediate repetition in this game's input consumes no lifetime, even if the lifetime is already zero. Indeed, replaying the preceding weight would leave both arrays unchanged, and our rule can do at least as well. This proves the invariant and bounds the sum of entries in each array by $K<8W_*$.
\end{proof}

The two subsequences in \lem{weak} and the comparison rule for $h$ steps are only witnesses in the proof. A group stores one state index. Its two arrays retain the largest surviving contribution at each rank for each sign, however often the class has changed.

\subsection{The rate and the cost of play}\label{sec:implementation}

A larger branching factor means fewer levels, but preparing the table takes longer. We update the branching factor only when the query count doubles. We first show why we can afford to start over.

\begin{proof}[Proof of the upper bound in \thm{main}]
\step{Adding the costs of the phases}
Fix a history through round $T$. For each phase $N$ begun by then, let $\G^{[N]}(1)$ be the largest $G(1)$ over its prefixes so far, using only the queries in that phase. Then
\begin{equation}\label{eq:phases}
 C_T=\G_T(\log_2(2T))\le\log_2(2T)\sum_N\G^{[N]}(1).
\end{equation}
Indeed, truncate the history at any round through $T$. If a proposal counts for a sign, it passes the test against every later query in its own phase up to the truncation. Its midpoint determines its width and hence also the boundary convention. This pays for every counted proposal. Each distinct midpoint counted for a sign is paid for in at least one phase, possibly several. Taking the maximum gives \eqref{eq:phases}.

It matters that we add the grid costs \emph{before} applying \lem{F}. Suppose the first four outcomes are ones. On all four rounds $\xi_t=1/2$ and we play $1/4$. This forecast becomes active on the second round. By the fourth, $D(1/4)=3$, yet the new phase has made just one proposal. The full sequence covers this count. Since $R,D$ and the round number persist, we can apply \lem{F} once without dividing the failure probability among phases.

\step{How large a table is ready}
Write $P(B)$ for the cumulative number of operations to prepare all tables through size $B$. Use the explicit enumeration in \lem{W}, in a fixed order. For dyadic $B\ge4$ we have
\[
       \log P(B)\asymp B\log\log(4B).
\]
The upper bound is \lem{W}. The lower bound follows just from listing the candidate states (pairs of arrays with $B$ entries in total), each entry having $2+2\log_2 B$ possibilities.

Set $P(2)=0$ and $H=\log(2N)$. Just before query $N$ we have performed one operation for each fourth power strictly below $N$. Thus the size $B$ used throughout the phase satisfies
\[
           P(B)\le\fl{(N-1)^{1/4}}<P(2B).
\]
In particular $B=O(H)$. For all large $N$ even a dyadic size of order $H/\log H$ is ready, since its log cost is $O(H\log\log H/\log H)=o(H)$. Hence $\log B=\log H+O(\log\log H)$.

\step{The cost of a phase}
Every prefix has at most $N$ queries. To continue at resolution $n$ requires $n^2<M\le N$. Since $n_\ell=B^\ell$, the deepest level $m$ and the parameter $b$ in \lem{R} satisfy
\[
        m\le 1+\frac{\log N}{2\log B},\qquad
        b=\max\{B,\log_2 n_m\}=O(H).
\]
Lemmas~\ref{lem:W} and~\ref{lem:G} give the local estimate \eqref{eq:groups}. Applying \lem{R} to every prefix yields
\[
       \G^{[N]}(1)\lesssim H^2 N^g
              L_B^{\,1+\log N/(2\log B)},\qquad
       L_B=C(1+\log B)^{1-g}.
\]
Here $\log L_B=(1-g)\log\log H+O(1)$. Replacing $\log B$ by $\log H$ in the denominator costs only $O((\log\log H)^2/\log H)=o(1)$ inside the parentheses below. Thus
\[
 \log\G^{[N]}(1)\le g\log N+
        \frac{H}{2\log H}\big((1-g)\log\log H+O(1)\big).
\]
With a sufficiently large constant in the $O(1)$ term this bound is eventually increasing. Use it at $N=T$ for every phase, absorbing the finitely many small phases into the constant. The number of phases and the prefactor in \eqref{eq:phases} together add only $O(\log\log T)$ to the logarithm. Using $H=\log(2T)$ now gives the stated rate for $C_T$ on every history.

Now \lem{F} gives the expectation bound and, with $d=\sqrt{T/L_\delta}$ in \eqref{eq:scalebound}, the simultaneous probability bound. Absorb the absolute factors into $\rup$. The lower bound in \sect{lower} will identify $g=\gm$. There are at most two candidates. We verify the time and space claims next.
\end{proof}

\paragraph{Implementation.}
We use the word-RAM model with access to fair coins. We measure space in words, each holding $O(\log(2t))$ bits on round $t$. Addition, comparison, multiplication, integer division, binary length, shifts, bitwise operations and memory access take unit time on a constant number of words.

\step{Preparing the replies}
Keep the query count, the next fourth power and the largest completed size. The current phase keeps a pointer to its chosen table. One elementary preparation step takes constant time and allocates at most a constant number of words. Before we begin preparing size $B$, the enumeration at size $B/2$ alone has taken $\exp(\Omega(B\log\log(4B)))$ steps for large $B$. Thus even indices into the table under construction, using $O(B\log\log(4B))$ bits, fit in a constant number of current words. Preparing and keeping the tables takes $O(1+T^{1/4})$ space through round $T$.

\step{One node per split}
In phase $N$ we know in advance that $B=O(H)$ and $M\le N$, with $H=\log(2N)$. Allocate a node for the root. For any other cell $C$, allocate its node the first time we descend from $C$ to one of its children. The node stores a count and a child pointer for each of $C$'s $B$ children, together with four game indices for each $j=0,\ldots,\log_2 N$ (one for each parity and side label at capacity $2^j$). Keep the pointers across batch changes within the phase.

Two bit masks per parity implement \alg{visit}. The label mask has bit one for $\mathrm{L}$ and zero for $\mathrm{R}$. The other mask records the valid counts. Set the label bits strictly below the visited rank and clear those strictly above it, leaving its own bit unchanged. The exclusive OR of the old and new label masks identifies exactly the counts to invalidate. Read an invalid count as zero and mark it valid on the next increment.

When a cell $C$ starts a new batch, clear all masks in $C$'s own node, if allocated. These include the label and count masks for both parities and a mask indicating which games have been initialized. Use the initial all-zero state on first access to a game. Old descendants are thus inaccessible until reinitialized. The game just updated belongs to $C$'s parent and is unaffected.

All masks fit in a constant number of words per node since $N\le q\le t$. Each visit takes constant time apart from allocating a node. The first visit in a newly allocated node always stops at capacity one, so at most one node is allocated on a query, even the first query of a phase. Its initialization takes $O(H)$ time. The depth is $O(\log(2t))$. We can leave all previous phases in memory, so a change of phase requires no traversal.

\par\smallskip\noindent\textit{Why the cube in the stopping test?}\enspace\ignorespaces
Each node uses $O(H)$ space. At resolution $n$ there are at most $n$ cells. Requiring more than $n^2(\log_2 n)^3$ visits before splitting gives a second bound on the number split, since the cells at this level share at most $N$ visits even across resets. Thus the number $K_N$ of allocated nodes, including the root, satisfies
\[
 K_N\le 1+\sum_{\ell=1}^m
        \min\left\{n_\ell,\frac{N}{n_\ell^2(\log_2 n_\ell)^3}\right\}
       \lesssim 1+\frac{N^{1/3}}{H}.
\]
Resolutions $n<N^{1/4}$ contribute $O(N^{1/4})$. On the rest, $\log_2 n\gtrsim H$ for large $N$. Sum $\min\{n,N/(n^2H^3)\}$ by splitting at $N^{1/3}/H$. Both tails are geometric since the resolutions at least double.

Each allocated node can give rise to at most $B+2$ proposed midpoints, allowing for both shifts. Keep the forecasting entries permanently in a balanced search tree keyed by midpoint. Store the two extreme active endpoints of each subtree, with the tie-breaking forecasts, so finding the candidates and updating the sampled entry take $O(\log(2t))$ time. The allocated nodes and all new forecasting entries in phase $N$ use $O(K_N H)=O(N^{1/3})$ space. Summing over dyadic $N\le T$ gives $O(T^{1/3})$ space even with the tables and all old grids.

\step{Exact arithmetic}
Every resolution reached by round $t$ is $O(\sqrt t\log(2t))=O(t)$. Cell indices and query points use dyadic arithmetic. At resolution $n=2^k$ write $u=2^z$. Since each of the $\ell$ weights lies in $[1/B,B]$ and $B^\ell=2^k$, we have $|z|\le k$. At capacity $2^j$ the stopping test is
\[
                        2^j\le 2^{2k}\max\{2^{2|z|},k^3\}.
\]
This takes a constant number of shifts, multiplications and comparisons.

In units of $\Delta_p/2$, $R(p)$ and $A(p)$ are integers of magnitude $O(t^2)$ and $D(p)\le t$. If $x=\Delta_p A(p)/64\ge\log_2 Q_t$ use the cap in \eqref{eq:score}. Otherwise evaluate $E(x)=2^{\fl{x}}(1+x-\fl{x})$ by a shift. The two scores have a common power-of-two denominator and polynomially bounded numerators. Integer division with remainder gives the rounded probability, sampled with at most $\log_2 Q_t$ fair bits. Together with the tree update and the grid visits this takes $O(\log(2t))$ time in the worst case.

The exact arrays suffice for all these guarantees. Appendix~\ref{sec:storage} gives a smaller table and shows how to use one grid throughout play when the horizon is known.

\subsection{A sharper bound with unrestricted computation}\label{sec:unrestricted}

What if the games on a grid could use all its cells at once? We could decide whether to stop using only the weight from that grid. We could also count a query only at the grid where it stops. Then the total number of increments over all grids would equal the number of queries.

\begin{corollary}[Unrestricted computation]\label{cor:unrestricted}
There is an anytime forecaster using at most two candidates per round such that, against every adaptive adversary,
\[
 \E\max_{t\le T}\err_t\lesssim T^g\log^{2(1-g)}(2T).
\]
For every $0<\delta<1$, with probability at least $1-\delta$ it satisfies simultaneously for all $T\ge1$
\[
 \max_{t\le T}\err_t\lesssim T^g\log^{2(1-g)}(2T)+\sqrt{T\log(1/\delta)} .
\]
\end{corollary}
\begin{proof}
Use \alg{master} with the following grid procedure in place of \alg{round}. Keep one permanent grid of each size $n=2^\ell$, $\ell=1,2,\ldots$, with no phase changes. Give each grid one parent with $B=n$ children and its own counts and games. On a query $\xi$ visit these grids in order until stopping, preparing each table on first use.

At each grid use \alg{visit} on child $1+\fl{n\xi}$ to obtain $(M,w)$. Take $u=w$ and $\kappa_\ell=\ell$ in \eqref{eq:balancegrid}. That is, stop if
\[
              M\le \ell n^2\max\{w,1/w\}^2 .
\]
At a stop increment the count and shift as in \alg{round}. On continuation leave the count unchanged. The game update, side-label changes and resets in \alg{visit} always stand.

All visits to a given cell at the same capacity between resets form \emph{one} batch. For example, if the cell has $k=M-1$ stops since reset and we continue, the next visit before reset tries $M$ again in that same batch. Only stops advance $k$, so each batch contains at most $M$ stops. We stop by the first $n>\sqrt T$, and every proposal lies within $3/(2n)$ of its query.

\step{Summing over grids}
Fix a prefix and a sign. The resolutions double, so in \lem{proposals} take $b=2$, even though the game at resolution $n$ uses all $B=n$ children. The payment inequalities follow directly from \eqref{eq:balancegrid}. The one-cell allowance lets us apply \lem{G} on each grid.

For a group $\tau$ at level $\ell$ put $x_{\ell,\tau}=M_\tau h_\tau$. Every visit at capacity one stops. Since only stops increment and each query stops once, \eqref{eq:runs} gives
\[
                      \sum_{\ell,\tau}x_{\ell,\tau}\le5T.
\]
By \eqref{eq:capacity} the contribution of the group to the sum in \eqref{eq:proposals} is at most eight times
\[
 \min\{M_\tau/n,\sqrt{\ell M_\tau}\}\, n^{2g-1}h_\tau^g
   =\ell^{1-g}f(z)x_{\ell,\tau}^g,\qquad
 z=\frac{M_\tau}{\ell n^2},\quad f(z)=\min\{z^{1-g},z^{1/2-g}\}.
\]
At each level there are at most four groups per dyadic capacity. Since $1/2<\log(9/2)/\log18\le g\le2/3$, the sum of $f(z)^{1/(1-g)}$ over these groups is bounded by an absolute constant, by geometric decay on either side of $z=1$. H\"older over all levels and groups now gives, after summing both signs and maximizing over prefixes,
\[
 \G_T(\kappa)\lesssim 1+
 \left(\sum_{\ell\le 1+\log_2\sqrt T}\ell\right)^{1-g} T^g
 \lesssim T^g\log^{2(1-g)}(2T).
\]

\step{Paying the actual logarithmic cost}
For $n\ge T^{1/4}$ we have $\log_2(2T)\le5\log_2 n$. On all coarser grids combined, even counting every midpoint for both signs costs at most
\[
 2\log_2(2T)\sum_{2^\ell<T^{1/4}} 4^\ell
 \lesssim\sqrt T\log(2T)
\]
for the first term of $G(\log_2(2T))$. The second is unchanged. Since $g$ is bounded away from $1/2$, the same bound holds for $\G_T(\log_2(2T))$ as for $\G_T(\kappa)$. Apply \lem{F} with $d=\sqrt{T/L_\delta}$ in \eqref{eq:scalebound} for the probability bound.
\end{proof}

\section{An oblivious adversary attaining the game exponent}\label{sec:lower}

An oblivious adversary must choose future means before it knows where the forecaster will make an error or which sign that error will have. We will give each sign a chance of persisting, even conditional on the means revealed so far.

First we need a game of the right size for horizon $T$. A game on $n$ ranks with $h$ steps suggests error $nW(n,h)$ in $n^2h$ rounds. Write $J=\log_2(2T)$ and define
\[
 \mathcal P(X)=\max_{n^2h\le X}nW(n,h)\qquad(X\ge1).
\]
We allow $n=1$. The upper bound below follows from the definition of $g$. For the lower bound, a game close to the supremum defining $g$ could be far too large for $X$. Appendix~\ref{sec:scale} splits such games using the same cell resets and weak records as the forecaster.

\begin{proposition}[Value at a prescribed size]\label{prop:scale}
For every $X\ge1$,
\begin{equation}\label{eq:profile}
 X^g/(\log_2(2X))^{1-g}\lesssim\mathcal P(X)\le X^g .
\end{equation}
\end{proposition}
To protect both signs we pair two copies of a game as in \sect{match}. Pairing squares the number of ranks and steps. Keeping only a segment of the matched pairs lets us fit the construction into $T$ rounds even when the original game has size $\sqrt{TJ}$.

\begin{proposition}[From ranks to outcomes]\label{prop:transfer}
For every positive integer $T$,
\begin{equation}\label{eq:transfer}
 \Vrev\gtrsim\mathcal P(\sqrt{TJ})^2/J .
\end{equation}
\end{proposition}

\begin{proof}[Proof of the lower bound in \thm{main}]
Taking $X=\sqrt{TJ}$ gives $\log_2(2X)\lesssim J$, so
\[
 \Vrev\gtrsim\frac{\mathcal P(X)^2}{J}
 \gtrsim\frac{(TJ)^g}{J\cdot J^{2(1-g)}}
 =\frac{T^g}{J^{3(1-g)}} .
\]
Since $\Vrev\le\Vadv$, the upper bound in \sect{implementation} now gives both limits in \thm{main}. Their common value is $g=\gm$.
\end{proof}

To prove \prop{transfer} we first construct the ranks and then turn each rank into a block of outcomes.

\subsection{Making both record probabilities large}\label{sec:matches}

Suppose we have about $K$ blocks of $T/K$ rounds each. A fluctuation of order $\sqrt{T/K}$ per block, surviving with probability at least $p_0$, suggests total error of order $p_0\sqrt{KT}$. This explains why we want $p_0\sqrt K$ large. To distinguish $N$ equally spaced means we will also need $T/K\ge N^2$.

Let $X$ now denote a random rank sequence of length $H=|X|$. A prefix $v$ of length $i$ denotes the event $\{H\ge i,\ X_{1:i}=v\}$. For either sign we ask for a lower bound on
\[
 \Prb(i\in I_\sigma(X)\mid H\ge i,\ X_{1:i}=v).
\]
The prefix need not determine $H$, as we will use a random segment from \lem{retain}.

\begin{lemma}[A bounded number of steps]\label{lem:word}
If $n^2h\le\sqrt{TJ}$, there is a random sequence $X$ on $N$ ranks with $1\le H=|X|\le K$, for positive integers $N,K$ with $KN^2\le T$. Both conditional record probabilities are at least $p_0$ at every prefix of positive probability, where $p_0>0$ and
\[
 \E H\gtrsim K,\qquad p_0\sqrt K\gtrsim \frac{W(n,h)^2}{h\sqrt J}.
\]
\end{lemma}

\begin{proof}
\step{Choose a threshold}
Raising the threshold improves the guarantee for either sign but leaves fewer steps to pair. Under a maximizing distribution in \eqref{eq:dual}, let $m(t)$ be the expected number of steps with $z=\sqrt{ab}\ge t$. Choose $\theta>0$ maximizing $t^2m(t)$ and put $m=m(\theta)$. There are only finitely many possible values of $z$. Integrating the number of steps above each threshold gives
\[
 W(n,h)=\int_0^1 m(t)\dd t\le
 \int_0^\infty\min\{h,\theta^2 m/t^2\}\dd t=2\theta\sqrt{hm}.
\]
Set $p_0=\theta^2/2$. Then $p_0\,m\ge W(n,h)^2/(8h)$ and $\theta\ge1/(2h)$ since $W\ge1$ and $m\le h$. If $m^2<J$, we already have $W(n,h)^2/(h\sqrt J)\le8p_0$. Take one step on one rank, with $K=N=1$. Both signs then survive with probability $1\ge p_0$.

Otherwise take $N=n^2$ and $K=\fl{m^2/J}\ge1$. Then $KN^2\le h^2n^4/J\le T$ and $p_0\sqrt K\ge p_0\,m/\sqrt{2J}$. It remains to obtain the two record probabilities and expected length of order $K$.

\step{Pair the steps}
In the reversed product $Z$ retain just the matched pairs with $z,z'\ge\theta$, in order, to form $Z'$. Each retained pair has both conditional record probabilities at least $p_0$ in $Z$. By \lem{matching} with $c=\ind_{\{z\ge\theta\}}$ and $\log(2h)\lesssim J$,
\begin{equation}\label{eq:matches}
 \E|Z'|=\E\sum_{\text{matched pairs}}cc'\gtrsim m^2/J\ge K .
\end{equation}

\step{Choose a segment}
Divide the retained pairs in $Z'$ into consecutive full segments of length $K$, followed by at most one shorter segment. Apply \lem{retain} to $Z$ with these retention decisions, giving each segment its path's mass before normalizing over all segments. Both record probabilities are at least $p_0$ at every prefix of positive probability of the resulting sequence $X$. By \eqref{eq:matches} its length $H$ is at most $K$ and satisfies
\[
 \E H\ge\frac{\E|Z'|}{1+\E|Z'|/K}\gtrsim K .\qedhere
\]
\end{proof}

\subsection{From ranks to blocks of Bernoulli trials}\label{sec:blocks}

Even knowing a block's mean, the forecaster faces bias on forecasts far from it and fluctuations on forecasts near it. The difficulty in adding up these errors is that a later visit to the same rank may undo an earlier error.

\begin{lemma}[Block construction]\label{lem:blocks}
Suppose a random sequence $X$ on $N$ ranks has length $1\le H=|X|\le K$ with $KN^2\le T$, and both conditional record probabilities are at least $p_0$ at every prefix of positive probability. There is an oblivious distribution of means, revealed one round at a time, for which every forecaster satisfies
\begin{equation}\label{eq:block}
 \E\err_T\ge\frac{\sqrt{\fl{T/K}}}{64}\,p_0\,\E H .
\end{equation}
\end{lemma}

\begin{proof}[Proof of \prop{transfer} given \lem{blocks}]
For any $n^2h\le\sqrt{TJ}$, apply \lem{blocks} to the sequence from \lem{word}. Since $\fl{T/K}\ge T/(2K)$ and $\E H\gtrsim K$,
\[
 \Vrev\gtrsim\sqrt T\,p_0\sqrt K
 \gtrsim\frac{\sqrt T\,W(n,h)^2}{h\sqrt J}
 \ge\frac{(nW(n,h))^2}{J},
\]
using $n^2h\le\sqrt{TJ}$. Maximizing gives \eqref{eq:transfer}.
\end{proof}

At the illustrative horizon $T=(n^2h)^2$ of \sect{adversaryoverview}, the middle bound in the display gives the sharper $\Vrev\gtrsim(nW(n,h))^2/\sqrt J$. The last inequality allows larger games, up to size $\sqrt{TJ}$, so we can use the prescribed-size estimate at every horizon.

\begin{proof}[Proof of \lem{blocks}]
Draw $X$ before play and append an independent rank, equally likely to be $0$ or $N+1$. Call the extended sequence $x$. Use $D=\fl{T/K}\ge N^2$ rounds for each of the first $H$ ranks and all remaining rounds (possibly none) for the last. Write $t_i=iD$ for $0\le i\le H$. The block means are
\[
 \bar\mu_i=\mu(x_i),\qquad
 \mu(r)=\frac38+\frac{r-1}{4N}\quad(1\le r\le N),\qquad
 \mu(0)=\frac14,\quad\mu(N+1)=\frac34 .
\]
Reveal the means one round at a time and draw the outcomes independently given $x$. Write $\E_x$ for expectation conditional on $x$. We will sum twice, first over records of each sign and then over all blocks.

\step{Sum over records}
For $i\le H$ call a forecast near if it lies in
$\mathcal N_i=[\bar\mu_i-\rho,\bar\mu_i+\rho)$, where $\rho=1/(8\sqrt D)$.
Distinct ranks have disjoint intervals since $2\rho\le1/(4N)$. Write $A_{i,+}$ for forecasts below $\mathcal N_i$, $A_{i,-}$ for those above it (including its right endpoint), and $B_{i,\sigma}=A_{i,\sigma}\cup \mathcal N_i$. Put
\[
 F_{t,\sigma}(A)=\E_x\sum_{p\in A}[\sigma R_t(p)]_+,\qquad
 c_{i,\sigma}=F_{t_i,\sigma}(B_{i,\sigma})-F_{t_{i-1},\sigma}(A_{i,\sigma}).
\]
During a round with mean $\mu$, $F_{t,\sigma}(A)$ cannot decrease if $\sigma(\mu-p)\ge0$ throughout $A$. Indeed, only $R(p)$ at $p=P_t$ changes, and Jensen gives
\[
 \E_x\big[[\sigma R_t(p)]_+\mid\text{past},P_t\big]
 \ge [\sigma R_{t-1}(p)+\sigma(\mu-p)]_+ .
\]
Applying this to $A_{i,\sigma}$ in block $i$ gives $c_{i,\sigma}\ge0$.

If $i\le H$ is a record of sign $\sigma$ in $x$, all later means lie on the same side of $\mathcal N_i$, above it for $+$ and below it for $-$. This includes the appended mean since $\rho\le1/8$. Thus $F_{t,\sigma}(B_{i,\sigma})$ cannot decrease after block $i$. For the next such record $j\le H$, disjointness gives $B_{i,\sigma}\subseteq A_{j,\sigma}$, so
\[
 F_{t_i,\sigma}(B_{i,\sigma})\le F_{t_{j-1},\sigma}(A_{j,\sigma}).
\]
The terms therefore telescope to at most $F_{T,\sigma}([0,1])$. Summing both signs gives
\[
 \E_x\err_T\ge\sum_{\sigma=\pm1}\sum_{\substack{i\le H\\i\in I_\sigma(x)}}c_{i,\sigma}.
\]
Although $c_{i,\sigma}$ was defined by conditioning on all of $x$, any two sequences with the same prefix $x_{1:i}$ induce the same law of play through $t_i$. The forecaster sees only the means so far, and the outcomes through $t_i$ are independent of future means given this prefix. Thus $c_{i,\sigma}$ depends only on $x_{1:i}$. Given this prefix, the probability of a record in the extended sequence is at least $p_0/2$, since the appended rank preserves each sign with probability $1/2$. By nonnegativity,
\begin{equation}\label{eq:charges}
 \E\err_T\ge \frac{p_0}{2}\,\E\sum_{i=1}^H(c_{i,+}+c_{i,-}).
\end{equation}

\step{Sum over all blocks}
For block $i$ write $\mu=\bar\mu_i$. Let $N_{\rm near},N_{\rm far}$ count forecasts inside and outside $\mathcal N_i$. The charges in \fig{charges} treat near and far forecasts differently. How can we recover both the bias on far rounds and the fluctuation on near rounds? Subtract the change in total error from twice the sum of the charges. For a far forecast this leaves a signed increment, whose drift we know. For a near forecast it adds the two endpoint magnitudes, which together control the net increment. The subtracted changes will telescope when we sum over all blocks. Specifically,
\begin{equation}\label{eq:distance}
 2(c_{i,+}+c_{i,-})-\E_x[\err_{t_i}-\err_{t_{i-1}}]
 \ge \rho\,\E_x N_{\rm far}+\E_x\left|\sum_{\rm near}(Y_t-P_t)\right|.
\end{equation}
Indeed, for far forecasts the identity $2[\sigma z]_+-|z|=\sigma z$ leaves the change in $\sigma R(p)$ on $A_{i,\sigma}$. Each such round contributes $|\mu-P_t|\ge\rho$ in conditional expectation. On $\mathcal N_i$ we get
\[
 \sum_{p\in \mathcal N_i}\big(|R_{t_i}(p)|+|R_{t_{i-1}}(p)|\big)
 \ge\left|\sum_{p\in \mathcal N_i}(R_{t_i}(p)-R_{t_{i-1}}(p))\right|
 =\left|\sum_{\rm near}(Y_t-P_t)\right|.
\]

\begin{figure}[!htb]
\centering
\begin{tikzpicture}[x=1cm]
\fill[blue!12] (0,0) rectangle (5.4,.63);
\fill[sea!13] (5.4,0) rectangle (8.6,.63);
\fill[gold!13] (8.6,0) rectangle (14,.63);
\node at (2.7,.32){change in $[R(p)]_+$};
\node at (7,.32){$|R_{t_i}(p)|$};
\node at (11.3,.32){change in $[-R(p)]_+$};
\foreach \i/\j in {5.4/{\mu-\rho},8.6/{\mu+\rho}}{
\draw[blue] (\i,-.08)--(\i,.75) node[below=22pt]{$\j$};}
\fill[blue] (5.4,.315) circle (2.4pt);
\draw[blue,fill=white,thick] (8.6,.315) circle (2.4pt);
\end{tikzpicture}
\caption{Contributions to $c_{i,+}+c_{i,-}$ before taking expectations. A change is measured from time $t_{i-1}$ to time $t_i$. In the middle interval $[\mu-\rho,\mu+\rho)$ only the error at time $t_i$ enters.}\label{fig:charges}
\end{figure}
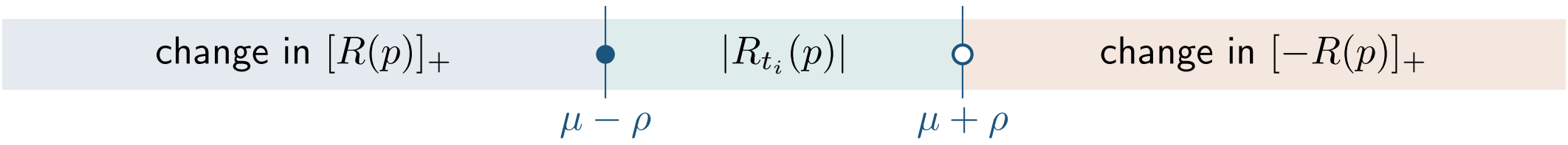

The forecaster chooses the near rounds adaptively. To bound their fluctuations, put $S=\sum_{\rm near}(Y_t-\mu)$, $v=\mu(1-\mu)\ge15/64$ and $f=\E_x N_{\rm near}/D$. Complete $S$ to a sum $\widehat S$ of $D$ terms by adding an independent centered Bernoulli draw of parameter $\mu$ for each far round. These extra draws never affect play. On each round, conditional on the past, earlier extra draws and the forecast, the term used has the same centered Bernoulli law. Thus $\widehat S+D\mu$ is binomial.

Given the actual play, $\widehat S$ has mean $S$ and variance $vN_{\rm far}$. Total variance and conditional Jensen give
\[
 \E_x S^2=Dv-v\E_x N_{\rm far}=fDv,\qquad
 \E_x S^4\le\E_x\widehat S^4=3(Dv)^2+Dv(1-6v)\le3(Dv)^2 .
\]
By H\"older, $(\E_x S^2)^3\le(\E_x|S|)^2\E_x S^4$. Hence
$\E_x|S|\ge f^{3/2}\sqrt{Dv/3}\ge f^2\sqrt D/4$.
Replacing $\mu$ by $P_t$ costs at most $\rho N_{\rm near}$. Thus the right side of \eqref{eq:distance} is at least
\[
 \rho D(1-2f)+\E_x|S|\ge \frac{\sqrt D}{8}\big((1-f)^2+f^2\big)\ge\frac{\sqrt D}{16}.
\]
Sum \eqref{eq:distance} over all $H$ blocks. The changes in total error telescope to $\E_x\err_{t_H}\ge0$. Thus $\sum_{i=1}^H(c_{i,+}+c_{i,-})\ge H\sqrt D/32$, and \eqref{eq:charges} gives \eqref{eq:block}.
\end{proof}

\subsection{A lower bound at fixed confidence}\label{sec:restart}

Could rare outcomes account for most of the expected error? For the maximum over prefixes, a restart argument rules this out. If a forecaster could usually keep the error small under every continuation law, restarting whenever the error grew too large would keep even the expectation small.

\begin{proof}[Proof of Corollary~\ref{cor:confidence}]
The construction gives a finitely supported distribution of means forcing $\E\err_T\ge \rlow$ for every informed forecaster, for a suitable absolute constant in \thm{main}. For each prefix of means of positive probability, including the empty one, consider a new experiment. Sample the remaining means conditional on that prefix and append copies of $1/2$ to reach length $T$.

Suppose that in every such experiment some strategy keeps $1+\max_{t\le T}\err_t\le b:=\tfrac12(1-\delta)\rlow$ with probability at least $1-\delta$. Then $b\ge1$. Start with the strategy for the empty prefix. In a segment starting after round $t_0$ use the error
\[
 \err_{(t_0,t]}=\sum_p|R_t(p)-R_{t_0}(p)|.
\]
End the segment at the first $t$ with $\err_{(t_0,t]}>b-1$ or at $T$. If $t<T$, use fresh randomness to start the strategy for the prefix of means through $t$. The appended rounds are never played.

Given the prefix of means through $t$, the event of restarting at $t$ and the past observations depend only on earlier outcomes and private randomness, which give no additional information about future means. Thus the conditional probability that another segment is needed is at most $\delta$. For the total number $N$ of segments, $\Prb(N\ge j)\le\delta^{j-1}$. Each segment ends with error at most $b$ since one round increases its error by at most one. The triangle inequality gives $\E\err_T\le b\E N\le b/(1-\delta)=\rlow/2$, a contradiction.
\end{proof}

\section{An entropy formula and the upper bound on the exponent}\label{sec:explicit}

By \thm{characterization} and Corollary~\ref{cor:transfer}, $\gm=g=\Gamma(W)=\Gamma(\Wpre)$. In \sect{selection} we could assign a weight to each history, subject to a budget in expectation under each of two laws. Here the weight will be the probability of selecting a particular prefix of an observed sequence. Since we select at most one prefix, the budget will hold on every sequence.

For the prefix game, the proof of \lem{duality} used a law $\lambda$ on prefixes and numbers $r_\sigma$ summing to at most one on each record list of sign $\sigma$. We now give them a probabilistic meaning. Draw a hidden prefix from $\lambda$. How much uncertainty about it can remain if we see an extension and know that the prefix ends at a record?

\subsection{How much can an extension conceal?}\label{sec:select}

Draw a hidden prefix $V$ from a finitely supported law $\lambda$ on nonempty sequences in $[n]$. The \emph{observed extension} $Y$ may be any sequence extending $V$, including $V$ itself. In the ordinary case the observer knows only that $V$ is a prefix of $Y$, written $V\preceq_0Y$. In the other two cases the observer also knows that $V$ is a record prefix of a specified sign, written $V\preceq_\sigma Y$ as in \sect{game}.

For $j\in\{0,+,-\}$ put
\[
 H_j(\lambda)=\sup_{Y:\,V\preceq_jY\ \mathrm{a.s.}} H(V\mid Y),
 \qquad \overline H(\lambda)=\tfrac12\big(H_+(\lambda)+H_-(\lambda)\big).
\]
The supremum is over joint laws with $V\sim\lambda$, separately for each $j$. A prefix of $Y$ is specified by its length. A record prefix of a given sign is specified by its last rank. Hence if $|V|\le h$,
\[
 H_0\le H(|V|)\le\log h,\qquad H_+,H_-\le\min\{H_0,\log n\}.
\]
For example, if $V$ is uniform on the prefixes of $(1,2,\ldots,n)$, always showing that full sequence gives $H_0=H_+=\log n$. No two of these prefixes can be negative records of the same extension, so $H_-=0$. For $n=2$ this gives $\overline H=\log\sqrt2$, the logarithm of the prefix value in Example~\ref{ex:tworanks}.

\begin{theorem}[Entropy characterization]\label{thm:entropy}
For $n,h\ge1$, the maximum of $\overline H(\lambda)$ over laws $\lambda$ on prefixes of length at most $h$ equals $\log\Wpre(n,h)$. Moreover,
\begin{equation}\label{eq:entropy}
 \boxed{\displaystyle
 \gm=\sup_{n\ge2,\,\lambda} \mathcal R_n(\lambda),\qquad
 \mathcal R_n(\lambda)=\frac{\log n+\overline H(\lambda)}{2\log n+H_0(\lambda)} .}
\end{equation}
Here $\lambda$ ranges over all finitely supported laws as above.
\end{theorem}

To compare the two entropies, consider $\overline H-\theta H_0$ for any $\theta\ge0$. We will calculate its maximum using the same sum of record probabilities as in \lem{budget}. The argument in \sect{boundoverview} already bounds the entropy ratio by Jensen's inequality. Here we also need to know when equality holds in the optimization. That information will let us reduce the upper bound to an inequality on leaves in \sect{leaves}.

\paragraph{The prefix scan.}
Fix $j$. On input $Y$ list the prefixes $v\preceq_jY$ of positive $\lambda$-mass, ordered from shortest to longest. If $v$ is on the list, the list through $v$ is exactly the list for $v$ itself, by the prefix property in \sect{game}. Write $u\prec_jv$ for $u\preceq_jv$ with $u\ne v$, and put
\[
 m_j(u)=\sum_{v:\,u\prec_jv}\lambda(v),\qquad d_j(u)=\lambda(u)+m_j(u).
\]
In the notation of \sect{boundoverview}, the mass at $u$ is $c=\lambda(u)$, the mass of its proper extensions of type $j$ is $d=m_j(u)$, and their sum is $c+d=d_j(u)$.

The \emph{prefix scan of type $j$} visits the list in order. Upon reaching $u$ it stops with probability $\lambda(u)/d_j(u)$ and continues with probability $m_j(u)/d_j(u)$. The stopping probability is the chance that $V\sim\lambda$ equals $u$ given $u\preceq_jV$. The chance of selecting a listed $v$ is
\begin{equation}\label{eq:select}
 r_j(v)=\frac{\lambda(v)}{d_j(v)}
       \prod_{\substack{u\prec_jv\\\lambda(u)>0}}\frac{m_j(u)}{d_j(u)} .
\end{equation}
Set $r_j(v)=0$ off the support. If the list ends before the scan stops, it returns no prefix. Thus the selection probabilities sum to at most one on every list.

How should we choose the law of the observed extension $Y$ so that the scan returns a prefix with law $\lambda$? Write $Q_j(v)=\Prb(v\preceq_jY)$. For $j=0$ this is the probability that $Y$ starts with $v$. For $j=\sigma$ we also require the last step of $v$ to be a record of sign $\sigma$ in $Y$. For $\lambda(v)>0$ these are exactly the probabilities that $v$ appears on the respective lists. Whenever it appears, the scan selects it with probability $r_j(v)$. We therefore need $Q_j(v)r_j(v)=\lambda(v)$ on the support. The next lemma meets all these requirements at once and shows that this choice leaves the greatest possible uncertainty about the hidden prefix.

\begin{lemma}[Selecting a prefix]\label{lem:select}
Let $s$ range over nonnegative functions on the support of $\lambda$ that sum to at most one on each list of type $j$. In the maximum on the left, $Y$ may have any law on nonempty finite sequences in $[n]$, without a prescribed coupling to $V$. Then
\begin{equation}\label{eq:selectmax}
 \max_Y\E_\lambda\log\frac{Q_j(V)}{\lambda(V)}
 =H_j(\lambda)=\min_s\E_\lambda\log\frac1{s(V)} .
\end{equation}
Both optima are attained together by $s=r_j$ and a law on displayed leaves of type $j$, with $Q_j(v)r_j(v)=\lambda(v)$ on the support. The minimizing $s$ is unique on that support. A \emph{leaf of type $j$} is a prefix $v$ with $\lambda(v)>0$ and $m_j(v)=0$. We set $\log0=-\infty$ and omit zero masses in expectations.
\end{lemma}
\begin{proof}
For an admissible coupling, the posterior probabilities $p_v=\Prb(V=v\mid Y)$ are supported on the displayed list. Jensen gives $\sum_{v:p_v>0}p_v\log(s(v)/p_v)\le0$. Thus $H_j\le\E_\lambda\log(1/s(V))$.

Averaging the list constraint under any law of $Y$ gives
\[
 \sum_{v:\lambda(v)>0}Q_j(v)s(v)
 =\E_Y\!\sum_{\substack{v\preceq_jY\\ \lambda(v)>0}}s(v)\le1.
\]
Thus Jensen's inequality gives
$\E_\lambda\log(Q_j(V)s(V)/\lambda(V))\le0$,
as required for the left side of \eqref{eq:selectmax}. The constraints on $s$ are convex, so strict convexity of $-\log$ gives uniqueness on the support.

For equality, arrange the support as a forest in order $j$, joining each prefix to its last proper predecessor if one exists. The subtree at $u$ has mass $d_j(u)$. Choose a root with probability $d_j(u)$ and at each nonleaf $u$ choose a child $v$ with probability $d_j(v)/m_j(u)$. The child subtrees partition the proper extensions. Show the leaf $Y$ reached and run the scan to select $V$. The scan stops by the leaf. Multiplying the branch and scan probabilities along the path to $v$ cancels all intermediate factors, giving $Q_j(v)r_j(v)=\lambda(v)$. Thus the hidden prefix has law $\lambda$ and its posterior on each displayed list is $r_j$. Both bounds are tight.
\end{proof}

The minimum in \eqref{eq:selectmax} is also a case of graph entropy \cite{CKLMS}. On the support of $\lambda$, join two prefixes by an edge if they can appear on the same list. The feasible $s(v)$ are precisely the probabilities of including $v$ in a random set containing no adjacent pair. Indeed, such a set meets each list at most once. Conversely, assign $v$ a half-open interval of length $s(v)$ starting at $\sum_{u\prec_jv}s(u)$. Intervals on any one list are disjoint in $[0,1)$. Draw one point uniformly in $[0,1)$ and keep every prefix whose interval contains it.

\paragraph{One law for both record scans.}
Return to the game in \eqref{eq:factored}. Fix $n,h$ and let the factor $c(v)$ be any nonnegative function on prefixes of length at most $h$, positive somewhere. We can read its value $B(c)$ in two ways. For a lower bound we seek a law that hides the prefix on average. The equality case of this maximization will tell us which prefixes to consider in \sect{leaves}. For an upper bound we seek a law that lets us find \emph{every} prefix with sufficiently high probability, taking its factor $c(v)$ into account. Such a law yields a weight rule that works on every input. Both record scans use the same hidden-prefix law $\lambda$, though their displayed-leaf laws may differ. Writing $\lambda>0$ for full support, we have
\begin{equation}\label{eq:posteriorweights}
 \boxed{\displaystyle
 \max_\lambda\left(\overline H+\E_\lambda\log c(V)\right)
 =\log B(c)
 =\inf_{\lambda>0}\max_v\log\frac{c(v)}{\sqrt{r_+(v)r_-(v)}}.}
\end{equation}

For the first equality, \lem{select} writes the left side as the joint maximum over $\lambda$ and the two input laws of
\begin{equation}\label{eq:logsum}
 \sum_{v:\lambda(v)>0}\lambda(v)\log\frac{b_v}{\lambda(v)}
 \le\log\sum_v b_v,\qquad b_v=c(v)\sqrt{Q_+(v)Q_-(v)} .
\end{equation}
This is Jensen's inequality, tight for positive sum exactly at $\lambda=b/\sum_v b_v$. Thus \eqref{eq:factored} gives the result. For \emph{any} maximizing $\lambda$, use the leaf laws from \lem{select}. Equality forces $b_v/\lambda(v)=B(c)$ throughout the support.

For the second equality, a full-support law gives the rule $w(v)=\sqrt{r_+(v)/r_-(v)}$ as in \lem{duality}, so the right side bounds $\log B(c)$ from above. Conversely, for $c>0$ use \eqref{eq:uniformratio}. The numbers $r_\sigma$ there satisfy the list constraints and $Q_\sigma r_\sigma=\lambda$, so they attain equality in \eqref{eq:selectmax}. By uniqueness they are exactly the two scan probabilities. Thus $c(v)/\sqrt{r_+(v)r_-(v)}\le B(c)+\varepsilon$ everywhere. Let $\varepsilon\downarrow0$. If $c$ has zeros, replace it by $c+\varepsilon$. This only increases the right side of \eqref{eq:posteriorweights}, and \eqref{eq:factored} gives $B(c+\varepsilon)\le B(c)+\varepsilon B(1)\le B(c)+\varepsilon n$.

In particular, for $c=1$ a suitable full-support law gives a rule arbitrarily close to minimax in the prefix game. This law need not maximize $\overline H$.

\begin{proof}[Proof of \thm{entropy}]
Taking $c=1$ in \eqref{eq:posteriorweights} gives the finite identity. Since $H_0\le\log h$, it follows that $\sup\mathcal R_n(\lambda)\ge\Gamma(\Wpre)=\gm$.

Now let $s$ range over nonnegative functions on all nonempty prefixes of length at most $h$, with sum at most one on each ordinary prefix list of length at most $h$, including prefixes of zero $\lambda$-mass. This feasible set does not depend on $\lambda$. Any feasible function on the filtered lists extends by zero to the full lists, and restriction to the support gives the converse. Thus \lem{select} gives $-H_0=\max_s\E_\lambda\log s(V)$, attained by $r_0$ extended by zero. We may therefore maximize jointly over $\lambda$ and $s$. Using $c=s^\theta$ in \eqref{eq:posteriorweights} gives, for every $\theta\ge0$ with $s^0=1$,
\begin{equation}\label{eq:entropydual}
 \boxed{\displaystyle
 \max_\lambda(\overline H-\theta H_0)
 =\log\max_s B(s^\theta)
 =\log\max_{Q_+,Q_-,s}\sum_v\sqrt{Q_+(v)Q_-(v)}\,s(v)^\theta .}
\end{equation}
The right side attains its maximum by compactness. For any maximizing hidden-prefix law, $s=r_0$ is optimal and the equality condition in \eqref{eq:logsum} gives, on its support,
\begin{equation}\label{eq:equal}
 \frac{r_0(v)^\theta}{\sqrt{r_+(v)r_-(v)}}=\exp(\overline H-\theta H_0).
\end{equation}

At $\theta=\gm$, the ordinary list constraint implies both expectation bounds of \lem{budget}. Since $\Wpre(n,h)\le n^{2\gm-1}h^\gm$, that lemma gives $\overline H-\gm H_0\le(2\gm-1)\log n$, proving the reverse inequality.

The same argument converts any uniform bound $\Wpre(n,h)\le Cn^a h^\theta$ into $\overline H\le a\log n+\theta H_0$ (at $\theta=0$ take $s\equiv 1/h$). It allows extra labels on the ranks, since \lem{budget} permits arbitrary histories. Extensions must preserve labels in the prefix, but records compare ranks alone. Conversely the entropy bound implies $\Wpre(n,h)\le n^a h^\theta$ by the finite identity.
\end{proof}

\paragraph{From a generator to an explicit hidden-prefix law.}
Suppose the moment bound of Corollary~\ref{cor:moments} fails for $\gamma$. The construction there and \eqref{eq:selection} give record probabilities on $n^k$ ranks at some length bound $K$ with
$\sum_v\sqrt{Q^Y_+(v)Q^Y_-(v)}>n^{k(2\gamma-1)}K^\gamma$ for large $k$. In the proof of \eqref{eq:entropydual} take $s=1/K$ and normalize these geometric means to get $\lambda$. Then $\overline H-\gamma H_0>(2\gamma-1)\log(n^k)$, as claimed in the introduction.

\subsection{An inequality for the leaves}\label{sec:leaves}

We show that the two record lists cannot both conceal the hidden prefix too well relative to the ordinary list. Fix $\beta=77/100$. Our goal is
\begin{equation}\label{eq:entropybound}
 2\beta\overline H\le H_0+\tfrac14\log n.
\end{equation}
A \emph{prefix leaf} $v$ (a leaf of type $0$) has positive mass and no proper extension of positive mass. At such a leaf the decision to stop there is automatic on all three lists. Write $\mathcal D$ for these leaves. For any hidden-prefix law $\lambda$, put $p_\lambda(v)=r_+(v)r_-(v)$ using \eqref{eq:select}. This is the probability that independent positive and negative scans on input $v$ both select $v$. At a prefix leaf it is enough for both scans to reach the leaf.

\begin{lemma}[Rank inequality]\label{lem:rank}
For every finitely supported law $\lambda$ on nonempty rank sequences in $[n]$,
\begin{equation}\label{rankproof}
 \sum_{v\in\mathcal D}\lambda(v)\,p_\lambda(v)^{-\beta}\le n^{1/4}.
\end{equation}
\end{lemma}

Why do leaves suffice? At a maximizing hidden-prefix law, \eqref{eq:equal} lets us evaluate the entropy difference at \emph{any} prefix in its support. We average over the prefix leaves because their probabilities cancel the ordinary selection factor.

\begin{proof}[Proof of the upper bound in \thm{explicit} given \lem{rank}]
Fix $n,h$ and choose $\lambda$ maximizing $2\beta\overline H-H_0$ over laws on prefixes of length at most $h$. Equivalently, it maximizes the left side of \eqref{eq:entropydual} at $\theta=1/(2\beta)$. Raising \eqref{eq:equal} to the power $2\beta$ gives
\[
 \exp(2\beta\overline H-H_0)=r_0(v)\,p_\lambda(v)^{-\beta}
 \qquad(v\in\mathcal D).
\]
By \lem{select} the law of the leaf displayed for the ordinary scan assigns mass $\lambda(v)/r_0(v)$ to $v$. Averaging the identity under this law and using \lem{rank} gives
\[
 \exp(2\beta\overline H-H_0)
 =\sum_{v\in\mathcal D}\lambda(v)\,p_\lambda(v)^{-\beta}\le n^{1/4}.
\]
Since we bounded the maximum, \eqref{eq:entropybound} holds for every such law. By the finite identity in \thm{entropy} and $H_0\le\log h$, we obtain
\[
 \Wpre(n,h)\le \min\{n,\,n^{1/(8\beta)}h^{1/(2\beta)}\}.
\]
Since $1/\beta\ge1+1/(8\beta)$, applying \eqref{eq:interpolate} gives
$\gm\le2/(2+2\beta-1/4)=200/329$.
\end{proof}

\subsection{An interval for each rank sequence}\label{sec:cells}

Each decision to continue with probability $1/b$ contributes a factor $b^\beta$ to $p_\lambda(v)^{-\beta}$. To control the product, we enlarge an interval for each possible hidden prefix $v$. The weighted length of the interval we discard at a prefix pays for the increases at all its extensions.

In this proof sums involving lengths or intervals run over sequences of positive mass. Assign each such $v$ an interval $[0,M_v]$ and a \emph{rank subinterval} $J_v$ for its last rank. Here $M_v$ denotes a length, initially one. We will enlarge these intervals so that
\[
 M_v\ge n^{-1/4}p_\lambda(v)^{-\beta}\quad (v\in\mathcal D),
 \qquad \sum_{v\in\mathcal D}\lambda(v) M_v\le1 .
\]
Together these inequalities imply \eqref{rankproof}. For the first one, we will give $J_v$ initial volume $1/n$ and increase its volume by a factor of at least $b^{4\beta}$ per decision of probability $1/b$. The whole interval will have volume $M_v^4$, so taking fourth roots gives the desired bound.

We realize this fourth power by sampling four uniform points. To first order in the added length, all the new volume comes from samples with exactly one point in the added portion. Where should we sample between the extremes of the four points? As we will see in \sect{update}, using their full range gives too little growth at the midpoint even if we add all the new length on the favorable side. Restricting the draw to the middle three-sevenths clears this first obstacle.

\begin{figure}[!htb]
\centering
\begin{tikzpicture}[x=1cm,y=1cm]
\draw[thick,rulegray] (0,0)--(14,0);
\draw[ink] (0,-.095)--(0,.095) (14,-.095)--(14,.095);
\node[left,lab] at (0,0) {$0$};\node[right,lab] at (14,0) {$M$};
\draw[blue,thick] (1,0)--(11.5,0);
\draw[sea,line width=5pt] (4,0)--(8.5,0);
\foreach \p in {1,3.15,9.55,11.5}{\fill[blue] (\p,0) circle(2.55pt);}
\node[lab,above] at (1,.08) {minimum};
\node[lab,above] at (11.5,.08) {maximum};
\node[lab,above,text=sea] at (6.25,.08) {middle $3/7$ of the range};
\fill[gold] (6.9,0) circle(3pt);
\draw[gold] (6.9,-.07)--(6.9,-.28) node[below,lab,text=gold]{$Z_M$};
\draw[thin,dashed,blue] (5,-.36)--(5,.21) (8,-.36)--(8,.21);
\node[lab,below] at (5,-.23) {$A_1$};\node[lab,below] at (8,-.23) {$A_2$};
\end{tikzpicture}
\caption{Given the four points in blue, the probability that $Z_M\in[A_1,A_2]$ is the fraction of the green segment in $[A_1,A_2]$.}\label{fig:mark}
\end{figure}
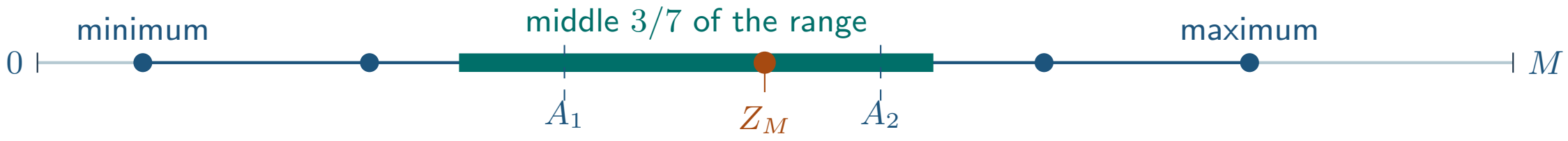

\begin{definition}[Four uniform points]\label{def:mark}
For $M>0$ draw four independent uniform points on $[0,M]$. Given their minimum and maximum, draw $Z_M$ uniformly from the middle three-sevenths of the interval between them (\fig{mark}). For a subinterval $J\subseteq[0,M]$ define
\[
 \vol_M(J)=M^4\Prb(Z_M\in J),\qquad
 L_M(A)=\vol_M([0,A])=M^4F(A/M),
\]
where $F$ is the distribution function of $Z_1$. We call $\vol_M(J)$ the volume of $J$ because it integrates over the four points with respect to ordinary volume, averaging over the final uniform draw. By symmetry an interval of length $A$ at either end has volume $L_M(A)$.
\end{definition}

The distribution function $F$ is continuous because the sampled range has positive length almost surely. It is strictly increasing because all four points can fall in any given open subinterval with positive probability. Use $F^{-1}(0)=0$ and $F^{-1}(1)=1$. For $v$ ending at rank $j$, start with
\[
 J_v=[F^{-1}((j-1)/n),F^{-1}(j/n)],\qquad \vol_1(J_v)=1/n.
\]
At any time write $D_+(v)=M_v-\max J_v$ and $D_-(v)=\min J_v$. These distances to the right and left ends satisfy $D_+(v)+D_-(v)=M_v-|J_v|\le M_v$.

Fix a sign $\sigma$ and a prefix $u$ at which the probability of continuing is $1/b>0$. Set $D=D_\sigma(u)$. Since $1/b=m_\sigma(u)/(\lambda(u)+m_\sigma(u))$, we have $m_\sigma(u)(b-1)=\lambda(u)$. Adding $(b-1)D$ to the length of each interval with $u\prec_\sigma v$ increases their total weighted length by exactly $\lambda(u)D$. How should we move the rank subintervals so that their volumes grow and they stay in order? In the next lemma the positions $A$ are endpoints of rank subintervals, measured from the right for $+$ and the left for $-$.

\begin{lemma}[Updating an endpoint]\label{lem:update}
Fix $D\ge0$, $b\ge1$ and write $\extlen=(b-1)D$. There is a single map $(M,A)\mapsto\widetilde A$ taking positions $0\le A\le\min(D,M)$ on any interval of length $M>0$ to positions on the enlarged interval of length $M+\extlen$, with the following properties.
\begin{enumerate}
\item $A\le \widetilde A\le A+\extlen$, so the distances to both ends are nondecreasing.
\item If $M\le M'$ and $A\le A'$ then $\widetilde A\le \widetilde A'$.
\item For two positions $A_1\le A_2$ at the same length $M$,
\begin{equation}\label{grow}
 L_{M+\extlen}(\widetilde A_2)-L_{M+\extlen}(\widetilde A_1)
 \ge b^{4\beta}\big[L_M(A_2)-L_M(A_1)\big].
\end{equation}
\end{enumerate}
\end{lemma}

\begin{proof}[Proof of \lem{rank} given \lem{update}]
Process the nonleaves $u$ of the support in ordinary prefix order from shortest to longest. Only proper record prefixes change $J_u$, so $J_u$ and $M_u$ are final when we reach $u$. For sign $\sigma$, update together the sequences $v$ of positive mass with $u\prec_\sigma v$. Skip an empty set. Otherwise set
\[
 D=D_\sigma(u),\qquad b=1+\lambda(u)/m_\sigma(u),\qquad \extlen=(b-1)D .
\]
Apply \lem{update} to the two endpoints of each $J_v$, measured from the right for $+$ and the left for $-$. By reflection the volume of an interval between two such distances is the difference of the corresponding $L_M$ values in either orientation. The probability of continuing past $u$ is $1/b$. Thus \eqref{grow} increases the volume of $J_v$ by a factor at least $b^{4\beta}$.

\step{Why both endpoints are within distance $D$}
For $u\prec_+v$ we claim that just before processing $u$,
\[
 M_v\le M_u,\qquad M_v-\min J_v\le M_u-\max J_u=D_+(u).
\]
This holds initially by the rank order of the quantile intervals. Compare the updates before $u$, inductively assuming they were valid.

Every earlier positive record prefix of $u$ is also a positive record prefix of $v$. An earlier negative record survives precisely when its rank exceeds every rank appended after $u$. The negative record ranks decrease in time, so only a final segment of their list is lost. No new earlier record can appear.

Before the first omission both intervals have equal lengths and undergo the same updates. Part 2 preserves their order from the end used in the update, and hence from either end because the lengths remain equal.

From the first omission onward, lengths may differ, but all common updates are positive. Each omitted update enlarges only the interval for $u$ and cannot decrease $D_+(u)$. At every common update, part 2 now applies from the right with $M_v\le M_u$. This proves the claim, and reflection proves the other case.

\step{Summing the lengths}
Track the sum of $\lambda(v)M_v$ over sequences still to be processed and the leaves $\mathcal D$. Processing $u$ removes $\lambda(u)M_u$. For each sign with extensions the increase in their total is exactly
\[
 m_\sigma(u)\extlen=\lambda(u)D_\sigma(u).
\]
Since $D_+(u)+D_-(u)\le M_u$, the sum never increases. It starts at one and ends with just the leaves.

For each such $v$, every proper record prefix of positive mass contributes one factor in \eqref{grow}. Prefixes of zero mass have continuation probability one. Starting at volume $1/n$ and multiplying over both signs gives
\begin{equation}\label{onecell}
 \frac{p_\lambda(v)^{-4\beta}}n\le\vol_{M_v}(J_v)\le M_v^4,\qquad
 \sum_{v\in\mathcal D}\lambda(v) M_v\le1 .
\end{equation}
Taking fourth roots in the first inequality and summing with weights $\lambda(v)$ proves \eqref{rankproof}.
\end{proof}
\subsection{How to enlarge the intervals}\label{sec:update}

We obtain the finite enlargement in \lem{update} by growing the interval at unit speed and following each endpoint continuously. Measure positions from the left, reflecting when necessary. Let $\theta(M,D,A)$ be the rate at which an endpoint's distance $A$ from the left end increases. Equivalently, it is the fraction of the added length that lies to the left of this endpoint. This fraction can differ from one endpoint to the next. The same fraction will have a probabilistic meaning in the next calculation.

\begin{lemma}[Two conditions for the update]\label{lem:local}
Suppose $\theta(M,D,A)\in[0,1]$ is locally Lipschitz for $M,D>0$ and $0\le A\le\min(D,M)$. The following two conditions imply \lem{update}. The first preserves order when lengths differ. The second controls growth on any subinterval by comparing derivatives at its two endpoints.
\begin{enumerate}
\item At fixed $A,D$, $\theta$ is nondecreasing in $M$.
\item At fixed $M,D$, the derivative
\[
 \left.\frac{\dd}{\dd t}\frac{L_{M+t}(A+t\theta)}{(D+t)^{4\beta}}\right|_{t=0^+}
\]
is nondecreasing in $A$.
\end{enumerate}
\end{lemma}
\begin{proof}
For $D=0$ leave the position unchanged. Otherwise set $\widetilde A=A(\extlen)$, where
\[
 A(0)=A,\qquad A'(t)=\theta(M+t,D+t,A(t)).
\]
The solution exists uniquely throughout $[0,\extlen]$. Indeed, one may clip the last argument to $[0,\min(M,D)+t]$ to define the equation everywhere. Since $0\le A'(t)\le1$, the solution stays in this interval and satisfies part 1.

For ordered initial data, let $d$ be the position for the smaller length minus that for the larger. Wherever $d>0$, the first condition followed by the Lipschitz bound gives $d^\prime\le C d$. Thus $e^{-Ct}d$ cannot increase from zero to a positive value. This proves part 2.

For two positions in the same interval, subtract their normalized volumes. By the chain rule and the second condition, the derivative of
\[
 \frac{L_{M+t}(A_2(t))-L_{M+t}(A_1(t))}{(D+t)^{4\beta}}
\]
is nonnegative. Here $F$ is continuously differentiable by the formulas in \sect{draw}. Since $D+\extlen=bD$, this proves \eqref{grow}.
\end{proof}

\paragraph{Why only one new point matters.}
For the derivative at one position $A$, extend $[0,M]$ to $[-\theta t,M+(1-\theta)t]$ and keep $A$ fixed. The new distance is $A+\theta t$. In the volume integral the contribution of the old cube is unchanged, since the sampling rule depends only on the four points. Tuples with exactly one point outside $[0,M]$ have volume $4M^3t$, and those with at least two have volume $O(t^2)$. The exceptional point is on the left with probability $\theta$. As $t\downarrow0$ it approaches the corresponding endpoint.

This explains why we sample from only part of the range. At $A=D=M/2$ the volume to the left is $M^4/2$. Its derivative must be at least $4\beta M^3$ by the second condition applied at $0,A$, so at least a fraction $\beta$ of the new samples must put the sampled point at or below $A$. Sampling from the full range fails even with $\theta=1$. Writing $U_{(3)}$ for the maximum of three independent unit uniforms, that fraction would be
\[
 \E\min\{1,1/(2U_{(3)})\}=\frac18+\int_{1/2}^1\frac{3z^2}{2z}\,\dd z=\frac{11}{16}<\beta.
\]

\subsection{Choosing the endpoint probability}\label{sec:draw}

To choose $\theta$, compare the two ways the new point can arrive. Only samples for which the choice of endpoint changes whether the sampled point falls below $A$ give us any freedom to adjust the derivative.

Measure lengths in units of $M/7$. Then the whole interval is $[0,7]$, and a uniform fraction of the sampled range between $2/7$ and $5/7$ can be written as $U'/7$ with $U'$ uniform on $[2,5]$. Write
\[
 x=7A/M,\qquad r=7D/M,\qquad \eta=A/D=x/r,\qquad a=7\beta=5.39 .
\]
Here $0\le x\le7$, $x\le r$ and $0\le\eta\le1$. Only two ratios are independent, since $x=\eta r$. We seek a probability $\theta=K(x,\eta)/7$. The first condition in \lem{local} asks that $K$ be nonincreasing in $x$ for fixed $\eta$.

\paragraph{Two possible positions of the fourth point.}
Take $X_1,X_2,X_3$ independent uniform on $[0,1]$ and $U'$ independently uniform on $[2,5]$. Use the same points $7X_i$ and the same fraction $U'/7$ of the range whether we add the fourth point at $0$ or at $7$. The two results satisfy
\[
 Y_L=U'\max_i X_i\ \le\ U'\ \le\ U'+(7-U')\min_i X_i=Y_R .
\]
Thus the choice of endpoint affects the event of falling at or below $x$ precisely when $Y_L\le x<Y_R$. To simplify the coefficients, multiply probabilities by 50 and write
\[
 H(x)=50\Prb(Y_R\le x),\qquad 7f(x)=50\Prb(Y_L\le x<Y_R).
\]
On $\{Y_L\le x<Y_R\}$ we need the left endpoint, chosen with probability $\theta=K(x,\eta)/7$. If $Y_R\le x$, either endpoint works. The one-point calculation in \sect{update} therefore gives
\[
50\left.\frac{\dd}{\dd t} L_{M+t}(A+\theta t)\right|_{t=0^+}
 =4M^3\big(H(x)+K(x,\eta)f(x)\big).
\]
The limit follows by bounded convergence since $Y_L,Y_R$ have no atoms. Choosing $\theta=A/M$ keeps the relative position fixed. Comparing with $L_M(A)=M^4F(A/M)$ then gives
\[
 G(x):=50F(x/7)=H(x)+xf(x).
\]

To compute $H$, let $t$ be $\min_i X_i$. Its density is $3(1-t)^2$. Given $t$, $Y_R$ is uniform on $[2+5t,5+2t]$. By reflection $7f(x)=50-H(x)-H(7-x)$. Hence for $0\le u\le3$,
\[
 H(2+u)=50\int_0^{u/5}(u-5t)(1-t)\dd t=u^2(15-u)/3,\qquad f(2+u)=2+3u-u^2.
\]
For $0\le x\le2$ we have $H(x)=0$ and $\Prb(Y_L\le x\mid U')=(x/U')^3$, so $f(x)=f(2)(x/2)^3=x^3/4$. Reflect for $x\ge5$. These formulas give $G'=4f$. Thus $G,H$ are scaled distribution functions and $f$ is a scaled density.

We can now check the midpoint calculation in \sect{update}. With the new point on the left, reflection gives
\[
 \Prb(Y_L\le 7/2)=1-H(7/2)/50=\frac{319}{400}
 >\frac{77}{100}=\beta>\frac{11}{16}.
\]
Sampling from the middle three-sevenths thus meets the midpoint requirement that ruled out the full range. We still need a choice of endpoint probabilities that works for all positions and preserves order across lengths.

\paragraph{Choosing the probability for all subintervals at once.}
After multiplying the derivative in \lem{local} by $50D^{4\beta}r/(4M^3)>0$, its required monotonicity becomes
\begin{equation}\label{flow}
 r\big[H(x)+K(x,x/r)f(x)\big]-aG(x)
 \quad\text{is nondecreasing in $x$ at fixed $r$.}
\end{equation}
On $2\le x\le5$ first try $K=a\eta$. This multiplies the proportional choice $K=x$ by $a/r$. For $r\ge a$ this works, since \eqref{flow} becomes $(r-a)H$.

For $2\le r<a$ the coefficient of $H$ is negative. At fixed $r$, set the expression in \eqref{flow} equal to a constant $P(r)$ throughout $[2,\min(r,5)]$. Then the normalized derivatives at any two positions there agree, so the normalized volume between them has derivative zero. This satisfies \eqref{flow} on that interval for any choice of $P(r)$. Solving for $K$ gives
\begin{equation}\label{balance}
 K=a\eta+\frac{(a-r)H(x)+P(r)}{r f(x)} .
\end{equation}
At $x=r\in[2,5]$, the choice $K=7$ corresponds to
\[
 P_7(r)=(7-a)r f(r)-(a-r)H(r).
\]
Taking $P=P_7$ on $[2,5]$ would violate the first condition. For $\eta=1/2$, substitution gives $K<2.75$ at $r=4.5$ and $K>2.85$ at $r=5$.

The constant $P(r)$ does not affect differences at a fixed $r$. We can therefore use this freedom to preserve order between different lengths while keeping $K$ in $[0,7]$. We keep $P=P_7$ up to $c=4.44$ and let $P(r)/r$ decrease quadratically to zero. This makes both $P$ and $P^\prime$ vanish at $a$. Explicitly, set $\kappa_0=P_7(c)/(c(a-c)^2)$ and take
\[
 P(r)=
 \begin{cases}
 P_7(r)&2\le r\le c,\\
 \kappa_0 r(a-r)^2&c\le r\le a.
 \end{cases}
\]
Thus $P(r)/r$ on $[c,a]$ is $P_7(c)/c$ times the probability that two independent uniforms on $[c,a]$ both exceed $r$. The choice of $c$ makes the derivative of $P$ decrease at $c$, as used in \app{shape}.

Outside $[2,5]$ evaluate the middle formula at $x_0=2$ on the left and $x_0=5$ on the right, with the same $\eta>0$ and $r_0=x_0/\eta$. Set $K=0$ when $\eta=0$. These formulas agree at the boundaries of the pieces. They are locally Lipschitz, since the middle formula has $f\ge2$ and $r\ge2$, and $K=a\eta$ throughout a neighborhood of $\eta=0$. Appendix~\ref{sec:shape} verifies the order, the range $0\le K\le7$ and \eqref{flow} outside the middle interval. This proves \lem{update} by \lem{local} and completes the upper bound in \thm{explicit}.

\section{An explicit lower bound on the exponent}\label{sec:numerical}
By \thm{characterization}, $\gm=g=\Gamma(W)$. We apply the record-moment criterion of Corollary~\ref{cor:moments} at $\gamma=\gm$. It will force a moment of a conditional walk probability to decay at a rate determined by $\gm$. A lower bound on the same moment will rule out values of $\gm$ that are too small.

A record survives if the sequence moves to one side of its current rank and stays there long enough. We construct a process in which the time until a return is half the sum of the gaps between two walks, up to their first meeting or the end of the line. The first walk is already determined by the current state. Only the second is random given that state. Thus the conditional probability in Corollary~\ref{cor:moments} has a direct interpretation.

\subsection{Which walk estimate suffices?}\label{sec:target}

The two-step example and the unit weights in \sect{ideas} give $1/2<\gm\le2/3$. Set $\alpha=2\gm-1>0$ and $q=1/(1-\alpha)$. For two independent simple symmetric walks $U,V$ starting at zero, put
\begin{equation}\label{eq:walk}
 E_m=\{U_i<2+V_i\ (0\le i\le m),\quad U_m\le-2\sqrt m,\quad 2+V_m\ge2\sqrt m\}.
\end{equation}
Write $p_m(U)=\Prb(E_m\mid U)$ and $\|p_m\|_q=(\E p_m(U)^q)^{1/q}$. Mallein and Mi\l o\'s \cite{MM} study the decay of the conditional survival probability for almost every realization of the first walk, allowing a constraint on the final gap. Here we need the $q$th moment over the first walk, with separate endpoint conditions on the two walks as in \eqref{eq:walk}. An unusually low first walk can make success likely for many second walks. Since $q>1$, such first walks contribute disproportionately to $\E[p_m(U)^q]$.

\begin{lemma}[Ranks from walks]\label{lem:rankwalk}
For every $m\ge1$,
\begin{equation}\label{eq:required}
 \|p_m\|_q\lesssim m^{-(5-7\gm)/2}.
\end{equation}
\end{lemma}

We use $n=6m+1$ ranks and $h=\ceil{m^{3/2}}$ steps. Conditional on a rank in the middle third, the two sides give independent copies of the walk experiment. Thus \eqref{eq:moments} gives $h^{1/q}\|p_m\|_q^2\lesssim n^{2\alpha}$, which is \eqref{eq:required}. Section~\ref{sec:walkgenerator} proves this reduction.

To bound the same moment from below, we ask what it costs to make the walks stay apart. In Gaussian units, changing the mean to $u$ and variance to $v$ will cost
\[
 I(u,v)=\tfrac14\big(u^2+(1-v)^2/v\big)\qquad(u\in\mathbb R,\ v>0).
\]
Why will the gap contribute three terms to the cost? In the Gaussian limit we remove paths as soon as the walks meet. The normalized sum evolves freely, and the positive normalized gap can be represented by the length of a vector of three independent Gaussian coordinates, with a weight that telescopes (\sect{walkfit}). The exponential part of this weight contributes the $1$ below.

We can change the law of the four coordinates to favor a low first walk. Giving the normalized sum mean $\sqrt2 c$ and variance $w$, and each of the three gap coordinates variance $v$, costs $A$ in total. A test based on the first walk alone detects part of this change. The moment bound lets us subtract $\alpha B$ for the part we can detect.

\begin{lemma}[Ordered walks]\label{lem:ordered}
For $c\in\mathbb R$ and $w,v>0$ put $a=2\sqrt{v/\pi}$ and $v_x=(w+3v)/2-a^2$. Then \eqref{eq:required} implies
\begin{equation}\label{eq:walkcost}
 5-7\gm\le1+A-\alpha B,\qquad
 A=I(\sqrt2 c,w)+3I(0,v),\qquad B=I(c-a,v_x).
\end{equation}
\end{lemma}

\begin{proof}[Proof of the lower bound in \thm{explicit}]
Why reduce the variance $w$ of the sum? At $w=v=1$ we already have $v_x=2-4/\pi<1$. A small decrease in $w$ therefore raises $B$ to first order but raises $A$ only to second order. Take $c=-1/10$, $w=1-1/32$ and $v=1+1/32$. Then $v_x=1+v-a^2$. Since $\pi<22/7$, we have $a^2>21/16$, so $a>1.145$ and $0<v_x<23/32$. The $a^2$ terms cancel in $4B$, giving
\[
 \begin{aligned}
 4A&=\tfrac1{50}+\tfrac1{32}\big(\tfrac1{31}+\tfrac1{11}\big)<0.02385,\\
 4B&=\tfrac1{32}+\tfrac1{100}+\tfrac a5+\tfrac1{v_x}
 >\tfrac1{32}+\tfrac1{100}+\tfrac{1.145}5+\tfrac{32}{23}>1.6615 .
 \end{aligned}
\]
Thus $4(5-7\gm)<4.02385-1.6615(2\gm-1)$, or $\gm>14.31465/24.677>0.58008$.
\end{proof}

\subsection{A random sequence of ranks}\label{sec:walkgenerator}

To prove \lem{rankwalk} we need to understand the state at a typical step and the time until a return. Edge signs describe both. Their distribution is simple at every step, and their changes determine the differences between neighboring visit counts.

Put a sign $\epsilon_k$ on the edge between ranks $k$ and $k+1$. The process stands at a rank $j$ with $\epsilon_{j-1}=-1$ and $\epsilon_j=1$, using fixed signs $\epsilon_0=-1$ and $\epsilon_n=1$ at the boundaries. It flips the adjacent interior signs and moves to the next rank with this same pair of signs in a randomly chosen direction. For related self-repelling walks on the integers, see Tóth and Werner \cite[Section~11]{TW} and Dumaz \cite[Section~2]{Dumaz}. We analyze the finite process directly.

\begin{algorithm}[H]
\caption{Generating ranks for the lower bound}\label{alg:ranks}
\small
\spec{Input}{Number of ranks $n\ge2$ and number of steps $h\ge1$.}
\spec{State}{Current rank $j$ and signs $\epsilon_0,\ldots,\epsilon_n$.}
\spec{Output}{Ranks $X_1,\ldots,X_h$. The signs are internal to the generator.}
\begin{pseudocode}
\item Draw $j$ uniformly from $[n]$.
\item Set $\epsilon_0=\epsilon_{j-1}=-1$ and $\epsilon_j=\epsilon_n=1$.
\item Draw all remaining signs independently and uniformly from $\{-1,1\}$.
\item \textbf{for} $i=1,\ldots,h$ \textbf{do}
    \substep Output $X_i\gets j$. \hfill\textit{$\mathcal H_i$ includes the current state.}
    \substep If $i=h$, \textbf{stop}.
    \substep Flip $\epsilon_k$ for $k\in\{j-1,j\}\cap[n-1]$.\lnum{flip}
    \substep Choose uniformly among directions available at $j$ using fresh randomness.\lnum{direction}
    \substep \textbf{if} the choice is right \textbf{then}
       \substep[2] $j\gets\min\{k>j:\epsilon_k=1\}$ \hfill\textit{Right is available for $j<n$.}
    \substep \textbf{else}
       \substep[2] $j\gets\max\{k<j:\epsilon_{k-1}=-1\}$ \hfill\textit{Left is available for $j>1$.}
\end{pseudocode}
\end{algorithm}

For the proof, continue the process indefinitely after the $h$ outputs used in the game. A rightward move is available exactly when $j<n$ and a leftward move exactly when $j>1$. Each move $j\to j'$ ends in a valid state by the search rule and the fixed boundary signs. After the update every edge crossed has sign $-1$ for a rightward move and $+1$ for a leftward move.

To start the return-time analysis at any output, we check that a single move preserves the initial distribution.

\begin{lemma}[Stationarity]\label{lem:stationary}
At every output the state has the initialization law. In particular, $X_i$ is uniform and conditional on $X_i=j$ the signs on all interior edges except $j-1,j$ are independent and fair.
\end{lemma}
\begin{proof}
With $d(j)$ available directions, a particular valid state at $j$ has initial probability $2^{d(j)-(n-1)}/n$. Since $2^d/d=2$ for $d=1,2$, each state together with a specified available direction has the same probability.

Each state at $j$ has one incoming move from each available side. Indeed, if $j>1$, the predecessor to the left must be
\[
 k=1+\max\big(\{b<j:\epsilon_b=1\}\cup\{0\}\big).
\]
All edges from $k$ through $j-1$ now have sign $-1$, while edge $k-1$ has sign $+1$ if $k>1$. Undoing line~\algline{flip} at $k$ gives a valid predecessor that moves right to $j$. Reflection gives the other incoming move when $j<n$. Incoming and outgoing probabilities therefore agree.
\end{proof}

\paragraph{Counting visits before a return.}
For a positive record we care only how many outputs lie to the right before the first return. We can count them rank by rank. Suppose $X_i=j<n$ and the next move is right. Let $L_d$ count outputs of rank $j+1+d$ after this move and before the first return to $[j]$, for $0\le d<n-j$. Thus $d$ indexes ranks, starting with $d=0$ at $j+1$, while $i$ indexes outputs in time.

\begin{lemma}[Visit counts]\label{lem:counts}
Given $\mathcal H_i$ and a right move, the process returns to $[j]$ in finite time. Put
\[
 U_0=0,\qquad U_d=\sum_{b=1}^d\epsilon_{j+b}\quad(1\le d<n-j),
\]
using the signs at output $i$. Draw an independent simple symmetric walk $V$ from zero. Then $(L_d)_{0\le d<n-j}$ has the law of
\[
 \frac{2+V_d-U_d}{2}
 \quad\text{until the first zero, and zero thereafter.}
\]
For a left move reflect $j$ to $n+1-j$ and $\epsilon_k$ to $-\epsilon_{n-k}$.
\end{lemma}

\begin{proof}
We first count the signed changes of each edge, which give an exact relation between neighboring visit counts. We then identify the sign left on return with the direction chosen at the last visit to a rank. To show that this choice is fair, we will determine the number of visits to that rank before revealing any of its random choices.
\step{One crossing}
Just after any rightward crossing of edge $k$, write $\epsilon_b^0$ for the signs then in force. Count subsequent outputs of rank $r$ by $N_r$ up through the output causing the first crossing back. After each update, for every $k\le b<n$,
\[
 \epsilon_b-\epsilon_b^0=2(N_{b+1}-N_b).
\]
Only outputs at $b+1$ and $b$ flip that sign, changing it by $+2$ and $-2$, respectively. While counting, $N_k=0$, so $N_{k+d}\le d$. The return must occur within $\sum_{d=1}^{n-k}d$ outputs. At the crossing back the sign on edge $k$ has changed from $-1$ to $+1$, so $N_{k+1}=1$.

\step{Successive counts}
Taking $k=j$ gives $L_0=1$. If $L_d=0$ then no larger rank was visited, since a rightward crossing of edge $j+d$ would have forced a visit to $j+d+1$ before return. For $k=j+1+d<n$ with $L_d>0$, let $\epsilon_k$ be the sign at output $i$ and $\epsilon'_k$ its value on return to $[j]$. The departure from $j$ leaves edge $k$ unchanged. The identity above gives
\[
 L_{d+1}=L_d+(\epsilon'_k-\epsilon_k)/2 .
\]

The update after the last visit to $k$ sets the sign of edge $k$ to $-1$. A left move leaves the process below $k$. A right move forces exactly one more output at $k+1$ before crossing back, setting the sign to $+1$. That crossing must land strictly below $k$, since we took the last visit to $k$. Once below $k$ the process cannot revisit $k$ or go farther right before returning to $[j]$, since crossing $k-1$ to the right would force another output at $k$. Thus $\epsilon'_k$ is precisely the direction chosen at the last visit to $k$, with right coded as $+1$.

\step{Why the last choice is fair}
Give each interior rank $k>j$ its own independent list of fair signs $\zeta_{k,1},\zeta_{k,2},\ldots$ for the choices on line~\algline{direction} after departure. We have just proved $\epsilon'_k=\zeta_{k,L_d}$ when $L_d>0$. Starting from $L_0=1$, the recurrence shows inductively that $L_d$ depends only on the initial state and lists at ranks strictly below $k=j+1+d$. Reveal the lists in increasing order of rank. The index $L_d$ is then known before revealing the list at $k$. Each positive count thus supplies a fresh fair sign. Summing the recurrence gives the claimed law. If a count reaches zero, complete $V$ with fresh independent signs.
\end{proof}

\begin{proof}[Proof of \lem{rankwalk}]
Condition on $X_i=j$ with $2m+1\le j\le4m+1$. Given the full history $\mathcal H_i$ and a right move, let $s_R$ be the chance of at least $h$ outputs to the right before returning to $[j]$. Define $s_L$ by reflection. Only $h-i$ more outputs are needed for a record, so $\widetilde a_i\ge s_R/2$ and $\widetilde b_i\ge s_L/2$. By Lemmas~\ref{lem:stationary} and~\ref{lem:counts}, $s_R,s_L$ are functions of disjoint sets of independent fair signs given $j$.

On the right there is room for $2m$ counts. On $E_m$ the half-gap at $m$ is at least $2\sqrt m$. Here we condition only on $X_i=j$ and the two walks through step $m$, leaving the later initial edge signs random. The subsequent increments of the half-gap are then independent with mean zero and variance $1/2$. By Kolmogorov's maximal inequality, the chance of a deviation of at least $\sqrt m$ in the next $m-1$ steps is at most $(m-1)/(2m)$. Otherwise all $m$ counts from index $m$ exceed $\sqrt m$, giving at least $h$ visits. Hence
\[
 \E[s_R\mid X_i=j,U_{0:m}]\ge p_m(U)/2,\qquad
 \E[s_R^q\mid X_i=j]\ge 2^{-q}\|p_m\|_q^q
\]
by Jensen. The same holds on the left. Since the middle ranks have probability at least $1/3$, independence and \eqref{eq:moments} give
\[
 n^{2\alpha}\ge\left(\E\sum_i(\widetilde a_i\widetilde b_i)^q\right)^{1/q}
 \ge (h/3)^{1/q}\|p_m\|_q^2/16 .
\]
This proves \eqref{eq:required} since $\alpha-3/(4q)=(7\gm-5)/2$.
\end{proof}

\subsection{The cost of keeping the walks apart}\label{sec:gaussian}

The same H\"older inequality as in \sect{selection} lets us favor first walks that leave more room for the second. For any nonnegative function $L$ of the first walk,
\begin{equation}\label{eq:cost}
 \E[\ind_{E_m}L^\alpha]=\E[p_m L^\alpha]\le\|p_m\|_q(\E L)^\alpha.
\end{equation}
We will use a likelihood ratio, for which $\E L=1$.

\paragraph{One experiment in Gaussian units.}
Observe positions at times increasing by a factor $e^{2s}$, for $s>0$, dividing by the square root of the current time. The limiting transition is Gaussian with mean $\rho x$ and variance $\omega^2$, where $\rho=e^{-s}$ and $\omega^2=1-\rho^2$. Write $P(x,x')$ for its density. Start the two positions at $(-2,2)$ and run $N\ge3$ transitions. To exclude meetings between observations, the reflection principle gives the following density on ordered pairs (\lem{repeat} below justifies the passage from walks to this density).
\[
 P_{<}((x,y),(x',y'))=P(x,x')P(y,y')-P(x,y')P(y,x')
 \qquad(x<y,\ x'<y').
\]
Here $P_{<}\ge0$ since the ratio of the second product to the first is $e^{-\rho(y-x)(y'-x')/\omega^2}$. Write $\E_{<}$ for integration against these $N$ transitions and $\E_P$ for expectation under the unrestricted first chain. Test the intermediate observations $X=(x_1,\ldots,x_{N-1})$ and require the pair to finish in $R_*=\{(x,y):x\le-2,\ y\ge2\}$ so we can repeat the experiment.

\begin{lemma}[Repeating the walk experiment]\label{lem:repeat}
Under \eqref{eq:required}, every nonnegative continuous $L=L(X)$ satisfies
\begin{equation}\label{eq:repeat}
 \E_{<}\big[\ind_{\{(x_N,y_N)\in R_*\}}L^\alpha\big]
 \le e^{-(5-7\gm)sN}(\E_P L)^\alpha .
\end{equation}
\end{lemma}
\begin{proof}
Take $L$ bounded first. For large $\ell$, put $t_i=\fl{\ell e^{2si}}$ for $0\le i\le N$. Start independent simple walks at time $t_0$ at $\pm\ceil{2\sqrt{t_0}}$, the first on the left. Require strict order at every integer time and a final pair in $R_*$ after scaling. Evaluate $L$ on the intermediate first positions divided by $\sqrt{t_i}$ at their respective times. Put
\[
 a_\ell=\E[\ind_{\{\mathrm{success}\}}L^\alpha],\qquad b_\ell=\E L.
\]

\step{Independent repetitions}
Take an integer $\ell_0\ge4$ and set $\ell_j=\ell_0 e^{2sNj}$. Require $U$ to move left and $2+V$ right for the first $\ell_0$ steps. On each subsequent interval $[\fl{\ell_j},\fl{\ell_{j+1}}]$, start an auxiliary pair at $\pm\ceil{2\sqrt{\fl{\ell_j}}}$, the first on the left. Use the actual walks' respective increments and evaluate $L$ on the auxiliary first walk. After earlier successes, the actual first walk starts at least as far left and the actual second walk at least as far right, since their positions are integers. These offsets persist throughout the interval, so success for the auxiliary pair guarantees strict separation and the endpoint bounds for the actual walks. Thus $k$ successes imply $E_{\fl{\ell_k}}$.

The product of the $k$ tests depends on $U$ alone, so we can apply \eqref{eq:cost}. Experiments on different intervals are independent because they use disjoint sets of increments. Hence
\[
 4^{-\ell_0}\prod_{j=0}^{k-1}a_{\ell_j}
 \le\|p_{\fl{\ell_k}}\|_q\prod_{j=0}^{k-1}b_{\ell_j}^{\alpha}
 \lesssim \ell_k^{-(5-7\gm)/2}\prod_{j=0}^{k-1}b_{\ell_j}^{\alpha}.
\]

\step{Passing to Gaussian observations}
The central limit theorem on the $N$ disjoint intervals gives $b_\ell\to\E_P L$. For $a_\ell$, the probability of reaching ordered endpoints without meeting is the unrestricted probability minus that of reaching the exchanged endpoints. Both walks have the same parity, so one can swap tails at the first meeting. Expanding over the $N$ intervals gives finitely many unrestricted experiments with coordinate swaps at specified times. Each has the Gaussian limit since the order and terminal constraints have boundaries of probability zero. Recombining the differences gives $P_{<}$ at every step, so $a_\ell$ tends to the left side of \eqref{eq:repeat}.

If this limit is positive, choose $\ell_0$ large enough that every factor is positive and take $k$th roots. The geometric means converge to the respective limits and $\ell_k^{1/k}\to e^{2sN}$. This proves \eqref{eq:repeat}, trivially also for zero limit. Truncation and monotone convergence remove the boundedness assumption.
\end{proof}

\subsection{Four independent Gaussian coordinates}\label{sec:walkfit}

Rotate to $C=(x+y)/\sqrt2$ and $D=(y-x)/\sqrt2>0$. This preserves area and the independent Gaussian transitions. Exchanging the next two positions negates only $D'$, so
\[
 P_{<}=P(C,C')\big[P(D,D')-P(D,-D')\big].
\]
The sum evolves freely. The bracket describes the length of a three-dimensional Gaussian vector up to a factor that telescopes.

\begin{lemma}[The length of a Gaussian vector]\label{lem:gap}
Run four independent copies of $P$ on $Z=(C,G_1,G_2,G_3)$, starting at $Z_0=(0,2\sqrt2,0,0)$. Put $D=\|(G_1,G_2,G_3)\|_2$ and recover $(x,y)=((C-D)/\sqrt2,(C+D)/\sqrt2)$. At step $i$ write $Z_i$ for the vector and $C_i,D_i$ for the normalized sum and difference. For every nonnegative measurable function $F$ of the pairs through step $N$, we have
\begin{equation}\label{eq:gap}
 \E_{<} F=e^{-sN}\E_{P^{\otimes4}}\!\left[\frac{D_0}{D_N}F\right].
\end{equation}
\end{lemma}
\begin{proof}
Given a vector of length $d>0$, the next vector has covariance $\omega^2\mathrm{Id}_3$ and mean of length $\rho d$ in the same direction. Integrate its density over a sphere of radius $t>0$. With $u$ the cosine of the angle to the mean, the area element after integrating around the axis is $2\pi t^2\dd u$. Thus the density of its length is
\[
 \frac{2\pi t^2}{(2\pi\omega^2)^{3/2}}\int_{-1}^1
 \exp\!\left(-\frac{t^2+\rho^2d^2-2\rho dtu}{2\omega^2}\right)\dd u
 =\frac{t}{\rho d}\big[P(d,t)-P(d,-t)\big].
\]
This depends only on $d$. To recover $P_{<}$, multiply at each step by $\rho D_{i-1}/D_i$. These factors telescope to \eqref{eq:gap}.
\end{proof}

\paragraph{One transition for both calculations.}
We will favor large gaps and low first positions. To detect the change from $x=(C-D)/\sqrt2$, which need not be Gaussian or Markov, we use only its first two moments.

\begin{lemma}[Matching two moments]\label{lem:fit}
Given $u\in\mathbb R$ and $v>0$, there is a Gaussian transition $Q_{u,v}$ preserving $\mathcal N(u,v)$ such that for \emph{any} pair $\xi,\xi'$ each of mean $u$ and variance $v$,
\[
 \E\log\frac{Q_{u,v}(\xi,\xi')}{P(\xi,\xi')}=J_s(u,v),
 \qquad \lim_{s\downarrow0}J_s(u,v)/s=I(u,v).
\]
\end{lemma}
\begin{proof}
Take $Q_{u,v}(\xi,\cdot)=\mathcal N(u+t(\xi-u),v(1-t^2))$. The log ratio is quadratic in $\xi,\xi'$. The marginal means and variances determine the expectation of every term except the mixed term $\xi\xi'$. Cancel it by taking the unique $t\in(0,1)$ with $t/[v(1-t^2)]=\rho/\omega^2$. We can now compute the expectation using the stationary Gaussian pair, whose conditional variance is $\omega^2t/\rho$. This gives
\[
 2J_s(u,v)=
 \frac{(1-\rho)^2u^2+v(t-\rho)^2}{\omega^2}
 +\frac t\rho-1-\log\frac t\rho .
\]
Since $(1-t^2)/t=(1-\rho^2)/(v\rho)$, we have $(1-t)/s\to1/v$. The last three terms sum to $O(s^2)$ and $\omega^2/s\to2$, giving the limit.
\end{proof}

Thus $Q_{u,v}$ also minimizes expected relative entropy to $P$ under these moment constraints. For any conditional density $q$ of $\xi'$ given the past ending at $\xi$, we have $\E\log(q/P)=J_s(u,v)+\E\log(q/Q_{u,v})\ge J_s(u,v)$, with equality for the stationary chain.

\begin{proof}[Proof of \lem{ordered}]
For steps $1,\ldots,N-1$ run independent stationary chains from \lem{fit} with $C\sim\mathcal N(\sqrt2 c,w)$ and $G_j\sim\mathcal N(0,v)$ for $1\le j\le3$. Draw $Z_N$ independently and uniformly in the ball of radius $1/4$ about $(0,4,0,0)$, so $(x_N,y_N)\in R_*$ and $D_0/D_N\gtrsim1$. For this law $Q$ with density $\Lambda$ relative to the four original chains,
\[
 \E_Q\log\Lambda=(N-2)\big[J_s(\sqrt2 c,w)+3J_s(0,v)\big]+O_{s,c,w,v}(1).
\]
Only the first and last steps contribute to the remainder. Their expected log ratios are bounded since the Gaussian log densities are quadratic and the penultimate law is stationary.

We still need a function $L$ of the first walk alone. Since $x=(C-D)/\sqrt2$, we can detect a change of law for the pair through a change in the mean or variance of $x$. This is where \lem{fit} helps. Because the mixed term cancels in each transition, we can evaluate $\E_Q\log L$ from just these two moments, even though $x$ need be neither Gaussian nor Markov under $Q$.

At intermediate times $D$ has density $4\pi r^2(2\pi v)^{-3/2}e^{-r^2/(2v)}$ at $r>0$, so $\E_Q D=2\sqrt{2v/\pi}$ and $\E_Q D^2=3v$. Hence $x=(C-D)/\sqrt2$ has mean $c-a$ and variance $v_x=(w+3v)/2-a^2$. Take
\[
 L(X)=\prod_{i=2}^{N-1}
 \frac{Q_{c-a,v_x}(x_{i-1},x_i)}{P(x_{i-1},x_i)} .
\]
Then $\E_P L=1$ by successive integration, and $\E_Q\log L=(N-2)J_s(c-a,v_x)$ by \lem{fit}.

Combine \eqref{eq:repeat} and \eqref{eq:gap}, restricting the integral to the support of $Q$, where the terminal condition holds. Change measure to $Q$ and apply Jensen's inequality $\log\E_Q F\ge\E_Q\log F$ to $F=(D_0/D_N)L^\alpha/\Lambda$. Since $D_0/D_N$ is bounded below there, we obtain
\[
 e^{-(5-7\gm)sN}
 \ge e^{-sN}\E_Q\!\left[\frac{D_0}{D_N}\frac{L^\alpha}{\Lambda}\right]
 \gtrsim \exp\!\left(-sN+\alpha\E_Q\log L-\E_Q\log\Lambda\right).
\]
Take logarithms, divide by $sN$ and let $N\to\infty$ at fixed $s$. Letting $s\downarrow0$ gives \eqref{eq:walkcost}.
\end{proof}

\clearpage
\appendix
\section{The weighted game at a prescribed size}\label{sec:scale}

Taking products of one good game gives lower bounds at sizes that may be far apart. To obtain the bound at every size needed in \sect{lower}, we split a large game into smaller ones. As a first estimate, take $h=1$ for the lower bound and use $g=\Gamma(W)$ for the upper bound to get
\[
 \fl{\sqrt X}\le\mathcal P(X)\le X^g .
\]
If $\mathcal P(X)$ were too small for even one $X$, iterating the next inequality would force a smaller exponent. We keep the constants explicit so we can also bound the error from considering only finitely many games.

\begin{lemma}[Splitting the game]\label{lem:split}
For $X\ge4$, $L=\log_2(2X)$, $X_\star=XL/4$ and $Y\ge1$,
\begin{equation}\label{eq:split}
 \mathcal P(X_\star Y)\le 512 L\,\mathcal P(X)\mathcal P(Y).
\end{equation}
\end{lemma}

\begin{proof}[Proof of \prop{scale} given \lem{split}]
Fix $X\ge4$ and define $\gamma$ by $X_\star^\gamma=512L\mathcal P(X)$. Then $\gamma\ge1/2$ since $\mathcal P(X)\ge\sqrt X/2$. Iterating \eqref{eq:split} from $\mathcal P(1)=1$ gives $\mathcal P(X_\star^j)\le X_\star^{j\gamma}$. Take $j=\ceil{\log(n^2h)/\log X_\star}$ to obtain
\[
 nW(n,h)\le\mathcal P(n^2h)\le X_\star^\gamma(n^2h)^\gamma.
\]
The prefactor is independent of $n,h$, so Corollary~\ref{cor:transfer} gives $g\le\gamma$. Thus $(XL/4)^g\le512L\mathcal P(X)$, as required. For $1\le X<4$ use $\mathcal P(X)\ge1$.
\end{proof}

Partition the line into cells. We will use $\mathcal P(X)$ to bound the game on cell indices and $\mathcal P(Y)$ to bound the games inside cells. Since one cell may receive almost all the visits, we allow refinement as in the forecaster.

\begin{proof}[Proof of \lem{split}]
\step{Bounding a group of runs}
For any integer $m\ge1$ and $X\ge1$ there is a weight rule on $m$ ranks that keeps each sum of weak record maxima after $r$ runs at most
\begin{equation}\label{eq:restart}
 4\,\mathcal P(X)\left(\frac1m+\frac{mr}{X}\right).
\end{equation}
Let $b=\fl{X/m^2}$. For $b\ge1$ divide play into segments of $b$ runs. In each segment apply \lem{weak} to an optimal prefix rule for $b$ steps. Its bound is $\Wpre(m,b)\le2W(m,b)\le2\mathcal P(X)/m$ by \prop{prefix}. Each weak record survives in its segment, so we can sum these bounds. There are at most $1+r/b$ segments and $b\ge X/(2m^2)$. If $b=0$, unit weights give a bound of $r$, sufficient since $m>\sqrt X$ and $\mathcal P(X)\ge\fl{\sqrt X}$.

\step{Choosing a level}
Fix $n^2A\le X_\star Y$ and round $n$ up to a power of two $n\le N<2n$. Then $N^2 A\le XLY$ and $W(n,A)\le W(N,A)$. For each $p=1,2,4,\ldots,N$ partition $[N]$ into $p$ consecutive cells of $N/p$ ranks each. How many stops can a cell accept while its game still fits in size $Y$? Precisely
\[
 C_p=\fl{Yp^2/N^2}\ge\fl{Ap^2/(XL)} .
\]
For each of the $A$ ranks start at $p=1$. Visit only the levels reached by the following rule. A rank $a$ has cell index $\ceil{ap/N}$ at level $p$.

As in \sect{unrestricted}, keep separate grids and count only stops. At each level use the side-label and reset rules of \lem{cut} on a single list of all cells, without splitting by parity. Start with all side labels $\mathrm{R}$ and counts zero. A visit to $r$ sets the labels to $\mathrm{L}$ below $r$ and to $\mathrm{R}$ above $r$, keeping the label at $r$. Each cell whose label changes loses its count and local rule. Then proceed as follows.
\begin{itemize}
\item At $p=N$ always stop and use weight one. At $p<N$ with count below $C_p$, stop, increment the count and use the cell's optimal prefix rule on $N/p$ ranks for $C_p$ steps (\prop{prefix}).
\item Otherwise submit $r$ to the group of continuations for the side label at $r$. Use \eqref{eq:restart} on the $p$ cells and continue to level $2p$. The two groups at each level persist across cell resets.
\end{itemize}

If the step stops at $p=1$, output the local weight. If it stops at $2p$, output the local weight times the continuation weight at $p$. Earlier levels have updated their states but their weights are absent from this product. In \alg{round}, all visited levels contribute factors.

\step{Counting continuations}
Write $S_p$ for the number of stops at level $p$ and $h_p$ for the total number of runs in its two continuation groups. For $p<N$ with $C_p>0$, a continuation requires $C_p$ earlier stops in its cell since reset. By part 2 of \lem{cut} at threshold $C_p$, $h_p\le2 S_p/C_p$. For $p^2\ge XL/A$ we have $C_p\ge Ap^2/(2XL)$. On the other levels use $h_p\le A$. Since each rank stops once,
\begin{equation}\label{eq:budget}
 \sum_{p<N}p^2h_p\le\frac{4XL}{A}\sum_p S_p
       + A\sum_{p^2<XL/A}p^2\le (4+4/3)XL .
\end{equation}
The last sum is at most $4/3$ times its largest term, since $p$ doubles at each level.

\step{Summing over records}
Fix a sign $\sigma$ and the rank sequence $x$. A strict record of the full sequence stopping at $2p$ is a strict record among the stops of its local rule. It is also a weak record in the continuation group at $p$, since $a\mapsto\ceil{ap/N}$ is nondecreasing. The same observation applies to the child indices at $2p$. Thus by \lem{cut}, for each side label the contributing stops in a child occur without an intervening reset there. At most two local rules per child, hence four per parent cell, contribute.

Write $D=N/(2p)$. For $2p<N$ with stops, $D^2C_{2p}\le Y$ by construction. Thus before multiplication by the parent weights, each contributing local rule has sum at most
\[
 \Wpre(D,C_{2p})\le2W(D,C_{2p})\le 2\mathcal P(Y)/D .
\]
At $2p=N$ we have $D=1$ and at most one strict record per rank, so this bound still holds. Let $U_\sigma(r)$ be the largest $w^\sigma$ at a weak record of rank $r$ in either continuation group at $p$, or zero. By \eqref{eq:restart}, $\sum_r U_\sigma(r)\le 4\mathcal P(X)(2/p+p h_p/X)$. Hence, writing $w_i$ for the output weights,
\[
 N\sum_{\substack{i\in I_\sigma(x)\\\text{stop at }2p}} w_i^\sigma
 \le 8\,\frac{N\mathcal P(Y)}D\sum_r U_\sigma(r)
 \le64\,\mathcal P(X)\mathcal P(Y)(2+p^2 h_p/X).
\]
For stops at level $1$ the same prefix argument with $N^2 C_1\le Y$ gives $2\mathcal P(Y)$ after multiplication by $N$ (also when $N=1$). A stop at $2p$ requires $p<\sqrt{XL}$, since otherwise $C_p\ge A$. This leaves at most $1+\tfrac12\log_2(XL)\le L$ choices of $p$. By \eqref{eq:budget} the sum over all stopping levels is at most
\[
 \big[2+64(2+4+4/3)L\big]\mathcal P(X)\mathcal P(Y)
 \le512L\,\mathcal P(X)\mathcal P(Y).
\]
Average the two signs, use $n\le N$ and maximize over $n^2A\le X_\star Y$.
\end{proof}

\newpage
\paragraph{How many sign games suffice?}
By \thm{characterization}, solving more sign games can only improve our lower bound on $\gm$. How far must we go to be sure we are within a prescribed tolerance? We can now answer this question using only the number of cells and the number of moves.

\begin{corollary}[Approximating the optimal exponent]\label{cor:finite}
For an integer $m\ge2$, let
\[
 g_m:=\max_{\substack{n\ge2,\,h\ge1\\ n^2h\le4^m}}
 \frac{\log\big(n(S(n,h)+1)/2\big)}{\log(n^2h)} .
\]
Then
\[
 0\le\gm-g_m\le\frac{14+\log_2(m+1)}m .
\]
\end{corollary}

In particular, given any desired accuracy, choose $m$ so that the last bound is at most that accuracy. Each $S(n,h)$ in the maximum is an integer computable by backward induction on the game tree. The number of games and the size of their trees make this procedure expensive.

\begin{proof}
The lower estimate $g_m\le\gm$ follows from \thm{characterization}. For the other direction, set $X=2^m$ and $L=\log_2(2X)=m+1$. Take $n,h$ attaining $\mathcal P(X)=nW(n,h)$. We have $n\ge2$ since $\mathcal P(X)\ge\fl{\sqrt X}\ge2$. The reason for allowing size $4^m$ in the statement is that \prop{spr} pairs two copies of this game. The resulting sign game fits, since $(n^2)^2h^2\le X^2=4^m$.

We spell out the loss from pairing. In the proof of \prop{spr}, the retained steps have $z\ge1/(2h)$ and contribute at least $W(n,h)/2$ in expectation. Their optimal weights lie in $[1/(2h),2h]$, so at most $2L+1\le3L$ indices occur in \lem{matching}. If $A_j$ is the expected sum of retained $z$'s at index $j$, then
\[
 S(n^2,h^2)\ge\tfrac12\sum_j A_j^2\ge\frac{W(n,h)^2}{24L}.
\]
By the definition of $g_m$ this gives
\[
 \mathcal P(X)^2\le24L\,n^2 S(n^2,h^2)
 \le48L\,(n^2h)^{2g_m}\le48L\,X^{2g_m}.
\]
The proof of \prop{scale} gave $(XL/4)^{\gm}\le512L\mathcal P(X)$. Combining the two estimates and using $1/2\le\gm\le2/3$ yields
\[
 X^{\gm-g_m}\le512\cdot4^{\gm}\sqrt{48}\,L^{3/2-\gm}
 \le 2^{14} L.
\]
Take binary logarithms and divide by $m$.
\end{proof}

\clearpage
\section{Verification of the endpoint probability}\label{sec:shape}

We verify that the choice $\theta=K(x,\eta)/7$ in \sect{draw} satisfies the conditions of \lem{local}. Positions must keep their order as the length changes, $K/7$ must be a probability, and the volume inequality must extend to the two outer intervals. We check order first because it reduces the range check to the two endpoints and also controls the extension. All decimals denote exact rationals. We include $x=0,7$ by continuity.

On $2\le x\le5$ with $r\ge a$, the formula $K=a\eta$ is constant at fixed $\eta$ and lies in $[0,7]$. It remains to check $x\le r\le a$.

\paragraph{Order.}
Set $z=a-r$ and $w=xf'/f=3-H'/f\le3$, using $G'=4f$. Along $x=\eta r$, the required monotonicity is equivalent by \eqref{balance} to
\[
 J=-r^2 f\eta K_x(\eta r,\eta)
   =aH-zxH'+w(zH+P)+P-rP'\ge0 .
\]
Here $H,f$ are evaluated at $x$ and $P$ at $r$. We now bound the resulting expression $J(x,r)$ on the triangle $2\le x\le5$, $x\le r\le a$, by holding $x$ fixed and varying $r$.

\step{Reduction to three endpoints}
For fixed $x$, concavity on each piece will reduce the check to its endpoints. Recall $\kappa_0=P_7(c)/(c(a-c)^2)$. Use $P_7(r)=(7-a)G(r)-(7-r)H(r)$ and $G'=4f$. Differentiation on $[2,5]$ gives $P_7''=15.2884-4z^2$. Substitution gives
\[
 .38<P_7(c)<.39,\qquad -.62<P_7'(c)<-.61,\qquad
 .09<\kappa_0<.10,\qquad \kappa_0(a-c)(a-3c)<-.67 .
\]
Thus $P$ is continuous at $c$ and $P'$ jumps down, so $J$ jumps up. On each piece,
\[
 J_{rr}=(w-1)P''-rP''' .
\]
This is negative for both choices of $P$.
\begin{itemize}
\item For $2\le r\le c$, $rP_7'''=8r(a-r)>33$ by concavity, and $-31<P_7''<12$. If $P_7''\ge0$, then $(w-1)P_7''\le24$. Otherwise $x\le r<3.5$, so $w\ge0$ and $(w-1)P_7''<31$.
\item For $c\le r\le a$, $P''=2\kappa_0(3r-2a)>0$ and $P'''=6\kappa_0$. Since $w\le3$, we have $J_{rr}\le 2\kappa_0(3r-4a)<0$.
\end{itemize}

It suffices to check $r=a$, $r=x$ and the left limit at $r=c$ for $x\le c$. At $r=a$ we have $J=aH\ge0$. At $r=x$ we need $K(r,1)$ nonincreasing. It equals seven up to $c$. Thereafter
\[
 7-K(r,1)=\frac{P_7(r)-\kappa_0 r(a-r)^2}{rf(r)}
\]
increases. Indeed, $f(r)+rf'(r)=-8+14r-3r^2$ is negative and decreasing there. The numerator starts at zero with positive derivative, and $P_7''>11>\kappa_0(6r-4a)=P''$ on $(c,5)$.

\step{Left limit at $c$}
At $r=c$ use the derivative of $P_7$. Since $K(r,1)=7$ on this branch, $J=0$ at $x=c$. For $2\le x<c$, put $u=x-2$. Substitute $f=2+3u-u^2$, $H=5u^2-u^3/3$ and $H'=10u-u^2$ into $3fJ$ and divide out the factor $c-x$ to obtain
\[
 \begin{aligned}
 \frac{3fJ}{c-x}
 &=10.527232-31.348672u-5.097184u^2+(82.3864-4.44u)u^3\\
 &\ge 10-32u-6u^2+71u^3\ \ge\ (1-7u/3)^2(10+13u).
 \end{aligned}
\]
Both inequalities follow by comparing coefficients after bounding $4.44u\le11$.

\paragraph{Range.}
At fixed $\eta>0$, order gives $K(5,\eta)\le K(x,\eta)\le K(2,\eta)$. At $x=5$ we have $r\ge5>c$. Thus $K(5,\eta)\ge a\eta$, since either $P=\kappa_0 r(a-r)^2\ge0$ in \eqref{balance} or $K=a\eta$. At $x=2$ and $2\le r\le a$, the bound $K\le7$ reads $4a+P(r)\le14r$. Equality holds at $2$. On $[2,c]$, $P_7^{\prime\prime\prime}=8(a-r)>0$ makes $P_7'$ convex, so $P_7'\le\max\{P_7'(2),P_7'(c)\}=12.88$. For $c<r<a$, $P'=\kappa_0(a-r)(a-3r)\le0$.

\paragraph{Subintervals outside $[2,5]$.}
Outside the middle interval we held $K$ constant in $x$ at fixed $\eta$. The volume condition instead holds $r$ fixed, so we must account for the change in $\eta$. For $0<x<7$ put $w=xf'(x)/f(x)$ as above. At fixed $r$ we have $\dd K(x,x/r)/\dd x=K_x+K_\eta/r$. Differentiate the expression in \eqref{flow} on each smooth piece and multiply by $x/(rf)$. Using $H'=3f-xf'$ gives the condition
\[
 \eta K_\eta +xK_x+3x+(K-x)w\ge4a\eta.
\]
For $x$ outside $[2,5]$ put $x_0=2$ on the left and $x_0=5$ on the right. Compare to the inequality at $(x_0,\eta)$, where the associated $r$ is $x_0/\eta$. The middle formula satisfies that inequality by \eqref{flow} on the middle interval. Extending $K$ constantly in $x$ keeps $\eta K_\eta$ and removes $xK_x\le0$. The remaining expression $3x+(K-x)w$ equals
\[
 3K\quad (x\le2),\qquad
 \frac{3x(7-K)}{7-x}\quad (x\ge5).
\]
The first is unchanged at fixed $\eta$ and the second increases weakly with $x$ because $K\le7$. Thus the derivative has the required sign on every smooth piece. At a change of formula use the limits from the adjacent pieces. The expression in \eqref{flow} is continuous at $x=0$ and across the finitely many changes of formula, so it is nondecreasing on its entire domain.

\clearpage
\section{Smaller weight tables and a known horizon}\label{sec:storage}
We can keep the factor eight in \eqref{eq:weights} while reducing preparation to $\exp(O(B))$. The idea is to round up the smallest entries in each array. We pay for this rounding once per coordinate, however often the rank is visited.

For each trial successor choose the least power of two $K\ge1$ for which rounding every entry up to a multiple of $K/(4B)$ leaves both array sums at most $K$. Store the rounded arrays with class $K$, and use the same lifetime rule. Positive entries are powers of two, so rounding just replaces a positive value below the mesh by the mesh. Zeros stay zero. The class is recoverable from the stored arrays, since every smaller scale that failed before rounding still fails. In particular, an immediate repetition of the last rank and weight reproduces the state.

In the proof of \lem{W}, round the comparison rule's weights to the nearest powers of two on a logarithmic scale. This costs at most $\sqrt2$ for either sign. Again take $K$ to be the least power of two at least $4W_*$. Starting below class $K$, play these replies for $h$ steps. Compare with the same replies from all-zero arrays without rounding the entries. At each step, after trial rounding at scale $K$, each coordinate is at most the maximum of its initial value, the corresponding entry in the comparison, and $K/(4B)$. Indeed, clearing and taking maxima preserve this bound, and rounding can only raise a small positive entry to the mesh. Since $n=B/2$, the sum of entries in each array is at most
\[
 \frac K2+\sqrt2\,W_*+\frac{nK}{4B}
 \le \left(\frac58+\frac{\sqrt2}{4}\right)K<K .
\]
Thus the chosen scale is at most $K$, and rounding at that scale preserves the same bound for the next step. This proves the induction. The stored entries dominate the true record maxima, so the lifetime invariant of \lem{W} gives \eqref{eq:weights}.

\paragraph{Enumerating the smaller table.}
Scale $B^2$ always works for entries at most $B$, so entries remain at most $B$. Each array has at most $4B$ mesh units. Enumerating pairs of nonnegative integer arrays, with one slack coordinate per array, gives at most
\[
 (1+2\log_2 B)\binom{4B+n}{n}^{\!2}=\exp(O(B))
\]
candidate states to test over all scales. Keep candidate states with nonzero entries in $\{2^j:1/B\le 2^j\le B,\ j\in\mathbb Z\}$ whose recovered class agrees with the trial scale. Exhaustive table construction still costs $\exp(O(B))$. An index needs $O(B)$ bits, and enumerating the preceding size takes $\exp(\Omega(B))$ steps. In \sect{implementation} we used the lower bound on work to bound the largest ready size and the upper bound to show that a sufficiently large table is ready. Here $\log P(B)\asymp B$ suffices for both arguments. The same preparation schedule gives the same error, time and space bounds.

\paragraph{A known horizon.}
For a known $T$ we can use a single phase of up to $T$ queries. Choose a dyadic $B\asymp\log(2T)$, $B\ge2$, and prepare the smaller table before play. Omit the phase changes and preparation steps in \alg{round}. Use \alg{visit} unchanged, including at the root. Taking the implied constant in $B$ sufficiently small gives $O(1+T^{1/4})$ preprocessing time. Each prefix with $s$ queries has root charge $s^g$ in \lem{R}. There are at most $1+\log_B\sqrt T$ levels and $b=O(\log(2T))$, giving the same asymptotic rate at horizon $T$. Reserve the game indices through $\fl{\log_2 T}$ in each allocated node. With $O(\log(2T))$-bit words the same implementation uses $O(T^{1/3})$ space and $O(\log(2T))$ time per round after preprocessing.

\clearpage

\paragraph{AI use statement.} The author made extensive use of AI tools throughout this work.
Over the course of many extended conversations with ChatGPT's
Astra models, the author exchanged, developed, and refined
research ideas and proofs with the models. Both Astra and
Google's Gemini Neon were used in drafting and revising the
manuscript. The author carefully checked all proofs and arguments
and takes full responsibility for the manuscript's contents.

\phantomsection
\end{document}